\PassOptionsToPackage{table,dvipsnames}{xcolor}
\documentclass{ctsurvey}

\usepackage{amsmath,amssymb}
\usepackage{makecell}
\usepackage{array}
\usepackage{enumitem}
\usepackage{url}
\usepackage{tabularx}

\newcolumntype{L}[1]{>{\raggedright\arraybackslash}p{#1\linewidth}}
\newcolumntype{Y}{>{\raggedright\arraybackslash}X}
\usepackage{longtable}

\AtBeginEnvironment{tabular}{\scriptsize}
\AtBeginEnvironment{tabular*}{\scriptsize}
\AtBeginEnvironment{tabularx}{\scriptsize}
\AtBeginEnvironment{longtable}{\scriptsize}

\IfFileExists{T1SourceSansThree-TLF.fd}{%
  \pdfmapfile{+SourceSansThree.map}
  \newcommand{\overviewfont}{\fontfamily{SourceSansThree-TLF}\selectfont}
}{%
  \newcommand{\overviewfont}{\fontfamily{SourceSansPro-TLF}\selectfont}
}
\newcommand{\overviewlabel}[1]{{\fontseries{sb}\selectfont #1}}
\newcommand{\reportcredit}[3]{\put(#1,#2){{\overviewfont\fontsize{6.5bp}{7.5bp}\selectfont\bfseries\color{black}#3}}}
\newcommand{\reportgrid}[5]{%
  \begingroup\setlength{\unitlength}{1bp}%
  \begin{picture}(470,300)
    \put(0,0){#1}
    \reportcredit{6}{158}{#2}
    \reportcredit{244}{158}{#3}
    \reportcredit{6}{4}{#4}
    \reportcredit{244}{4}{#5}
  \end{picture}\endgroup}
\newcommand{\overviewgroup}[2]{%
  \rowcolor{metablue}[0pt][0pt]\multicolumn{#1}{@{}l@{}}{%
    \hspace{4pt}\rule[-4pt]{0pt}{14pt}%
    \fontsize{9.09}{10}\sffamily\bfseries\textcolor[HTML]{245955}{#2}}\\*}
\newcommand{\methodentry}[4]{%
  \overviewlabel{#1}\par{\color{metafg!80!white}#2, #3~\citep{#4}}}

\usepackage{tikz}
\usetikzlibrary{positioning,arrows.meta,fit,backgrounds,calc}

\DeclareRobustCommand{\anatomytag}[1]{%
  \tikz[baseline=(tag.base)]{%
    \node[rounded corners=2pt,fill=black!7,text=black!75,
      inner xsep=4pt,inner ysep=1.4pt,font=\footnotesize\overviewfont] (tag) {#1};%
  }%
}

\newcommand{\scorebadge}[2]{%
  \begingroup%
  \definecolor{scorebadgefill}{HTML}{#1}%
  \tikz[baseline=(score.base)]{%
    \node[fill=scorebadgefill,draw=none,text=black,rounded corners=1pt,
      inner xsep=1.4pt,inner ysep=0.6pt,outer sep=0pt,
      text height=1.5ex,text depth=0pt] (score) {#2};%
  }%
  \endgroup%
}

\definecolor{codereleased}{HTML}{2A8066}
\definecolor{codeunreleased}{HTML}{777777}
\newcommand{\codeicon}[1]{%
  \ifnum#1=1\relax
    \textcolor{codereleased}{\ensuremath{\checkmark}}%
  \else
    \textcolor{codeunreleased}{\textemdash}%
  \fi
}
\newcommand{\releasedcode}[1]{\href{#1}{\codeicon{1}}}
\newcommand{\unreleasedcode}{\codeicon{0}}
\definecolor{surveyaccent}{HTML}{39716D}

\tcbset{surveybox/.style={
  breakable,
  colback=metabg,
  colframe=surveyaccent,
  colbacktitle=metablue,
  coltitle=metafg,
  fonttitle=\bfseries,
  fontupper=\normalsize,
  boxrule=0.5pt,
  arc=1pt,
  left=8pt,right=8pt,top=6pt,bottom=6pt,
  before skip=10pt,after skip=10pt
}}

\definecolor{coverbackground}{HTML}{EAF3FC}
\definecolor{coveraccent}{HTML}{185987}
\hypersetup{citecolor=coveraccent,urlcolor=coveraccent}
\hypersetup{pdftitle={A Survey of 3D CT Report Generation: From Volume to Text},pdfauthor={Renjie Liang}}

\title{A Survey of 3D CT Report Generation:\\[-1pt]From Volume to Text}
\apptocmd{\titlelist}{\par\vspace{6pt}}{}{\errmessage{Title spacing failed}}
\author{Renjie~Liang}
\affiliation{Department of Health Outcomes \& Biomedical Informatics\\
University of Florida, Gainesville, FL, USA}
\correspondence{\email{liang.renjie@ufl.edu}}

\abstract{
Computed tomography (CT) is a widely used medical imaging technique that produces three-dimensional images of the internal structures of the human body. CT plays a central role in patient care by showing the extent of disease or injury and how it affects surrounding organs, blood vessels and tissues. In emergency care, CT can reveal internal bleeding that requires urgent intervention. In oncology, it helps clinicians plan treatment and assess how tumors respond over time. Radiologists examine the entire CT volume, consider the patient's clinical history and compare the scan with prior examinations when available. They communicate their findings and clinical interpretation through radiology reports. As the number of CT examinations grows, radiology services face increasing pressure to deliver timely reports. Automated CT report generation aims to translate rich volumetric information into accurate, coherent and clinically meaningful radiology reports. Its primary clinical goal is to reduce radiologists' reporting workload by providing drafts they can efficiently verify, correct and finalize.

This survey provides a comprehensive overview of 3D CT report generation across medical imaging, machine learning and clinical practice. We present a unified framework for understanding how automated systems transform 3D CT images into radiology reports. We review the available datasets and supervision strategies, examine how models represent and compress volumetric information, and discuss how they generate and revise reports. We also examine training and inference strategies, automated evaluation and clinical validation. Our review covers 142 papers on 3D CT report generation, including quantitative results from 124 papers. We show how differences in model inputs, test populations, reporting targets and evaluation protocols can complicate comparisons across studies, even when they use the same dataset. We discuss the challenges of preserving clinically relevant information, verifying generated reports and integrating these systems into clinical workflows. We aim to help researchers navigate the rapidly growing literature, identify open research questions and develop reliable 3D CT report generation systems for clinical practice.
}

\begin{document}
\begingroup
\colorlet{metabg}{coverbackground}
\hypersetup{urlcolor=coveraccent}
\vspace*{\stretch{1}}
\let\covertext\abstractlist
\renewcommand{\abstractlist}{%
  \vspace{12pt}
  {\color{coveraccent!65}\hrule height .6pt}
  \vspace{9pt}
  {\setlength{\parskip}{0pt}\large\sffamily\bfseries\color{coveraccent}Abstract\par}
  {\fontsize{11}{13.2}\selectfont\setlength{\parskip}{7pt}\covertext\par}%
  \vspace{11pt}{\color{coveraccent!35}\hrule height .45pt}}
\maketitle
\vspace*{\stretch{2}}
\endgroup
\clearpage
\tableofcontents
\clearpage

\begin{figure}[p]
\centering
\includegraphics[width=\textwidth]{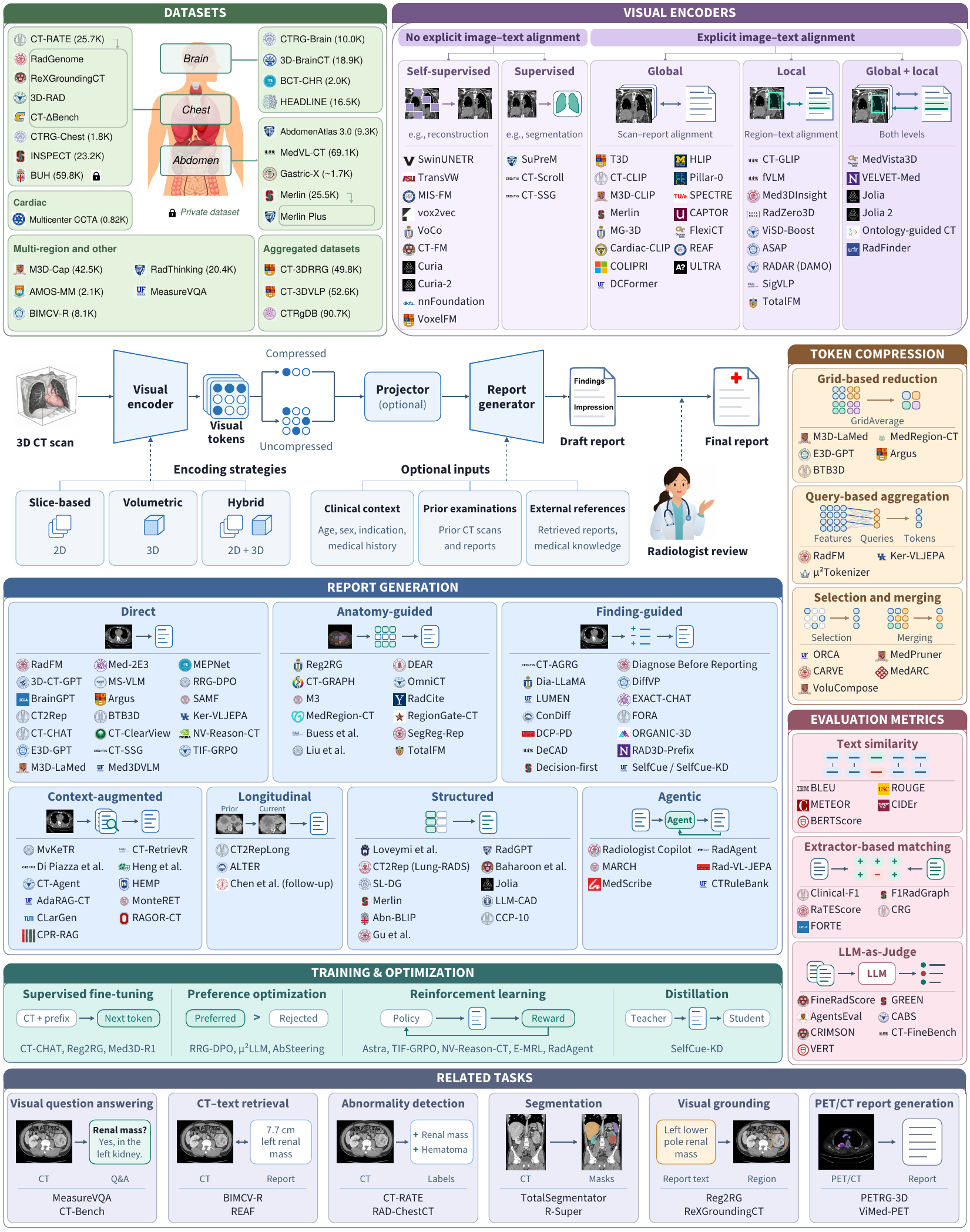}
\caption{Overview of 3D CT report generation.
The figure presents a representative subset of the studies reviewed in this survey.
The categories are not mutually exclusive, as individual studies may combine multiple strategies or contribute to several research areas.}
\label{fig:taxonomy}
\end{figure}
\clearpage

\section{Introduction}
\label{sec:intro}

Computed tomography (CT) helps clinicians assess traumatic injuries, investigate suspected pulmonary embolism and monitor the response of tumors to treatment~\citep{nibib2025computed,radiologyinfo2026bodyct}. What clinicians need from a report depends on the decision at hand. The location and extent of bleeding can determine the urgency of intervention, while a change in tumor burden can influence whether to continue therapy~\citep{greenberg20222022,eisenhauer2009new}. Radiologists interpret the entire examination in light of the clinical question, compare it with prior studies when available and communicate relevant findings and uncertainty~\citep{european2011good}. An estimated 93 million CT examinations were performed in the United States in 2023 alone~\citep{smith2025projected}. One way to ease the resulting workload is to provide radiologists with automatically generated drafts~\citep{blankemeier2026merlin,wang2026astra}. A correct description may save dictation time, but an incorrect comparison with a prior examination may require the reader to locate and measure a lesion again. Assessing the benefit of assistance therefore requires measuring the effort needed to verify and correct a draft as well as the accuracy of the signed report.

Volumetric reporting poses a particular challenge: the system must preserve spatial relationships across a large field of view while retaining enough local detail to support individual statements. Consider a report describing two pulmonary nodules. The system must distinguish each nodule from nearby vessels, follow it across slices and associate its location with the correct diameter. Estimating growth adds a further requirement: matching each nodule to its counterpart on an earlier scan. Slice spacing and reconstruction settings affect the appearance and measurement of small nodules~\citep{gavrielides2009noncalcified}. The model must then represent the volume within a limited computational budget. Reducing image resolution or compressing visual tokens can remove details needed to distinguish the two lesions~\citep{hamamci2026better,baharoon2025exploring}. A report that swaps their diameters could still agree with the reference on the presence of nodules and even reproduce both measurements.

Research on chest radiographs established ways to connect visual features to a report decoder~\citep{chen2020generating,bannur2024maira}. Large collections of paired CT volumes and reports, including CT-RATE and Merlin, have enabled researchers to train and evaluate vision--language models (VLMs) on volumetric data~\citep{hamamci2026generalist,blankemeier2026merlin}. Of the 200 papers in our five-category inventory, 153 first appeared in 2025 or 2026 (Fig.~\ref{fig:timeline}). Some systems generate text directly from visual representations~\citep{hamamci2024ct2rep}. Others supply large language models (LLMs) with evidence organized by anatomical region~\citep{chen2025large,kyung2026regionawaremultimodallargelanguage}, use predicted findings to guide decoding~\citep{liang2026selfcue} or coordinate several agents to retrieve evidence and resolve disagreements in a draft~\citep{lin2026march}. As these approaches proliferate, it becomes harder to attribute a reported gain to a particular design choice. Even on CT-RATE, studies may score several reconstructions of an examination separately or select one volume per examination, which can change the relative weight of each examination~\citep{myronenko2026nvreasonct3dvisuallanguage,liang2026selfcue}. Studies also differ in whether they generate findings alone or include the impression. Interpreting a gain requires knowing what the system saw, what it was asked to write and which errors the evaluation could detect~\citep{yuan2026ct}.

Existing surveys examine architectures, learning methods and evaluation for radiology report generation~\citep{messina2022survey,liu2023systematic,sloan2024automated}. Other reviews follow multimodal inputs through the reporting workflow~\citep{wang2025survey} or examine medical VLMs across tasks and imaging modalities~\citep{hartsock2024vision,ryu2025vision,nam2025multimodal}. In the review most closely related to ours, Wu et al.\ examine 3D vision--language foundation models for CT and MRI, including report generation and question answering~\citep{wu2025vision}. We focus on CT reporting to examine how decisions made at different stages interact. For example, if a reference report describes a lesion visible in a contrast phase that the model never receives, an apparent omission may originate in the pairing of images and reports. The same omission can also arise when the generator fails to express a finding already identified during image analysis. Distinguishing these explanations calls for different experiments and different remedies.

Our core comparison covers systems that generate report content from a CT volume or multiple slices of an examination. This includes models that encode slices separately and then combine their features. Figure~\ref{fig:taxonomy} maps the stages at which a system can acquire, transform or lose evidence for a clinical statement. We searched arXiv, Semantic Scholar, Google Scholar, conference proceedings and medical imaging journals, followed citations and consulted full texts where available.
We make four contributions to the survey of 3D CT report generation:
\begin{itemize}[label=\textbullet,leftmargin=1.6em,itemsep=3pt,topsep=3pt,before=\widowpenalty10000\relax]
\item \textbf{A unified framework for 3D CT report generation.} We organize existing research into a unified framework encompassing datasets and supervision, visual encoding, token compression, report generation, training and inference, evaluation, and clinical validation. We examine the relationships among these components and how their design choices affect the generation of clinically meaningful reports.
\item \textbf{A comprehensive review of datasets and methods.} We review and categorize 26 datasets and derived resources, 43 visual encoders and transferable frameworks, 9 specialized token compression methods, and 143 reporting configurations from 142 papers. We examine their characteristics, underlying design principles, strengths and limitations, providing researchers with a reference for selecting datasets and developing methods for 3D CT report generation.
\item \textbf{An extensive quantitative analysis.} We compile and analyze quantitative results for 125 reporting configurations from 124 papers. We account for differences in model inputs, test populations, reporting targets and evaluation protocols when interpreting results. Our analysis highlights performance trends and the limitations of cross-study comparisons, helping researchers assess reported advances in 3D CT report generation.
\item \textbf{Clinical validation and future research directions.} We review existing clinical validation studies and examine the challenges of integrating automated report generation into clinical workflows. We identify key limitations and open research questions across the field and outline promising directions for advancing the accuracy, efficiency and clinical reliability of 3D CT report generation.
\end{itemize}

\begin{tcolorbox}[colback=blue!3,colframe=blue!35!black,title={Key questions},fonttitle=\bfseries,boxrule=0.6pt,arc=2pt,left=6pt,right=6pt,top=4pt,bottom=4pt]
\begin{enumerate}[leftmargin=1.5em,itemsep=3pt,topsep=2pt]
\item \textbf{Data and supervision:} What datasets and forms of supervision are available for 3D CT report generation, and how do they influence model development?
\item \textbf{Visual representation and compression:} How can 3D CT volumes be efficiently encoded and compressed while preserving clinically relevant information?
\item \textbf{Report generation:} How do existing approaches transform volumetric visual information into accurate, coherent and clinically meaningful reports?
\item \textbf{Agentic reporting:} How can agentic systems leverage tools, external knowledge and iterative reasoning to improve report generation?
\item \textbf{Training and inference:} How do different training objectives, optimization strategies and inference techniques affect reporting performance?
\item \textbf{Evaluation:} What do existing evaluation metrics and protocols measure, and how reliably do they capture clinically important errors?
\item \textbf{Clinical validation:} To what extent can automated report generation reduce radiologists' workload while maintaining report accuracy and patient safety?
\item \textbf{Challenges and future directions:} What are the major limitations of current approaches, and which research directions could advance 3D CT report generation toward clinical practice?
\end{enumerate}
\end{tcolorbox}

\section{CT Background}
\label{sec:background}

\subsection{Image Formation}
\begin{figure}[t]
\centering
\includegraphics[width=\textwidth]{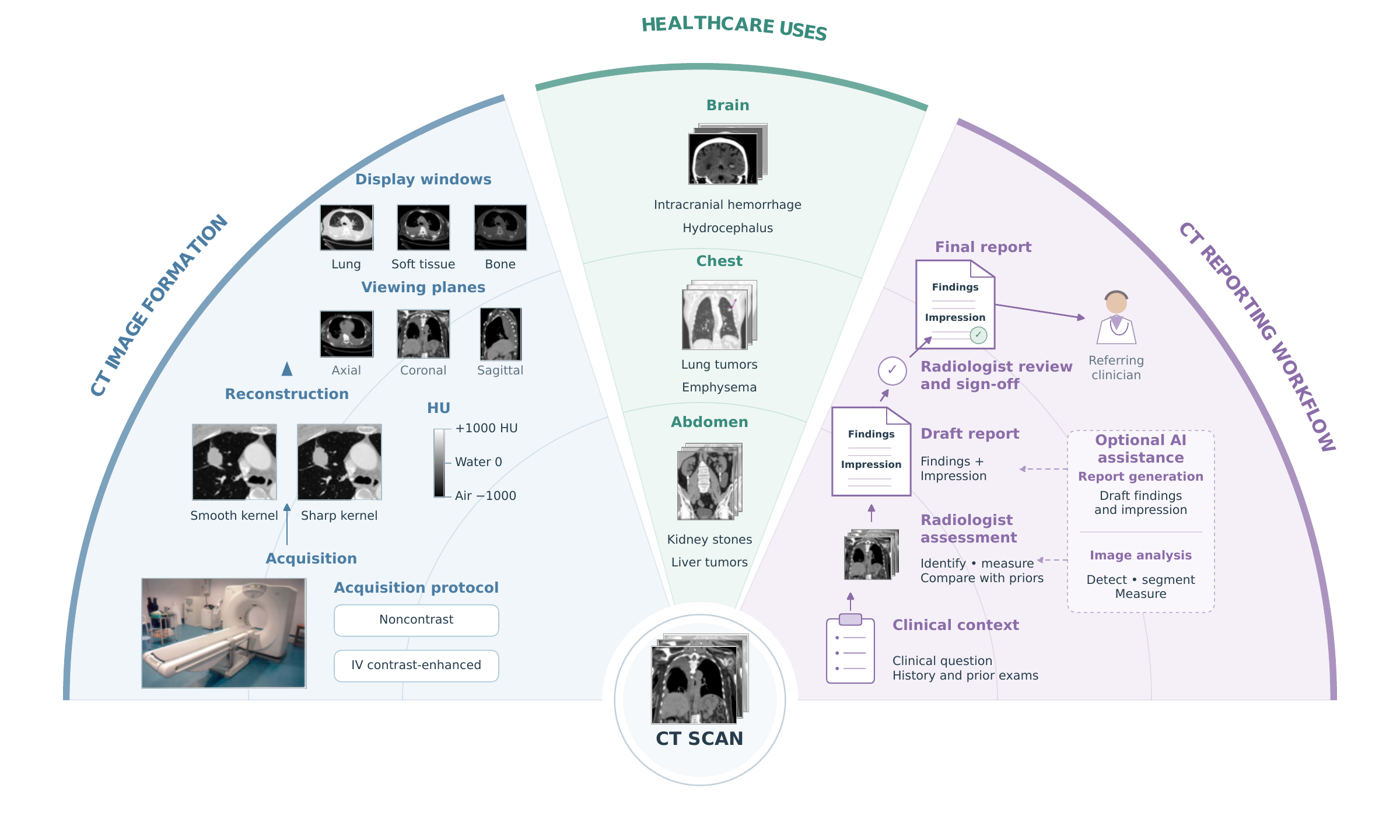}
\caption{CT image formation, clinical uses, and reporting workflow.}
\label{fig:ct-background}
\end{figure}

CT creates cross-sectional images from X-ray measurements. As outlined in Figure~\ref{fig:ct-background}, an X-ray source rotates around the patient. Detectors measure the radiation transmitted through the body from different angles~\citep{goldman2007principles}. In helical CT, the patient table moves through the scanner during rotation. Multiple detector rows collect measurements along the patient's longitudinal axis. A computer reconstructs these measurements into slices that form a 3D volume~\citep{goldman2008principles}. Acquisition and reconstruction determine different properties of the images. CT can be performed with or without intravenous contrast, which can improve the visibility of vessels and other structures~\citep{nibib2025computed}. Liver CT may include late arterial, portal venous, and delayed acquisitions after contrast injection. These phases show different enhancement patterns that help characterize lesions~\citep{elbanna2021computed}. A reporting model using one phase may therefore lack relevant information from the other phases.

Common reconstruction methods include filtered back projection and iterative reconstruction. Their treatment of noise and artifacts affects image appearance~\citep{willemink2019evolution}. The same acquisition can also be reconstructed with different kernels. Sharper kernels emphasize fine detail but increase image noise. Smoother kernels reduce noise while sacrificing some spatial detail~\citep{willemink2019evolution,hwang2020clinical}. Tube voltage, tube current, and patient size affect how many photons reach the detectors during acquisition. Reconstructing thinner slices from the same acquisition averages measurements over a smaller depth, typically increasing image noise at a fixed reconstruction kernel~\citep{goldman2008principles}. Lower tube current can also increase noise. Reconstruction can reduce noise, but improvements in image appearance do not always improve the detection of low-contrast lesions~\citep{willemink2019evolution}. For report generation, scan quality is therefore part of the visual evidence available to the model. Small or subtle findings may be difficult to distinguish before any resizing or encoding is applied~\citep{goldman2008principles,willemink2019evolution}. A reporting system may select one reconstruction or combine several. The selected inputs should be specified. Multiple reconstructions from one acquisition should not be counted as independent examinations.

In conventional CT, voxel values describe X-ray attenuation on the Hounsfield unit (HU) scale. Water is assigned 0 HU, and air is approximately $-1000$ HU. Display windows map a selected HU range to gray levels. The window center and width determine which attenuation range is emphasized. Changing the window changes the display rather than the underlying HU values~\citep{goldman2007principles}. A model receiving HU volumes therefore has different input information from one receiving images rendered with a particular window. Voxel dimensions determine the physical region represented by each image element. In-plane dimensions depend on the field of view and reconstruction matrix. Thus, the same matrix size can represent different physical distances~\citep{goldman2007principles}. Slice thickness describes the depth represented by a reconstructed slice. Helical data allow slices to be reconstructed at different positions, so thickness and the distance between slice centers need not be equal~\citep{goldman2007principles}. Thin slices support detailed coronal and sagittal views. When resolution is similar along all three axes, it is described as isotropic~\citep{goldman2008principles}. A single voxel can contain both a lesion and surrounding tissue. Their attenuation values are averaged, producing a partial-volume effect. This can alter the apparent boundaries and measured size of small nodules~\citep{gavrielides2009noncalcified}. These properties matter when interpreting lesion size and combining information across slices.

\subsection{Clinical Applications}
Brain CT helps evaluate patients with suspected intracranial hemorrhage or stroke-like symptoms. In suspected brain hemorrhage, noncontrast CT can confirm bleeding and show its location and extent. In selected patients, follow-up CT helps assess hematoma expansion and complications such as hydrocephalus. These findings guide urgent treatment and monitoring. For example, when hemorrhage-related hydrocephalus contributes to reduced consciousness, ventricular drainage is recommended to reduce mortality~\citep{greenberg20222022}. CT can also show ventricular enlargement in normal pressure hydrocephalus. Together with clinical assessment and cerebrospinal fluid drainage tests, imaging helps select patients for shunt surgery. This treatment can improve symptoms and quality of life in up to 80\% of appropriately selected patients~\citep{damasceno2015neuroimaging}. Reports need to describe the location, size, and relevant effects of the abnormalities~\citep{european2011good}.

Chest CT evaluates pulmonary nodules, lung cancer, infection, and emphysema~\citep{hwang2020clinical}. CT pulmonary angiography can identify blood clots in the pulmonary arteries~\citep{moore2018imaging}. Serial CT examinations also allow changes in pulmonary nodule size to be measured~\citep{gavrielides2009noncalcified}. Lung cancer screening provides an example with evidence of a patient benefit. The National Lung Screening Trial enrolled high-risk current or former smokers aged 55--74. Three annual rounds of low-dose CT screening reduced lung-cancer mortality by 20.0\% relative to chest radiography in the initial analysis~\citep{national2011reduced}. This benefit reflected a screening program with subsequent diagnostic evaluation and treatment.

Abdominal and pelvic CT assesses urinary stones, acute appendicitis, bowel obstruction, and solid-organ tumors. In urinary stone disease, CT can locate stones and measure their size~\citep{brisbane2016overview}. In adults with suspected appendicitis, CT helps establish the diagnosis and distinguish it from other causes of abdominal pain~\citep{rud2019computed}. A meta-analysis found a lower rate of negative appendectomy, or removal of an appendix without appendicitis, with preoperative CT: 8.7\% versus 16.7\% with clinical evaluation alone~\citep{krajewski2011impact}. For bowel obstruction, CT can identify the obstruction level, likely cause, and associated complications. These findings help clinicians choose between operative and nonoperative management~\citep{nelms2021imaging}. For liver lesions, enhancement patterns help characterize cysts, hemangiomas, primary tumors, and metastases. For malignant lesions, size and vascular involvement also contribute to assessing disease extent~\citep{elbanna2021computed}. These observations support diagnostic assessment and care planning.

CT also contributes to the evaluation of bones, the spine, and major trauma. In appropriately selected trauma patients, it helps identify injuries involving several body regions. The anatomical coverage and contrast protocol depend on the suspected injuries and the patient's clinical condition~\citep{shyu2020acr}. Across organs, CT also supports cancer follow-up. Serial measurements are used to assess tumor burden and changes during treatment~\citep{eisenhauer2009new}. Accurate reporting therefore requires both a description of the current findings and a clear account of relevant changes~\citep{european2011good}. When prior images or reports are needed to assess change, the reporting task extends to longitudinal generation~\citep{hamamci2024ct2rep}.

\subsection{CT Reporting Workflow}
The clinical question guides CT interpretation. Before reviewing the images, the radiologist considers the reason for referral and relevant medical history. Prior examinations provide context when available. The examination technique and any image-quality limitations also affect interpretation~\citep{european2011good}. During image assessment, the radiologist examines the relevant structures and identifies abnormalities. Important negative findings are also recorded. Measurements and comparisons with prior examinations help describe size and change. Observations should specify the location and features relevant to the clinical question~\citep{european2011good}. Image analysis tools may assist with detection, segmentation, and measurement~\citep{hwang2020clinical,wasserthal2023totalsegmentator}.

Report formats vary, but commonly include findings and an impression. The findings describe the observations. The impression relates these observations to the clinical context. It addresses the referral question and gives the main interpretation or relevant diagnostic alternatives~\citep{european2011good}. CT2Rep was trained to draft findings alone, whereas BTB3D used both findings and impression for report generation~\citep{hamamci2024ct2rep,hamamci2026better}. Before release, the radiologist checks and signs the report. The final report communicates the interpretation to the referring clinician. Urgent findings may also require direct communication with that clinician~\citep{european2011good}. Figure~\ref{fig:ct-background} illustrates these stages and places optional AI assistance alongside image assessment and report drafting. In this illustrated workflow, the radiologist reviews the generated draft before finalizing the report.

CT reporting workload depends on examination volume and the time required for each case. The UNSCEAR assessment covered medical exposure during 2009--2018~\citep{chen2024summary}. The resulting estimate was about 400 million CT examinations per year worldwide~\citep{sabiniewicz2024redefining}. A separate analysis estimated 93 million examinations in the United States in 2023~\citep{smith2025projected}. Reporting time varies with anatomy, case complexity, reader experience, and workflow. One hospital study estimated average dictation times of about 16 minutes for chest CT and 18 minutes for abdominal CT~\citep{sexauer2022time}. These estimates cover the interval from the start of dictation to the first report save and describe that hospital's reporting workflow, rather than a universal CT reading time. For the 40 chest CT examinations in the Astra crossover study, the authors report that assistance reduced mean drafting time by 28.5\% for junior radiologists and 30.7\% for mid-level radiologists~\citep{wang2026astra}. These reductions concern drafting time in that study, rather than a measured change in total clinical workload.

\section{Task Overview and Development}
\label{sec:task-overview}

\subsection{Task Definition}
\label{sec:task-formulation}

CT report generation produces a radiology report from CT images. Let $V\in\mathbb{R}^{D\times H\times W}$ denote the input CT volume, where $D$, $H$, and $W$ count voxels along its depth, height, and width. We use $R$ for the target report and $\hat{R}$ for the generated report. A reporting model $f$ maps the CT volume to a report:
\begin{equation}
\hat{R}=f(V).
\label{eq:ct-report-generation}
\end{equation}
Here, $f$ represents the complete model, including visual processing and text generation. The task links findings in the volume with descriptions of their location, size, and appearance~\citep{european2011good}. For example, ``A 6 mm solid nodule is present in the right upper lobe'' conveys these attributes in one statement. The extensions below change the available information, the output, or the generation workflow.

Additional context $C$ may include the examination indication, relevant patient history, or prior reports. Retrieval-augmented methods may also use reports retrieved from similar cases~\citep{deng2025mvketr}. When this information is available, the task becomes
\begin{equation}
\hat{R}=f(V,C).
\label{eq:ct-report-clinical-context}
\end{equation}
The examination indication identifies the clinical question, while the patient history and prior reports provide background for interpreting the current images. For example, a referral for suspected infection gives the model the examination's clinical focus. Reports retrieved from similar cases supply reference descriptions and terminology.

Anatomical guidance uses information about organs or regions to support report generation~\citep{chen2025large}. A segmentation mask identifies image locations belonging to an organ or lesion, providing spatial information for extracting regional features. Masks can guide training and inference. When a mask $M$ is provided during inference, we write $\hat{R}=f(V,M)$.
For region $o$, let $R_o$ and $\hat{R}_o$ denote the target and generated descriptions:
\begin{equation}
\hat{R}_o=f(V,o).
\label{eq:ct-report-regional}
\end{equation}
For example, when $o$ denotes the liver, $\hat{R}_o$ describes liver-related findings. An anatomically structured report groups regional descriptions in a specified order. For $n$ regions $o_1,\ldots,o_n$, we write
\begin{equation}
\hat{R}=f(V)=(\hat{R}_{o_1},\ldots,\hat{R}_{o_n}).
\label{eq:ct-report-structured}
\end{equation}
An abdominal report may, for example, present liver findings first, followed by descriptions of the spleen and kidneys. Each entry collects observations about its corresponding region, giving the report an anatomical organization.

Longitudinal reporting uses prior examinations or reports to describe current findings and relevant changes~\citep{hamamci2024ct2rep}. Let $t$ index the current examination, $V_t$ denote its CT volume, and $P_t$ contain the available prior images or reports. The target report $R_t$ includes the relevant comparisons, and the generated report is
\begin{equation}
\hat{R}_t=f(V_t,P_t).
\label{eq:ct-report-longitudinal}
\end{equation}
The report may describe a finding as new, stable, larger, smaller, or resolved. For example, it may record that a pulmonary nodule has increased in diameter since the previous CT. Such comparisons connect the current findings with their course over time.

An agentic workflow coordinates calls to the reporting model and tools to gather evidence and revise a draft. MARCH, for example, assigns drafting, retrieval-supported revision, and review to separate agents~\citep{lin2026march}. Let $\mathcal{A}$ denote the overall workflow and $\mathcal{U}$ its collection of tools, such as segmentation or retrieval modules. The generated report is
\begin{equation}
\hat{R}=\mathcal{A}(V;f,\mathcal{U}).
\label{eq:ct-report-agentic}
\end{equation}
The workflow passes model and tool outputs between steps to support drafting and revision. For example, a segmentation tool can identify a region for measurement, and the resulting information can be used to revise its description in the report. These operations can be repeated as the draft is refined.

\subsection{Reporting Pipeline}
\label{sec:reporting-pipeline}

A common CT reporting pipeline extracts visual tokens from a volume, optionally compresses them, and projects their features into the report generator's embedding space. The generator produces report text using these embeddings and any available additional context $C$. For a preprocessed volume $V$, the stages are
\begin{equation}
\begin{aligned}
Z &= f_{\mathrm{enc}}(V),\qquad & Z_{\mathrm{c}} &= h_{\mathrm{comp}}(Z),\\
X &= g_{\mathrm{proj}}(Z_{\mathrm{c}}),\qquad & \hat{R} &= f_{\mathrm{gen}}(X,C).
\end{aligned}
\label{eq:ct-visual-pipeline}
\end{equation}
Here, $Z$ is the encoder's visual token sequence, $Z_{\mathrm{c}}$ is the sequence after optional compression, and $X$ contains the projected visual embeddings. Together, these stages form the complete reporting model $f$.
The encoder extracts image features from the CT volume. Volumetric encoders process patches or features with explicit 3D spatial structure. Slice-based routes encode individual slices or thin slabs and combine their features across the volume~\citep{hosseini2025slices,yu2026adapting}. These approaches can reuse pretrained 2D encoders and are sometimes described as 2.5D. Hybrid systems combine 2D and 3D features~\citep{shi2025med}. The resulting tokens may represent image patches, slices, or aggregated regions, depending on the encoder.

Compression controls the visual sequence length passed to the generator. Pooling, token selection, and learned aggregation can shorten this sequence~\citep{bai2024m3d,wu2025towards,lai2024e3d}. When compression is omitted, $Z_{\mathrm{c}}=Z$. Projection maps the feature vectors into the generator's input embedding space. A single module may perform both compression and projection.
The report generator $f_{\mathrm{gen}}$ combines the projected visual embeddings $X$ with any additional context $C$ to produce the report. It may be a task-specific decoder or an adapted pretrained language model~\citep{hamamci2024ct2rep,hamamci2026generalist}. The visual embeddings carry the image information used to describe findings, while the additional context supplies clinical background or reference examples. In an assisted reporting workflow, the generated report serves as a draft for a radiologist to review and correct.

\subsection{Development of CT Report Generation}
\label{sec:milestones}

\begin{figure}[t]
\centering
\resizebox{\textwidth}{!}{\input{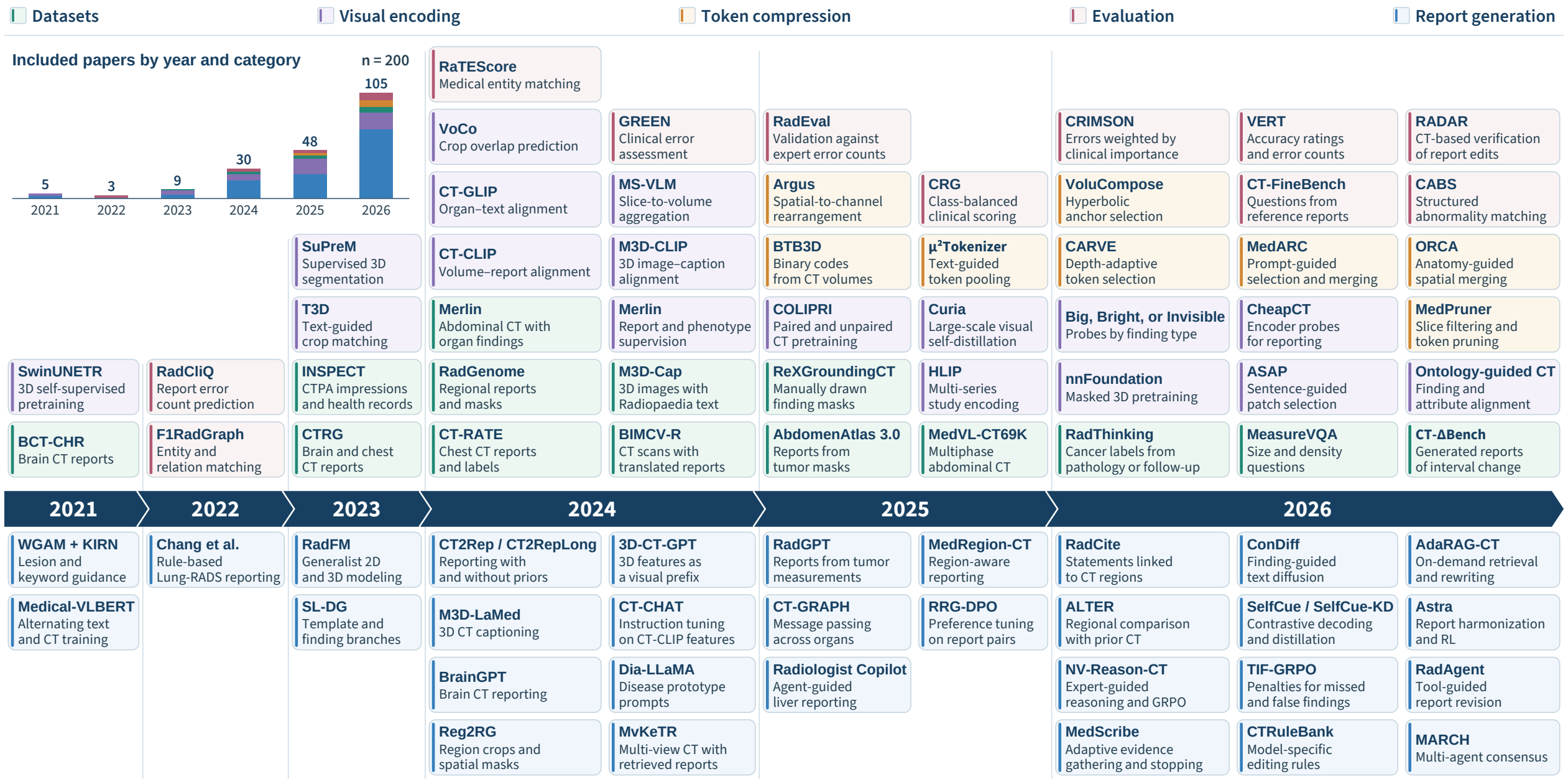}}
\caption{Selected developments in 3D CT report generation by year of first public description. The stacked bar chart shows the annual distribution of 200 papers by primary contribution, with each paper counted once.}
\label{fig:timeline}
\end{figure}
Figure~\ref{fig:timeline} traces selected developments in CT report generation. Earlier work on chest radiographs established image-to-text models that combined visual features with a report decoder. R2Gen, for example, used a memory-driven transformer to retain information during report generation~\citep{chen2020generating}. Extending this approach to CT required models to combine information across slices and represent findings in three dimensions. CT2Rep used volumetric visual features and an autoregressive decoder to generate chest CT reports~\citep{hamamci2024ct2rep}. Alongside native 3D models, slice-based approaches offered ways to adapt pretrained 2D encoders to volumetric inputs~\citep{lee2026read}.

A wider range of CT datasets and pretrained models became available during 2023--2024. RadFM and M3D supported report generation alongside other medical image--language tasks, providing models that could be adapted to several applications~\citep{wu2025towards,bai2024m3d}. CT-RATE paired chest CT scans with clinical reports, and CT-CLIP learned shared representations of volumes and report text~\citep{hamamci2026generalist}. Merlin combined abdominal CT, reports, and electronic health record information during pretraining~\citep{blankemeier2026merlin}. Together, these efforts expanded the data and pretrained representations available for CT reporting across anatomical regions.

As these resources became available, research increasingly examined the connection between individual findings and their anatomical regions. RadGenome added anatomical masks and region-linked text to CT-RATE, providing supervision beyond a whole-volume report pair~\citep{zhang2025development}. MedRegion-CT incorporated global and regional visual tokens, segmentation features, and patient-specific anatomical attributes into report generation~\citep{kyung2026regionawaremultimodallargelanguage}. At the same time, processing large volumes made the visual representation itself a focus of research. BTB3D learned compact volumetric tokens through image reconstruction and evaluated their use in report generation~\citep{hamamci2026better}. Together, these directions shifted attention toward the image evidence retained by the encoder and compression modules, as well as the language model used to describe it.

Another direction expanded the information and procedures used to produce a report. MvKeTR retrieved reports from similar cases to provide additional reference information~\citep{deng2025mvketr}. Longitudinal models addressed a different need: describing changes within the same patient. ALTER combined prior examinations and reports with regional comparisons to guide current reporting~\citep{li2026alter}. Research also explored explicit reasoning and iterative revision. NV-Reason-CT used radiologist-guided reasoning supervision followed by reinforcement learning, while MARCH assigned drafting, retrieval-based revision, and review to different agents~\citep{myronenko2026nvreasonct3dvisuallanguage,lin2026march}. These approaches extended the task from mapping a CT volume directly to text toward gathering additional evidence and organizing the steps used to generate or revise a report.

Evaluation developed alongside these modeling directions. Text similarity measures such as BLEU and ROUGE provided established ways to compare generated and reference wording~\citep{papineni2002bleu,lin2004rouge}. Later measures examined clinical content and errors more directly. GREEN identified and explained discrepancies between reports, with initial expert validation on chest radiographs~\citep{ostmeier-etal-2024-green}. CRG adjusted clinical label scoring for class imbalance in CT reporting~\citep{hamamci2025crg}. VERT examined report judgments across modalities and anatomical regions, including CT~\citep{bologna2026betteralignedllmjudges}. Clinical studies also began to assess the reporting workflow itself. Astra, for example, evaluated report drafting time and completeness in assisted CT reporting~\citep{wang2026astra}. This broadens the evidence sought from a reporting system to include both the accuracy of its output and its effect on radiologists' work.

\subsection{Main Challenges}
\label{sec:main-challenges}

Six challenges arise in developing and evaluating CT reporting systems, from preserving the evidence in a scan to determining whether a draft helps radiologists in clinical practice.

\paragraph{Preserving clinically relevant visual information.}
A reporting model must capture spatial relationships across the entire CT volume while retaining enough detail to characterize individual findings. Assessing the extent of a tumor, for example, may require both a view of the surrounding anatomy and a close inspection of the tumor boundary near a blood vessel. Resizing, slice selection and intensity preprocessing determine which spatial and attenuation details reach the encoder. Encoding and token compression can further limit the information available to the generator~\citep{bai2024m3d,hamamci2026better}. Higher resolution and longer visual sequences increase computational cost, and their benefits depend on encoder pretraining and how the generator uses the resulting features~\citep{baharoon2025exploring}.

\paragraph{Learning from limited and imperfect supervision.}
Clinical reports describe selected observations and rarely specify exactly which image regions support each statement~\citep{zhang2025development}. The radiologist may also have reviewed more series than the model receives. A report based on several contrast phases, for instance, may describe enhancement that a model cannot assess from a single phase~\citep{elbanna2021computed,blankemeier2026merlin,shui2025large}. Even an accurate report can therefore be a poor training target for the available images. Translation, automatically generated regional descriptions and predicted masks can introduce further errors~\citep{hamamci2026generalist,zhang2025development}. Frequent normal statements can also encourage models to produce generic reports that omit uncommon but clinically important findings~\citep{chen2025dia}.

\paragraph{Generating clinically accurate, complete and coherent reports.}
Recognizing an abnormality is only part of reporting it. A model can name the correct finding while assigning it an incorrect attribute or omitting a detail needed to interpret it~\citep{yuan2026ct,lin2026regulating}. When several lesions coexist, the report must associate each measurement with the correct lesion. Describing interval change also requires matching observations across examinations~\citep{li2026alter}. The impression must then summarize the findings relevant to the clinical question and convey the degree of uncertainty~\citep{european2011good}. A report can mislead the reader if the impression presents a tentative observation as a confirmed diagnosis.

\paragraph{Acquiring and verifying clinical evidence.}
The value of additional information depends on the claim a system needs to verify. A retrieved report from another patient can guide wording, but only evidence from the patient under examination can establish whether a lesion has grown~\citep{deng2025mvketr,li2026alter}. Systems that use tools or multiple agents must decide when to seek more evidence, how to resolve conflicting observations and when to stop revising a draft~\citep{lin2026march,liang2026learningrulebankrevise}. An incorrect segmentation can lead to an erroneous measurement. A system that checks only statements already in the draft may also fail to discover an omitted finding.

\paragraph{Evaluating report quality and comparing reporting systems.}
Two reports can express the same clinical judgment in different words. Conversely, changing a single word can reverse a diagnosis while leaving most of the text unchanged. Automated measures vary in their sensitivity to such errors~\citep{yuan2026ct,bologna2026betteralignedllmjudges}. When a generated report describes a finding absent from the reference, resolving the disagreement may require reviewing the images. Even studies using the same dataset may differ in their inputs, test populations, reporting targets and scoring procedures~\citep{myronenko2026nvreasonct3dvisuallanguage,liang2026selfcue,lee2026closingperceptionreportgapchest}. These differences make it difficult to determine how much of a reported improvement is attributable to model design.

\paragraph{Generalization and clinical utility.}
Patient populations, acquisition protocols and reporting practices vary across institutions. These differences can affect both the visual evidence a model receives and the descriptions it is expected to generate~\citep{blankemeier2026merlin,wang2026astra}. Even a system that performs consistently across sites may provide little benefit if radiologists spend as much time checking and correcting drafts as they would writing reports independently. Time savings can also vary with the anatomy examined and the reader's experience~\citep{wang2026astra}. Assessing clinical utility therefore requires comparing total reporting time and the frequency and severity of errors in signed reports with and without assistance.

\section{Datasets}
\label{sec:datasets}

\begin{figure}[!ht]
\centering
\includegraphics[width=\textwidth]{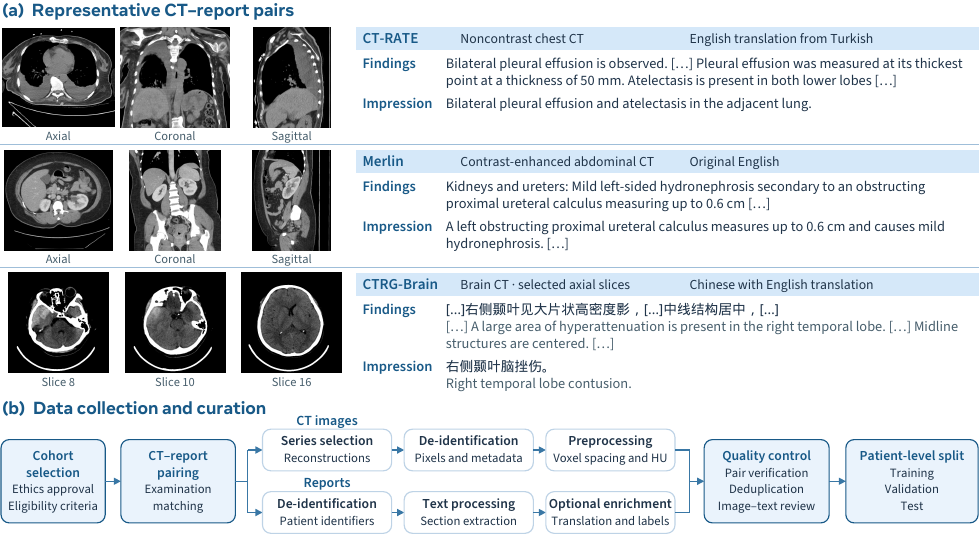}
\caption{Representative CT--report pairs and dataset curation.
(a) Multiplanar views from CT-RATE~\citep{hamamci2026generalist}
and Merlin~\citep{blankemeier2026merlin}, and selected axial
slices from CTRG-Brain~\citep{su2025clearview,tang2024work}.
(b) A typical data collection and curation workflow.}
\label{fig:dataset-examples-curation}
\end{figure}

A radiologist may interpret several contrast phases of a CT examination, yet only one phase may be available to a report generation model. In such cases, the reference report can describe findings that are difficult to assess from the model's input. Comparing datasets therefore requires considering both the imaging evidence they preserve and the reports or annotations they provide. Figure~\ref{fig:dataset-examples-curation} illustrates representative CT--report pairs and their curation, and Table~\ref{tab:datasets} summarizes the available resources.

\subsection{Dataset Overview}
\label{sec:ct-report-datasets}

Datasets covering the same anatomy can differ in both acquisition protocol and reporting scope. CT-RATE pairs noncontrast chest CT with findings and impressions, whereas INSPECT provides only the impressions from CT pulmonary angiography (CTPA) reports~\citep{hamamci2026generalist,huang2023inspect}. In abdominal CT, Merlin selects one series per examination, whereas MedVL-CT69K includes scans from multiple acquisition phases~\citep{blankemeier2026merlin,shui2025large}.

The form in which CT images are released affects what researchers can infer from them. Figure~\ref{fig:dataset-examples-curation}(a) shows three orthogonal views of each CT-RATE and Merlin volume. For CTRG-Brain, we show three axial slices because the release we examined provided individual images~\citep{tang2024work,SU2025103240}. An ordered stack of slices can show how a finding extends across adjacent images. Measuring its extent in millimeters, however, requires spatial calibration, and measuring attenuation in Hounsfield units requires calibrated intensities~\citep{liang2026cheap}. Neither property is guaranteed by storing the images as a three-dimensional array. The distinction between the released data and the model input also matters. For example, MEPNet uses 24 slices per BCT-CHR report~\citep{zhang2025mepnet}. This sampling choice does not establish how many slices were available in the original examination.

\begin{table}[p]
\centering
\scriptsize
\setlength{\tabcolsep}{2pt}
\hypersetup{urlcolor=surveyaccent}
\caption{Datasets and related resources for 3D CT report generation. Size denotes the number of CT scans unless otherwise specified in the notes.}
\label{tab:datasets}
\overviewfont
\newcommand{\datasetentry}[3]{\overviewlabel{#1}\par{\color{metafg!80!white}#2, #3}}
\newcommand{\datasetgroup}[1]{\overviewgroup{8}{#1}}
\newcommand{\addon}{$^{*}$}
\begin{tabularx}{\linewidth}{@{}L{.171}L{.078}L{.102}L{.060}>{\raggedleft\arraybackslash}p{.130\linewidth}@{\hspace{6.5pt}}L{.074}L{.080}Y@{}}
\toprule
\overviewlabel{Dataset} & \overviewlabel{Anatomy} & \overviewlabel{Image\newline representation} & \overviewlabel{IV\newline contrast} & \overviewlabel{Size / patients} & \overviewlabel{Original\newline language} & \overviewlabel{Access} & \overviewlabel{Notes} \\
\midrule
\addlinespace[3pt]
\datasetgroup{Source datasets}
\addlinespace[1.8pt]
\datasetentry{CTRG-Chest}{Tang et al.}{2023~\citep{tang2024work,SU2025103240}} & Chest & --- & --- & 1,804 / --- & Chinese & \href{https://github.com/tangyuhao2016/CTRG}{Public} & Cases with multiple CT slices and a Chinese report. \\
\addlinespace[1.8pt]
\datasetentry{INSPECT}{Huang et al.}{2023~\citep{huang2023inspect}} & Chest & 3D volumes & Yes & 23,248 / 19,402 & English$^\dagger$ & \href{https://som-shahlab.github.io/inspect-website/}{Controlled} & CTPA impressions, electronic health records and outcomes. \\
\addlinespace[1.8pt]
\datasetentry{CT-RATE}{Hamamci et al.}{2024~\citep{hamamci2026generalist}} & Chest & 3D volumes & No & 25,692 / 21,304 & Turkish & \href{https://huggingface.co/datasets/ibrahimhamamci/CT-RATE}{Public} & Findings, impressions and 18 abnormality labels. \\
\addlinespace[1.8pt]
\datasetentry{BUH}{Zhong et al.}{2025~\citep{zhong2025vision}} & Chest & 3D volumes & Yes & 59,754 / 19,565 & English$^\dagger$ & Private & CTPA reports; prognosis evaluated in 917 patients with pulmonary embolism. \\
\addlinespace[1.8pt]
\datasetentry{Multicenter CCTA}{Ye et al.}{2026~\citep{ye2026multicenter}} & Heart & 3D series & Yes & 818 / 818 & --- & --- & Patient--report pairs covering 3,021 coronary CT series. \\
\addlinespace[1.8pt]
\datasetentry{BCT-CHR}{Yang et al.}{2021~\citep{9669626,zhang2025mepnet}} & Brain & --- & --- & 2,048 / --- & Chinese & --- & Report count. MEPNet uses 24 slices per report. \\
\addlinespace[1.8pt]
\datasetentry{CTRG-Brain}{Tang et al.}{2023~\citep{tang2024work,SU2025103240}} & Brain & Axial slices & --- & 10,009 / --- & Chinese & \href{https://github.com/tangyuhao2016/CTRG}{Public} & Cases with Chinese reports and English labels. \\
\addlinespace[1.8pt]
\datasetentry{3D-BrainCT}{Li et al.}{2024~\citep{li2025towards}} & Brain & 3D volumes & --- & 18,885 / 9,689 & --- & \href{https://www.nature.com/articles/s41467-025-57426-0}{Controlled} & Scan--report pairs from an Alzheimer's disease cohort. \\
\addlinespace[1.8pt]
\datasetentry{HEADLINE}{Foltyn-Dumitru et al.}{2026~\citep{foltyn_dumitru_2026_19851826,KacSan_FiReGen_MICCAISAT2026}} & Head & 3D volumes & No & 16,468 / 10,488 & --- & \href{https://headline26.grand-challenge.org/}{Controlled} & Training cohort only. Challenge applications are closed. \\
\addlinespace[1.8pt]
\datasetentry{Merlin}{Blankemeier et al.}{2024~\citep{blankemeier2026merlin}} & Abdomen, pelvis & 3D volumes & Mixed & 25,494 / 18,317 & English & \href{https://github.com/StanfordMIMI/Merlin/blob/main/documentation/download.md}{Controlled} & Organ-specific findings and clinical labels. One series per exam. \\
\addlinespace[1.8pt]
\datasetentry{AbdomenAtlas 3.0}{Bassi et al.}{2025~\citep{bassi2025radgpt}} & Abdomen & 3D volumes & Mixed & 9,262 / --- & --- & \href{https://github.com/MrGiovanni/RadGPT}{Public} & Volumes with tumor masks; 9,261 nonempty reports in inspected metadata. \\
\addlinespace[1.8pt]
\datasetentry{MedVL-CT69K}{Shui et al.}{2025~\citep{shui2025large}} & Abdomen & 3D volumes & Mixed & 272,124 / 69,086 & --- & --- & Multiphase CT with each acquisition phase counted separately. \\
\addlinespace[1.8pt]
\datasetentry{Gastric-X}{Lu et al.}{2026~\citep{lu2026gastricxmultimodalmultiphasebenchmark}} & Abdomen & 3D volumes & Mixed & $\sim$1,700 / --- & --- & \href{https://huggingface.co/datasets/HaoChen2/Gastric-X}{Public} & Multiphase CT cases with endoscopy reports and tumor annotations. \\
\addlinespace[1.8pt]
\datasetentry{AMOS-MM}{Ji et al.}{2024~\citep{ji2024amosmm,li2024vit3d}} & Chest, abdomen, pelvis & 3D volumes & --- & 2,088 / --- & Chinese & \href{https://era-ai-biomed.github.io/amos/dataset.html}{Public} & Image count. Public subset: 1,687 training and validation records. \\
\addlinespace[1.8pt]
\datasetentry{M3D-Cap}{Bai et al.}{2024~\citep{bai2024m3d}} & Multiple & 3D arrays & --- & 120,092 / --- & --- & \href{https://www.modelscope.cn/datasets/GoodBaiBai88/M3D-Cap}{Public} & 3D images paired with 42,496 Radiopaedia texts. \\
\addlinespace[1.8pt]
\datasetentry{RadThinking}{Li et al.}{2026~\citep{li2026radthinking}} & Chest, abdomen, pelvis & 3D volumes & --- & 20,362 / 9,131 & --- & \href{https://huggingface.co/datasets/wenxuanchelsea/RadThinking}{Demo} & Longitudinal reports and tumor masks. One patient directory listed. \\
\addlinespace[1.8pt]
\datasetentry{BIMCV-R}{Chen et al.}{2024~\citep{chen2024bimcv}} & --- & 3D volumes & --- & 8,069 / --- & Spanish & \href{https://huggingface.co/datasets/cyd0806/BIMCV-R}{Public} & CT--report pairs with reviewed translations. Disease labels for a subset. \\
\addlinespace[3pt]
\datasetgroup{Derived resources}
\addlinespace[1.8pt]
\datasetentry{RadGenome-Chest\allowbreak CT}{Zhang et al.}{2024~\citep{zhang2025development}} & Chest & 3D volumes & No & 25,692 / 21,304 & Turkish & \href{https://huggingface.co/datasets/RadGenome/RadGenome-ChestCT}{Public} & CT-RATE: anatomical masks, regional reports and QA pairs. \\
\addlinespace[1.8pt]
\datasetentry{3D-RAD}{Gai et al.}{2025~\citep{gai20263d}} & Chest & 3D arrays & No & 16,188 / 11,255 & Turkish & \href{https://huggingface.co/datasets/Tang-xiaoxiao/3D-RAD}{Public} & CT-RATE: six QA tasks, including temporal comparisons. \\
\addlinespace[1.8pt]
\datasetentry{ReXGroundingCT v1}{Baharoon et al.}{2025~\citep{baharoon2026rexgroundingct}} & Chest & 3D volumes & No & 3,142 / --- & Turkish & \href{https://huggingface.co/datasets/rajpurkarlab/ReXGroundingCT}{Public}\addon & CT-RATE: volumes with 8,028 manually segmented findings. \\
\addlinespace[1.8pt]
\datasetentry{CT-$\Delta$Bench}{Tang et al.}{2026~\citep{tang2026ct}} & Chest & 3D volumes & No & 5,614 / 2,807 & Turkish & \href{https://github.com/LaplaceLab/CT-DeltaBench}{Public}\addon & CT-RATE: 2,807 exam pairs with generated change reports. \\
\addlinespace[1.8pt]
\datasetentry{Merlin Plus}{Bassi et al.}{2026~\citep{bassi2026merlin}} & Abdomen, pelvis & 3D volumes & Mixed & 25,494 / 18,317 & English & \href{https://huggingface.co/datasets/AbdomenAtlas/MerlinPlus}{Public}\addon & Parent Merlin cohort; coverage varies by annotation type. \\
\addlinespace[1.8pt]
\datasetentry{MeasureVQA}{Liang et al.}{2026~\citep{liang2026cheap}} & Chest, abdomen, pelvis & 3D volumes & Mixed & 46,055 / --- & Multiple & \href{https://huggingface.co/datasets/LiangRenjie/MeasureVQA}{Public}\addon & CT-RATE and Merlin: quantitative QA. Size estimated from file names. \\
\addlinespace[3pt]
\datasetgroup{Aggregated datasets}
\addlinespace[1.8pt]
\datasetentry{CT-3DRRG}{Liu et al.}{2025~\citep{liu2025argus}} & Multiple & 3D volumes & Mixed & 49,849 / --- & Multiple & --- & Published total; CT-RATE, BIMCV-R and INSPECT rows sum to 51,413. \\
\addlinespace[1.8pt]
\datasetentry{CT-3DVLP}{Liu et al.}{2025~\citep{liu2025t3d}} & Multiple & 3D volumes & Mixed & 52,639 / --- & Multiple & --- & Filtered CT--report pairs from CT-RATE, BIMCV-R and INSPECT. \\
\addlinespace[1.8pt]
\datasetentry{CTRgDB}{Wang et al.}{2026~\citep{wang2026astra}} & Multiple & 3D volumes & Mixed & 90,678 / --- & Multiple & --- & CT--report pairs from CT-RATE, BIMCV-R, INSPECT, Merlin and AbdomenAtlas 3.0. \\
\bottomrule
\end{tabularx}
\par\smallskip\raggedright
\overviewlabel{Notes:} Sizes follow the original publications unless stated otherwise. Original language refers to source reports before translation. $^\dagger$\,Language inferred from study materials. $^{*}$\,Separate access to parent images is required. A dash indicates unavailable or inapplicable information.
\end{table}

Dataset size depends on what is counted and how examinations are reused. CT-RATE contains 50,188 reconstructed volumes from 25,692 examinations of 21,304 patients~\citep{hamamci2026generalist}. Conversely, each of the 2,807 longitudinal comparisons in CT-$\Delta$Bench requires two examinations~\citep{tang2026ct}. Table~\ref{tab:datasets} groups resources by how they use the underlying examinations. Source datasets provide CT images and associated text or clinical information. Derived resources add supervision to existing examinations, as when RadGenome adds anatomical masks and regional descriptions to CT-RATE~\citep{zhang2025development}. Aggregated datasets pool multiple collections, as CT-3DVLP does with CT-RATE, BIMCV-R, and INSPECT~\citep{liu2025t3d}. Summing these dataset sizes would count some examinations more than once. Even distinct examinations may come from the same patient.

\FloatBarrier
\subsection{Reports and Annotations}
\label{sec:supervision-sources}

Clinical reports provide radiologists' descriptions and interpretations of the CT examination. CT-RATE includes findings and impressions, while Merlin also groups findings by anatomical region~\citep{hamamci2026generalist,blankemeier2026merlin}. The reporting target may include the full report or selected sections. CT-RATE's reports were translated from Turkish into English using Google Translate, and bilingual final-year medical students reviewed and corrected all translations~\citep{hamamci2026generalist}. The CT-RATE report shown in Fig.~\ref{fig:dataset-examples-curation}(a) is an English translation. BIMCV-R uses GPT-4 to translate Spanish reports into English, with human proofreading. Medical professionals separately provide disease annotations for a subset of its cases~\citep{chen2024bimcv}. Table~\ref{tab:datasets} lists the original report language, which may differ from the language of the released text. English regional descriptions generated from CT-RATE, for example, are distinct from the original Turkish reports.

Additional annotations connect report statements to image regions and measurements. RadGenome pairs automatically generated anatomical masks with regional descriptions and questions derived from CT-RATE reports. The regional reports and question--answer pairs in its validation set are manually verified~\citep{zhang2025development}. ReXGroundingCT pairs findings extracted from reports with manual spatial annotations. Its training set uses two protocols: radiologists review masks drawn by professional annotators and correct them when needed, while medical students receive task-specific training and radiologist supervision. Board-certified radiologists annotate its validation and test cases~\citep{baharoon2026rexgroundingct}. In AbdomenAtlas 3.0, radiologists correct tumor masks and verify that structured reports describe the revised annotations and their measured attributes~\citep{bassi2025radgpt}. MeasureVQA derives quantitative answers from masks and calibrated image intensities, while its disease targets are extracted from reports~\citep{liang2026cheap}.

Other training targets are created by rewriting reports or generating new descriptions. Reports can be transformed into regional statements, instructions, and reasoning traces~\citep{zhang2025development,wald2026comprehensive,10.1007/978-3-032-04971-1_1,li2025medvista3d}. Med3DInsight generates descriptions from image slices~\citep{chen2025enhancing}. CT-$\Delta$Bench synthesizes interval-change reports from serial source reports. For 50 validation cases, two physicians independently checked both the synthesized reports and the extracted change events against the source reports~\citep{tang2026ct}.
Diagnostic references can also draw on clinical evidence beyond the radiology report. RadThinking constructs cancer-screening question--answer pairs using pathology for cancer-positive patients and documented cancer-free follow-up for healthy controls. Clinical reporting standards define rules for combining findings. Radiology residents produce initial tumor masks, two board-certified radiologists independently review each case, and another radiologist resolves annotation disagreements. In a 200-patient validation cohort, eight radiologists reviewed matched lesion pairs and agreed with the automatic labels for interval change in 95.9\% of assessments~\citep{li2026radthinking}. Pathology and follow-up supply reference labels, while task inputs use information available at imaging time.

\subsection{Data Quality and Bias}
\label{sec:data-quality}

Image preparation affects which information remains available for learning. M3D uses min--max normalization, while VELVET-Med filters M3D-Cap scans with disordered slice sequences or too few slices~\citep{bai2024m3d,zhang2025velvet}. HU-based targets require calibrated intensities or a documented conversion back to HU, and physical measurements require voxel spacing~\citep{liang2026cheap}. Resampling to a specified voxel spacing and resizing to a fixed grid can yield arrays of identical dimensions that cover different physical extents. To make the image preparation in Fig.~\ref{fig:dataset-examples-curation}(b) reproducible, studies should document slice order, orientation, voxel spacing, field of view and intensity transformations alongside the final input dimensions. Augmentation must also preserve agreement between images and reports. For example, a left--right flip requires corresponding changes to laterality in the paired text.

Clinical reports describe selected observations and interpretations. An unmentioned finding may be absent from the image, overlooked, or outside the reporting scope. AbdomenAtlas 3.0 illustrates how reports generated from annotations can add measurements and tumor attributes that are missing from routine reports~\citep{bassi2025radgpt}. An unmentioned finding should therefore not automatically become a negative label for the image. Report-derived targets teach models what was documented, including reporting priorities and omissions. Image review is needed to determine whether an omitted statement corresponds to a visible finding that should have been reported.

\begin{samepage}
Errors in extracting or generating annotations are distinct from omissions in the original report. Yamagishi et al.~\citep{Yamagishi_2026} identify disagreements between CT-RATE labels and their source reports and use radiologist review to assess revised labels. Their review checks agreement with report text, so it cannot recover findings absent from that text. Translation, regional text generation, and automatic masks add further opportunities for error~\citep{hamamci2026generalist,zhang2025development}. Rewriting can also alter uncertainty or turn unmentioned findings into negative statements. Quality assessment should identify whether clinicians checked the images, the source text, the generated targets, or their correspondence, and whether review covered the full collection or a subset. The review protocols in ReXGroundingCT and CT-$\Delta$Bench illustrate this distinction~\citep{baharoon2026rexgroundingct,tang2026ct}. Using one automatic pipeline for both training labels and evaluation can leave its shared errors undetected.
\par\end{samepage}

Clinical coverage depends on acquisition protocol, institution, and patient selection. CT-RATE contains noncontrast chest CT from one hospital, whereas the released Merlin cohort was selected from an emergency department~\citep{hamamci2026generalist,blankemeier2026merlin}. Noncontrast examinations do not directly test findings that depend on contrast enhancement, and CTPA and abdominal CT introduce different reporting requirements~\citep{zhong2026abn,bassi2025radgpt}. Cardiac CT resources also differ in their reporting targets~\citep{hu2025cardiac,10821939}. In a four-center coronary CT angiography benchmark, 3,021 series correspond to 818 patient--report pairs, with reports organized by vessel or segment~\citep{ye2026multicenter}. In Table~\ref{tab:datasets}, Mixed denotes both enhanced and noncontrast scans. Patient characteristics, referral setting, eligibility criteria, and exclusions are also needed to judge how well a cohort represents an intended use~\citep{doi:10.1148/ryai.240300}. If the source report used clinical information or image series missing from the released inputs, some target statements may not be inferable from those inputs.

Reporting practices also vary across cohorts. In the processed CT-3DRRG collection, Argus reports mean lengths of 201.40 tokens for CT-RATE, 97.19 for BIMCV-R and 48.71 for INSPECT~\citep{liu2025argus}. Reporting results separately by source helps reveal differences in performance across reporting styles and lengths that a pooled score may conceal.

Finding frequency, lesion size, and annotation completeness are separate aspects of coverage. When common findings or normal statements dominate, aggregate scores can conceal poor sensitivity to uncommon or small abnormalities. Report-derived prevalence also reflects what clinicians documented. Annotation protocols introduce another distinction: ReXGroundingCT limits training labels to at most three representative instances of each finding, while its validation and test protocol requires all visible instances of each selected finding~\citep{baharoon2026rexgroundingct}. Evaluation should account for such differences and, where annotations permit, separate performance by finding frequency, lesion size, IV contrast status, and acquisition protocol. Adding masks or text to existing scans increases annotation depth but does not broaden the patient population.

\subsection{Data Access and Splits}
\label{sec:data-access-counting}

Data access concerns the CT images, reports, and additional annotations separately. In Table~\ref{tab:datasets}, Public denotes access without individual approval, Controlled requires approval from the provider, and Private denotes data unavailable to external researchers. Demo indicates a sample release. The notes identify partial releases and closed application periods. Merlin documents approval-based access, while 3D-BrainCT requires institutional ethics and data-sharing approvals~\citep{blankemeier2026merlin,li2025towards}. A public release of additional annotations may still require separate access to the parent images and reports, as for Merlin Plus~\citep{bassi2026merlin}. The ReXGrounding challenge, for example, provides test findings but withholds the corresponding masks~\citep{baharoon2026groundingradiologyreports3d}.

Paired data preparation must protect patient information while keeping the CT and report correctly linked. As illustrated in Fig.~\ref{fig:dataset-examples-curation}(b), de-identification applies to both image data and report text. CT-RATE removes identifying information from reports and imaging metadata, with further review of translated text~\citep{hamamci2026generalist}. Preparation should also address identifying text embedded in image pixels. For longitudinal data, replacement patient and examination identifiers must remain consistent across images and reports, and transformed dates must preserve the order and time intervals needed by the task. Release documentation should describe these transformations and the retained links.

\begin{samepage}
Training, development, and test sets should be separated by patient, keeping repeated examinations and reconstructions from the same patient together. Overlap checks must also follow cases across source datasets, added annotations, instruction corpora, and pooled collections. For example, CT-RATE examinations are reused by RadGenome and included in CT-3DVLP~\citep{zhang2025development,liu2025t3d}. Splitting each resource independently can therefore place the same patient or examination on both sides of an evaluation. Studies should provide source versions, split manifests, and the identifiers or checks used to detect overlap. If patient identifiers are unavailable, the limits of the checks should be stated. Model selection uses the development set, while the test set is reserved for final evaluation.
\par\end{samepage}

\FloatBarrier

\section{Evaluation Metrics and Protocols}
\label{sec:evaluation}

A CT report can name the correct lesion but assign it to the wrong lung or give its diameter in the wrong units. Conversely, two reports can describe the same findings in different words. To interpret a score difference, we need to know which discrepancies the metric captures and whether the systems were evaluated under comparable conditions. We examine how metrics represent report content, trace their responses to individual errors, and review the evidence for their clinical validity before considering comparisons across studies.

\subsection{Evaluation Metrics}
\label{sec:report-metrics}

The metrics in Table~\ref{tab:metrics} differ in what they compare: the language of the reports, clinical information extracted from them, or judgments made by a language model. Composite metrics combine these sources of evidence. For example, RadCliQ uses regression to predict radiologist error counts from BLEU, BERTScore, CheXbert similarity, and RadGraph F1~\citep{yu2023evaluating}.
Text similarity measures reward shared wording or meaning in context. BLEU and ROUGE compare word sequences~\citep{papineni2002bleu,lin2004rouge}, METEOR also recognizes synonyms~\citep{banerjee2005meteor}, and CIDEr gives more weight to phrases that are uncommon across references~\citep{vedantam2015cider}. BERTScore compares contextual token embeddings~\citep{zhang2020bertscoreevaluatingtextgeneration}. In a long CT report, a single change in laterality or size can leave most of these matches intact.

Extractor-based matching makes the clinical information being compared explicit. Clinical-F1 (CE-F1) measures agreement between abnormality labels extracted from generated and reference reports. Examples include CheXpert and CheXbert labels for chest radiographs~\citep{boag2020baselines,chen2020generating,smit2020combining} and 18 RadBERT labels for CT-RATE~\citep{yan2022radbert,hamamci2026generalist}. CRG weights matches and errors by label prevalence~\citep{hamamci2025crg}. A label can establish agreement on the presence of a nodule without identifying which nodule a measurement describes. RadGraph represents entities and their relations~\citep{jain2021radgraph}. F1RadGraph varies how strictly relations must match~\citep{delbrouck2022improving}, whereas Yu et al.~\citep{yu2023evaluating} average separate entity and relation F1 scores. Other approaches match entity embeddings or category-specific terms~\citep{zhao2024ratescore,li2025towards}. In each case, the comparison depends on what the extractor recognizes.

LLM-as-Judge methods differ in how much of the evaluation a reader can inspect. CABS exposes structured abnormalities, CT-FineBench uses questions derived from the reference, and AgentsEval links evaluation criteria to supporting text~\citep{lin2026regulating,yuan2026ct,fu2026agentseval}. Other evaluators count significant errors, propose corrections, or weight discrepancies by clinical importance~\citep{ostmeier-etal-2024-green,huang2024fineradscore,baharoon2026crimson}. VERT estimates overall quality alongside error counts~\citep{bologna2026betteralignedllmjudges}. These approaches can assess details outside a fixed label set, but the evaluator must still identify the discrepancy and give it appropriate weight.

\begin{table}[!htbp]
\centering
\caption{Comparison of metrics for evaluating generated radiology reports.}
\label{tab:metrics}
\scriptsize
\setlength{\tabcolsep}{4pt}
\overviewfont
\newcommand{\metricentry}[2]{\addlinespace[2pt]\overviewlabel{#1}\par{\color{metafg!80!white}#2}}
\newcommand{\metricfamily}[1]{\overviewgroup{4}{#1}}
\begin{tabularx}{\linewidth}{@{}L{.18}L{.265}L{.235}Y@{}}
\toprule
\overviewlabel{Metric} & \overviewlabel{Scoring method} & \overviewlabel{Strengths} & \overviewlabel{Limitations} \\
\midrule
\metricfamily{Text Similarity}
\metricentry{BLEU}{Papineni et al., 2002~\citep{papineni2002bleu}} & BLEU measures n-gram precision, limits repeated matches to their reference counts, and penalizes short reports. & Matches between longer phrases give an indirect measure of local fluency. & Rewording a correct finding can lower the score more than changing a key measurement. \\[3pt]
\metricentry{ROUGE}{Lin, 2004~\citep{lin2004rouge}} & ROUGE-1 compares words and ROUGE-2 compares adjacent word pairs. ROUGE-L finds the longest shared word sequence, allowing gaps. & Recall shows how much of the reference wording the generated report includes. & Reports can share most words but differ in diagnosis, location, or severity. \\[3pt]
\metricentry{METEOR}{Banerjee and Lavie, 2005~\citep{banerjee2005meteor}} & METEOR matches words exactly, by stem, or by synonym. It combines precision and recall and penalizes breaks in the alignment. & It gives credit for some changes in wording and accounts for word order. & Its synonym lists may miss medical terms that mean the same thing. \\[3pt]
\metricentry{CIDEr}{Vedantam et al., 2015~\citep{vedantam2015cider}} & CIDEr uses cosine similarity to compare n-gram counts weighted by TF-IDF. & Phrases that appear in many reference reports carry less weight than more distinctive phrases. & A phrase can be rare in the reference reports without being clinically important. \\[3pt]
\metricentry{BERTScore}{Zhang et al., 2020~\citep{zhang2020bertscoreevaluatingtextgeneration}} & BERTScore uses contextual embeddings to match each token to the most similar token in the other report. & Different words can receive credit when they have similar meanings in context. & A report can score highly even if it gives the wrong measurement or changes ``effusion'' to ``no effusion.'' \\[3pt]
\metricfamily{Extractor-Based Matching}
\metricentry{Clinical-F1}{Smit et al., 2020~\citep{smit2020combining}\par Hamamci et al., 2026~\citep{hamamci2026generalist}} & A labeler identifies which abnormalities each report describes as present. F1 measures agreement on these labels. & Reports can agree on a finding even when they describe it in different words. & A label for nodule presence alone cannot capture errors in size or location. \\[3pt]
\metricentry{F1RadGraph}{Delbrouck et al., 2022~\citep{delbrouck2022improving}} & F1 measures agreement on extracted clinical entities. Some variants also compare relations between entities. & Complete matching can check whether both reports link a finding to the same body part. & Extraction errors affect the score. Partial matching checks whether a link exists but can miss a link to the wrong site. \\[3pt]
\metricentry{RaTEScore}{Zhao et al., 2024~\citep{zhao2024ratescore}} & RaTEScore matches clinical entities by embedding similarity. The type of each entity affects its weight and any penalty. & It can recognize medical synonyms and distinguish between the presence and absence of a finding. & Matching each measurement separately can miss a swap in the sizes of two nodules. \\[3pt]
\metricentry{CRG}{Hamamci et al., 2025~\citep{hamamci2025crg}} & CRG uses label frequencies to weight rewards for correct findings and penalties for missed or false findings. & The score does not rise simply because both reports agree that many abnormalities are absent. & How common a finding is does not necessarily indicate how serious it is to miss it. \\[3pt]
\metricentry{FORTE}{Li et al., 2025~\citep{li2025towards}} & FORTE matches keywords and synonyms and computes F1 separately for degree, landmark, feature, and impression. & Separate scores can show whether reports agree on a finding's features but differ on its severity. & A correct description may lose credit if it uses terms missing from the keyword and synonym lists. \\[3pt]
\metricfamily{LLM-as-Judge}
\metricentry{FineRadScore}{Huang et al., 2024~\citep{huang2024fineradscore}} & A language model reviews the report line by line, suggests corrections, and rates the severity of each error. & Readers can see which lines need revision and how serious each error may be. & The model may suggest unnecessary edits when only the writing style differs. \\[3pt]
\metricentry{GREEN}{Ostmeier et al., 2024~\citep{ostmeier-etal-2024-green}} & GREEN divides the number of matched findings by the total number of matched findings and clinically significant errors. & Error counts and explanations show which mistakes lowered the score. & All errors judged clinically significant count equally, even when some are more serious than others. \\[3pt]
\metricentry{AgentsEval}{Fu et al., 2026~\citep{fu2026agentseval}} & Agents work in sequence to decide what to check, find the relevant evidence, and score agreement. & Readers can review what the agents checked and the evidence they used. & If the first agent overlooks a clinical detail, later agents may never check it. \\[3pt]
\metricentry{CABS}{Lin et al., 2026~\citep{lin2026regulating}} & CABS organizes abnormalities into fields such as organ, finding, and location. It compares these fields and organ coverage. & It distinguishes an omitted organ from an error in the description of a finding. & When extracting or matching findings, the model may assign a location or other detail to the wrong abnormality. \\[3pt]
\metricentry{CRIMSON}{Baharoon et al., 2026~\citep{baharoon2026crimson}} & CRIMSON weights errors in findings and their attributes by clinical importance. & Missing an important finding can lower the score more than a small error in its description. & Some errors receive no penalty and therefore do not affect the score. \\[3pt]
\metricentry{CT-FineBench}{Yuan et al., 2026~\citep{yuan2026ct}} & CT-FineBench asks questions about findings in the reference report. It grades answers from the generated report against reference answers. & Each answer shows whether the report describes a specific detail, such as lesion size, correctly. & An invented finding may go unnoticed if no question asks about it. \\[3pt]
\metricentry{VERT}{Bologna et al., 2026~\citep{bologna2026betteralignedllmjudges}} & A language model rates the overall accuracy of the report and counts errors. & It can evaluate findings beyond a fixed list of abnormalities. & The model may give a high rating even when it overlooks a missing finding. \\
\bottomrule
\end{tabularx}
\end{table}

\FloatBarrier
\subsection{Metric Calculation and Interpretation}
\label{sec:metric-calculation}

\begin{figure}[!htbp]
\centering
\includegraphics[width=\textwidth]{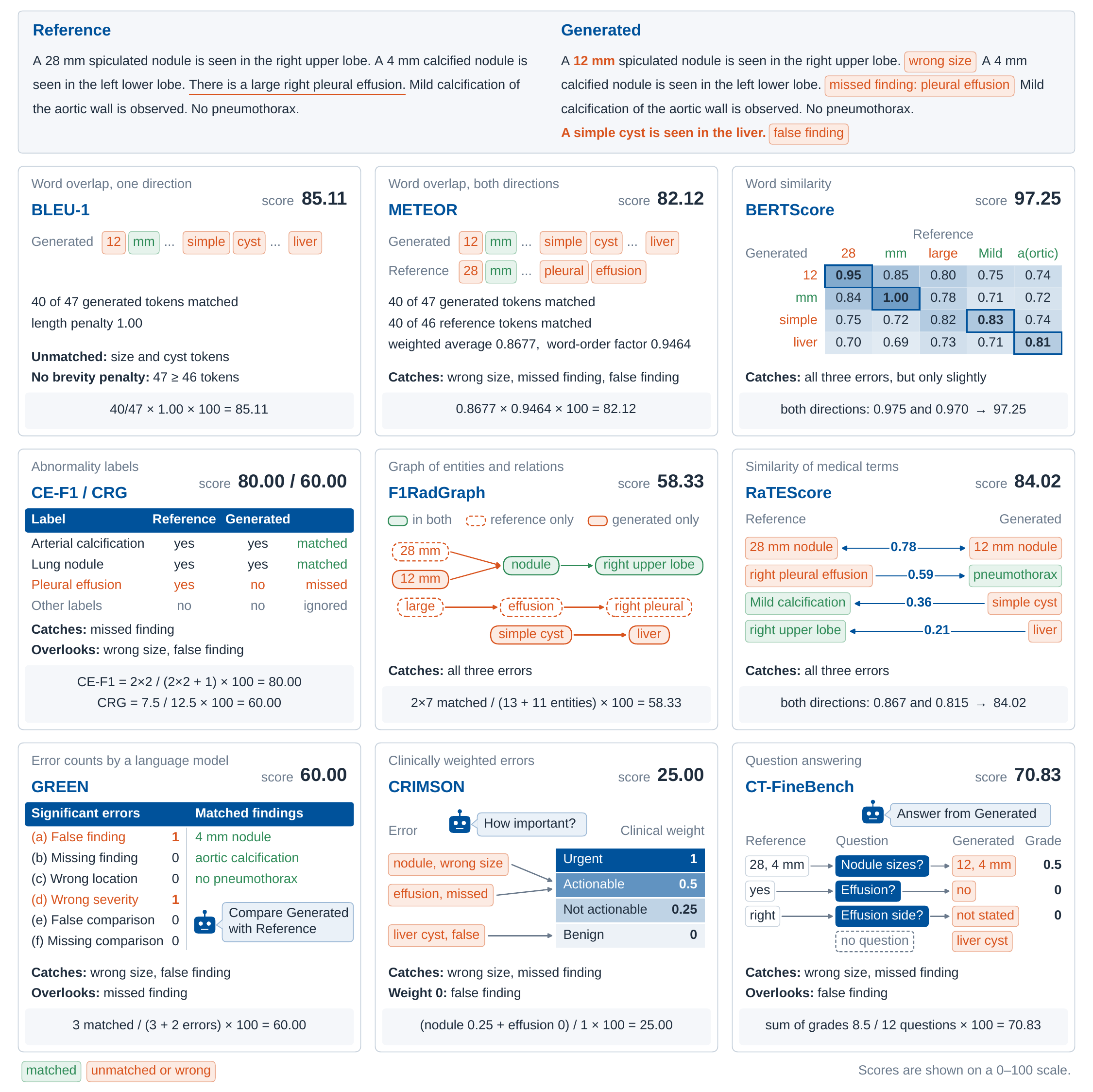}
\caption{Illustration of ten evaluation metrics using a fictional CT report with three clinical errors.
The diagrams simplify the scoring procedures and omit some details of the final calculations.}
\label{fig:metric-mechanisms}
\end{figure}

Figure~\ref{fig:metric-mechanisms} applies ten metrics to a single fictional CT report pair. The generated report changes a spiculated pulmonary nodule's diameter from 28 to 12 mm, omits a large right pleural effusion, and adds a simple liver cyst. The example separates three reasons why an error may leave a score unchanged: the metric may exclude it from consideration, fail to detect it, or assign it zero weight.

\FloatBarrier

Adding the false cyst sentence actually raises BLEU-1 in this example. Without it, 37 of 38 generated tokens match, but the report is shorter than the 46-token reference. The brevity penalty reduces the score to 78.88. Adding the sentence lowers unigram precision to 40/47 but removes the penalty, raising the score to 85.11. METEOR also checks how many reference tokens have a match. The missing words ``pleural effusion'' reduce recall, and the fragmentation of the alignment further lowers the score to 82.12. BERTScore gives partial credit to tokens with similar contextual embeddings. For example, ``12'' and ``28'' have a similarity of 0.95 in the two nodule descriptions despite the large measurement error. With most of the text unchanged, BERTScore reaches 97.25 without baseline rescaling.

Of the three errors, only the omitted effusion changes the 18 CT-RATE labels extracted by RadBERT. Both reports receive the lung nodule and arterial calcification labels. The nodule label does not encode diameter, and the label set excludes liver cysts. Micro CE-F1 for this pair is therefore 80.00, with two true positives, one false negative, and no false positives. In the per-report adaptation of CRG, the three positive reference labels give each correct detection a reward of 2.5 and each omission a penalty of 2.5. Missing the effusion reduces the raw score from 7.5 to 2.5, which normalizes to 60.00. F1RadGraph retains more detail: the nodule and its location match, but the measurements differ. Partial matching gives 58.33, with seven shared units among 13 generated and 11 reference units. Extraction also affects this score. Although both reports mention aortic calcification, the extractor identifies it only in the generated report. RaTEScore compares embeddings of clinical entities and gives 84.02. The two nodule descriptions have a similarity of 0.78. Even the omitted effusion receives a similarity of 0.59 against ``pneumothorax'' in the generated report, which explicitly states that no pneumothorax is present.

Detecting an error and penalizing it are separate steps for LLM evaluators. In this run, GREEN counts the cyst and the incorrect nodule size as significant errors but misses the omitted effusion. Three matched findings and two errors yield 60.00. At a fixed error count, matching more routine normal statements can raise GREEN without improving abnormality detection, putting concise reports at a disadvantage~\citep{hosseini2025m3,roschewitz2026radagent}.

CRIMSON identifies the cyst but assigns it zero weight because it classifies the finding as benign. It assigns the spiculated nodule and the effusion a weight of 0.5 each. The measurement error halves the nodule's credit to 0.25, and the omitted effusion earns no credit, giving 25.00 out of 100. In contrast, the cyst lies outside the questions used in our adaptation of CT-FineBench~\citep{yuan2026ct}. We prepared 12 questions from the reference and used Claude Sonnet for the answer and grading steps. The answer about nodule sizes earns partial credit, while the answers about the effusion and its side earn none. The total is 8.5 out of 12, or 70.83.

Two additional variants show why preserving the wording and preserving the clinical meaning can lead to different scores (Table~\ref{tab:metric-variants}). A faithful paraphrase scores lower than the report containing all three errors on BLEU-1 (76.60 versus 85.11), METEOR (66.52 versus 82.12), and F1RadGraph (56.00 versus 58.33). Conversely, swapping the diameters of the 28 mm spiculated nodule and the 4 mm calcified nodule leaves BLEU-1, CE-F1, CRG, partial F1RadGraph, and the adapted CT-FineBench at 100.00. The question ``Nodule sizes?'' accepts both measurements without checking which belongs to each nodule. This example explains how an error can escape detection. How often that happens, and whether the resulting scores agree with clinical judgments, are empirical questions.

\FloatBarrier

\subsection{Metric Validation}
\label{sec:metric-audit}

Validating a metric for CT reporting requires evidence that its scores reflect clinical accuracy. Evidence from translation, summarization, and image captioning establishes how text metrics perform on those tasks~\citep{papineni2002bleu,banerjee2005meteor,lin2004rouge,vedantam2015cider,zhang2020bertscoreevaluatingtextgeneration}. In radiology, validating an extractor establishes how reliably it recovers labels, entities, or relations~\citep{smit2020combining,yan2022radbert,jain2021radgraph,delbrouck2022improving}. Neither type of validation directly tests the final score against expert judgments of CT reports. CT studies have used metrics to compare systems and asked experts to review structured report decompositions~\citep{hamamci2025crg,li2025towards,lin2026regulating}. Other evidence comes from a mixed-modality expert benchmark that includes CT~\citep{zhao2024ratescore} and from expert assessments of chest radiograph reports~\citep{huang2024fineradscore,ostmeier-etal-2024-green,baharoon2026crimson}. Applying a metric developed for chest radiography to abdominal CT, as in GREEN~\citep{ostmeier-etal-2024-green}, leaves open how well it reflects expert judgments in that setting.

\begin{figure}[t]
\centering
\includegraphics[width=\textwidth]{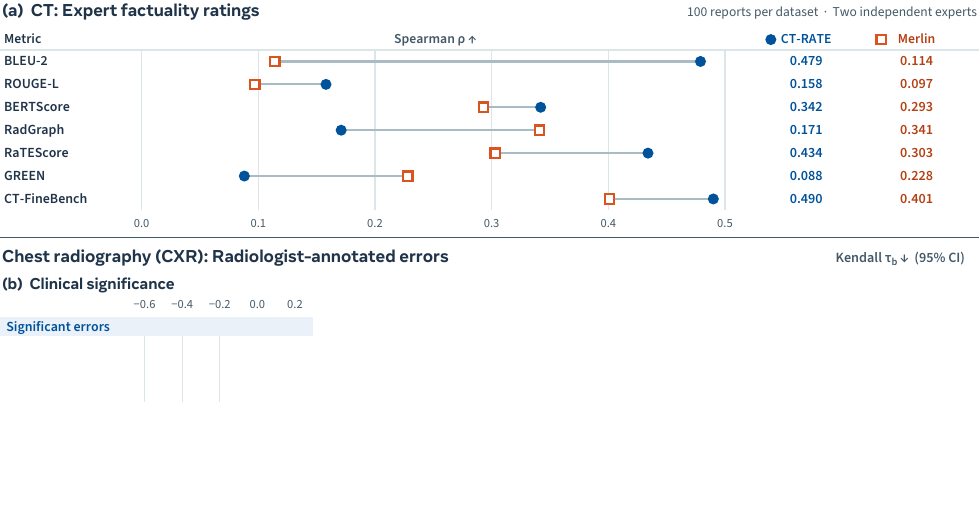}
\caption{Agreement between automated scores and expert assessments.
(a) Spearman correlations with expert factuality ratings on CT-RATE and Merlin~\citep{yuan2026ct}.
(b--d) Within-examination Kendall correlations with chest radiograph report errors in RadEval~\citep{xu2025radeval}. Negative values link higher scores to fewer errors. Panels (c) and (d) cover clinically significant errors.}
\label{fig:metric-expert-validation}
\end{figure}

In CT-FineBench, two experts independently rated 100 generated reports per dataset against written references, without verifying findings on the CT images~\citep{yuan2026ct}. CT-FineBench had the highest observed Spearman correlation with mean factuality ratings on both datasets (Figure~\ref{fig:metric-expert-validation}a). Its correlation was close to that of BLEU-2 on CT-RATE (0.490 versus 0.479) but higher on Merlin (0.401 versus 0.114). Because the generators also differed, the comparison cannot isolate the effect of anatomy.

RadEval compared three candidate reports per chest radiograph examination using radiologist-annotated error counts~\citep{xu2025radeval}. Within examinations, higher GREEN, BERTScore and BLEU scores correlated with fewer clinically significant errors (Figure~\ref{fig:metric-expert-validation}b). For clinically insignificant errors, the 95\% confidence intervals for RadCliQ, RadEvalBERTScore and BERTScore all included zero. GREEN's interval lay below zero for omissions but included zero for false findings (Figure~\ref{fig:metric-expert-validation}c). All intervals shown for location and severity errors included zero (Figure~\ref{fig:metric-expert-validation}d). Pooling all 624 reports also allows comparisons across examinations. In that analysis, Kendall's $\tau_b$ between GREEN and clinically significant error counts was $-0.183$ (95\% CI: $-0.246$ to $-0.122$). The intervals for ROUGE, BERTScore, RadGraph and BLEU included zero. These radiograph results do not establish the same ranking for CT.

\begin{figure}[!htbp]
\centering
\includegraphics[width=\textwidth]{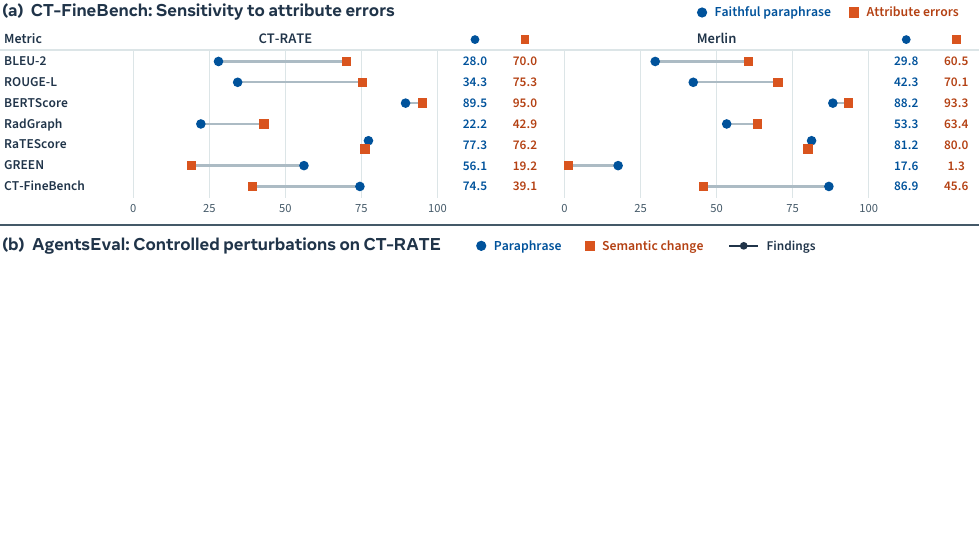}
\caption{Sensitivity of automated scores to changes in wording and clinical meaning.
(a) CT-FineBench~\citep{yuan2026ct} compares faithful paraphrases with reports containing attribute errors.
(b) AgentsEval~\citep{fu2026agentseval} tests three levels of rewriting in Findings and Impression.}
\label{fig:metric-sensitivity}
\end{figure}

Despite their similar correlations with experts on CT-RATE, BLEU-2 and CT-FineBench ranked faithful paraphrases and factually altered reports in opposite orders. BLEU-2 scored reports with incorrect clinical attributes higher than faithful paraphrases (70.0 versus 28.0), whereas CT-FineBench favored the paraphrases (74.5 versus 39.1; Figure~\ref{fig:metric-sensitivity}a)~\citep{yuan2026ct}. AgentsEval tested three levels of paraphrasing and semantic alteration separately for Findings and Impression~\citep{fu2026agentseval}. In both sections, AgentsEval scores remained relatively stable across paraphrases and declined as semantic changes became more extensive (Figure~\ref{fig:metric-sensitivity}b). The levels describe the extent of rewriting, not clinical severity. Interpreting these comparisons depends on whether the edits preserved or altered the intended facts.

\begin{figure}[!htbp]
\centering
\includegraphics[width=\textwidth]{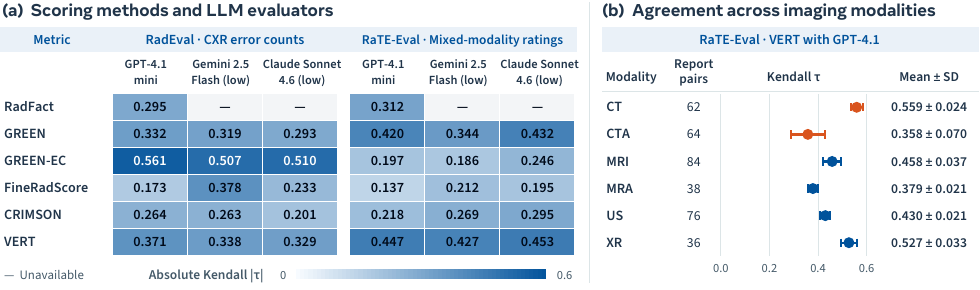}
\caption{Agreement with experts under the VERT protocol~\citep{bologna2026betteralignedllmjudges}.
(a) Absolute Kendall correlations by evaluator configuration.
(b) Mean Kendall correlations by imaging modality, with bars showing sample standard deviations across five scoring runs.}
\label{fig:metric-configuration-scope}
\end{figure}

Changing the LLM evaluator can change agreement with experts. In VERT's RadEval analysis, FineRadScore achieved absolute Kendall correlations of 0.173 with GPT-4.1 mini and 0.378 with Gemini 2.5 Flash (Figure~\ref{fig:metric-configuration-scope}a)~\citep{bologna2026betteralignedllmjudges}. Figure~\ref{fig:metric-expert-validation} instead shows signed correlations under the original RadEval protocol. GREEN-EC counts errors identified by GREEN, whereas GREEN also credits matched findings. Across all three evaluators, GREEN-EC correlated more strongly than GREEN with RadEval error counts but less strongly with RaTE-Eval quality ratings. Both the assessment target and the report population differ. With GPT-4.1 fixed, VERT's mean Kendall correlation was 0.559 for CT and 0.358 for CT angiography (Figure~\ref{fig:metric-configuration-scope}b). The standard deviations reflect five runs on the same reports, not uncertainty from sampling different cases. Anatomical subgroups span modalities and include as few as 11 report pairs~\citep{bologna2026betteralignedllmjudges}. Validation must match the clinical claim. A metric that captures omissions may miss measurement or localization errors. Agreement on individual reports does not establish agreement on system rankings.

\FloatBarrier

\subsection{Evaluation Protocols}
\label{sec:protocol-confounds}

Even when two studies use the same dataset and metric, their scores may reflect different cases, inputs, or scoring rules (Table~\ref{tab:evaluation-protocols}). For example, two evaluations of NV-Reason-CT on CT-RATE computed macro-F1 over 18 abnormalities extracted by RadBERT. The original study reported 59.2 on a 0--100 scale across 3,002 reconstructions from 1,564 examinations~\citep{myronenko2026nvreasonct3dvisuallanguage}. CTRuleBank evaluated 1,564 reports and obtained 63.0 before revision and 63.9 after revision~\citep{liang2026learningrulebankrevise}. The 0.9-point gain is measured against the baseline evaluated under the same protocol. Scoring every reconstruction can give greater weight to examinations with more reconstructions~\citep{hamamci2026generalist}, but the studies do not isolate the contribution of weighting to the baseline difference. Inputs also matter. CT-CHAT's comparison with two-dimensional models given digitally reconstructed radiographs changes both architecture and visual input~\citep{hamamci2026generalist}. Resolution, slice selection, and cropping can also alter the evidence available to each system~\citep{suprijadi2026resolution}.

\begin{table}[!htbp]
\centering
\caption{Evaluation protocol choices and their implications for comparing CT report generation systems.}
\label{tab:evaluation-protocols}
\scriptsize
\overviewfont
\setlength{\tabcolsep}{4pt}
\newcommand{\protocolrow}[3]{\addlinespace[3pt]\overviewlabel{#1} & #2 & #3\\}
\begin{tabularx}{\linewidth}{@{}L{.19}L{.35}Y@{}}
\toprule
\overviewlabel{Evaluation component} & \overviewlabel{Protocol choices} & \overviewlabel{Implications for comparison} \\
\midrule
\overviewgroup{3}{Evaluation Data and Inputs}
\protocolrow{Evaluation cohort}{Dataset version, test subset, eligibility criteria, and patient separation across splits.}{Case mix and overlap with training data can affect scores even on the same benchmark.}
\protocolrow{Evaluation unit}{Patient, examination, or reconstruction; series selection and aggregation.}{Scoring each reconstruction separately gives more weight to examinations with more reconstructions.}
\protocolrow{Model inputs}{Volumes, slices, or projections; resolution, clinical history, prior examinations, and masks.}{Differences in available information can confound comparisons between model architectures.}
\addlinespace[6pt]
\overviewgroup{3}{Reporting Targets and References}
\protocolrow{Report scope}{Findings, Impression, or both; required findings and anatomical regions.}{A concise Impression may appropriately omit details expected in Findings.}
\protocolrow{Report structure and alignment}{Report format, matching of anatomical regions, treatment of unmatched regions, and aggregation of regional scores.}{Matching regions can reveal findings assigned to the wrong organ. Scoring only shared regions can hide omissions.}
\protocolrow{Reference validity}{Reference preparation, completeness, and verification against CT images.}{A finding absent from the reference may be a correct additional observation or a false finding.}
\addlinespace[6pt]
\overviewgroup{3}{Metric Definition and Implementation}
\protocolrow{Clinical scoring}{Label set, extractor checkpoint, decision thresholds, and F1 averaging rule.}{These choices determine which abnormalities contribute to the score and how much weight each receives.}
\protocolrow{Evaluator input coverage}{Tokenizer, length limits, truncation rate, window overlap, and aggregation across windows.}{Truncation can exclude findings near the end of a report. Overlapping windows can count a finding twice.}
\protocolrow{LLM evaluation}{Grader checkpoint, prompt, decoding settings, and inference framework.}{Grader settings can change judgments on identical reports. Inference choices can affect reproducibility and cost.}
\addlinespace[6pt]
\overviewgroup{3}{Statistical Analysis and Reporting}
\protocolrow{Comparison protocol}{Source of reported results and use of shared test cases, references, and scoring code.}{Differences across publications may reflect evaluation conditions rather than model improvements.}
\protocolrow{Statistical analysis}{Paired comparisons, confidence intervals, patient-level resampling, and subgroup analysis.}{Ignoring repeated examinations can understate uncertainty. Overall scores can conceal poor performance in subgroups.}
\bottomrule
\end{tabularx}
\end{table}

Evaluation depends on the task. A detail expected in Findings may be unnecessary in the Impression. Report correction requires checking which errors were resolved~\citep{kyung2025mederr}. For longitudinal reports, RadEval includes Temporal Entity F1 for progression and stability~\citep{xu2025radeval}. CT-$\Delta$Bench extracts change events from both reports with an LLM. Change-F1 measures event detection, while Change Type Accuracy scores only matched events~\citep{tang2026ct}. High accuracy can thus coexist with frequent omissions.

RadGPT found that restructuring the same clinical content changed text similarity scores~\citep{bassi2025radgpt}. On Merlin, NV-Reason-CT generates Findings under the same 15 anatomical headings in the same order as the references~\citep{myronenko2026nvreasonct3dvisuallanguage}. Regional comparisons can expose errors in organ assignment but require rules for missing or extra regions and score aggregation. Reference preparation can also alter content: Astra's harmonization removes negative mentions and rewrites comparisons~\citep{wang2026astra}. Verifying additional findings requires image review. Estimating reference completeness also requires a representative sample that includes unflagged examinations.

Even on CT-RATE, F1 can refer to different tasks. DEAR reports 0.677 for matching organ and lesion phrases in reports~\citep{zhou2026mitigating}, while SCALE-VLP reports 0.59 for classifying 13 thoracic findings from images~\citep{mahdizadeh2025scale}. Neither measures agreement on the 18 abnormality labels that RadBERT extracts from generated and reference reports. Even for label agreement, CheXbert and CT-RATE RadBERT cover different abnormalities~\citep{smit2020combining,hamamci2026generalist}. Macro-F1 weights labels equally, whereas micro-F1 pools counts across labels.

Text similarity scores also depend on preprocessing and, for BERTScore, the encoder, layer, weighting, and baseline rescaling~\citep{zhang2020bertscoreevaluatingtextgeneration}. Evaluators can even receive different portions of the same report. During prompt construction, the released GREEN implementation retains the first 300 whitespace-separated words of each generated and reference report, whereas the CT-RATE RadBERT classifier limits its input to 512 tokens.\footnote{See the released implementations of \href{https://github.com/Stanford-AIMI/GREEN/blob/29567040fba813e1d62503954ec234e056807d05/green_score/utils.py\#L188-L200}{GREEN prompt construction}, \href{https://github.com/Stanford-AIMI/GREEN/blob/29567040fba813e1d62503954ec234e056807d05/green_score/green.py\#L225-L241}{GREEN decoding}, and \href{https://github.com/ibrahimethemhamamci/CT-CLIP/blob/a2a155c601987820433c01db69b64d701d3d229d/text_classifier/dataset.py\#L29-L52}{RadBERT tokenization}.} Findings beyond these limits cannot affect the score. Overlapping windows can extend RadBERT's coverage, but the aggregation rule needs validation against report-level labels. For GREEN, CTRuleBank instead allowed up to 800 words per report and truncated prompts that exceeded the token budget. It also reorganized reference sentences under NV-Reason-CT's section headings without changing their wording~\citep{liang2026learningrulebankrevise}. LLM judgments also depend on the evaluator and prompt~\citep{ostmeier-etal-2024-green,bologna2026betteralignedllmjudges}. Decoding parameters matter only when active: GREEN disables sampling by default, so sampling temperature has no effect under that setting. When switching to an inference engine such as vLLM, comparing paired scores and system rankings alongside throughput can reveal whether faster evaluation preserves the results.

Direct comparisons are most informative when systems use the same examinations, comparable inputs, and identical reporting targets, references, and scoring code. To assess generalization to new patients, all examinations from each patient must remain in one data split. For systems tested on the same cases, paired confidence intervals quantify uncertainty in the performance difference. Related observations should stay together, as in RadEval's within-examination analysis~\citep{xu2025radeval}. When patients contribute multiple examinations, resampling patients with all their examinations preserves this dependence. Subgroup results by anatomy, acquisition protocol, lesion size, or demographic group need case counts, positive counts, and confidence intervals. We distinguish original results from independent evaluations of released checkpoints and results obtained by retraining the model (Sec.~\ref{sec:reported-performance}). Where protocols differ, scores alone cannot establish which system produces more clinically accurate reports.

\section{Visual Encoding}
\label{sec:tokenization}

\begin{figure}[!ht]
\centering
\newcommand{\encrelated}[1]{{\mdseries\color[HTML]{233C50}\enspace\textperiodcentered\enspace Related: #1}}
\reportgrid{\includegraphics{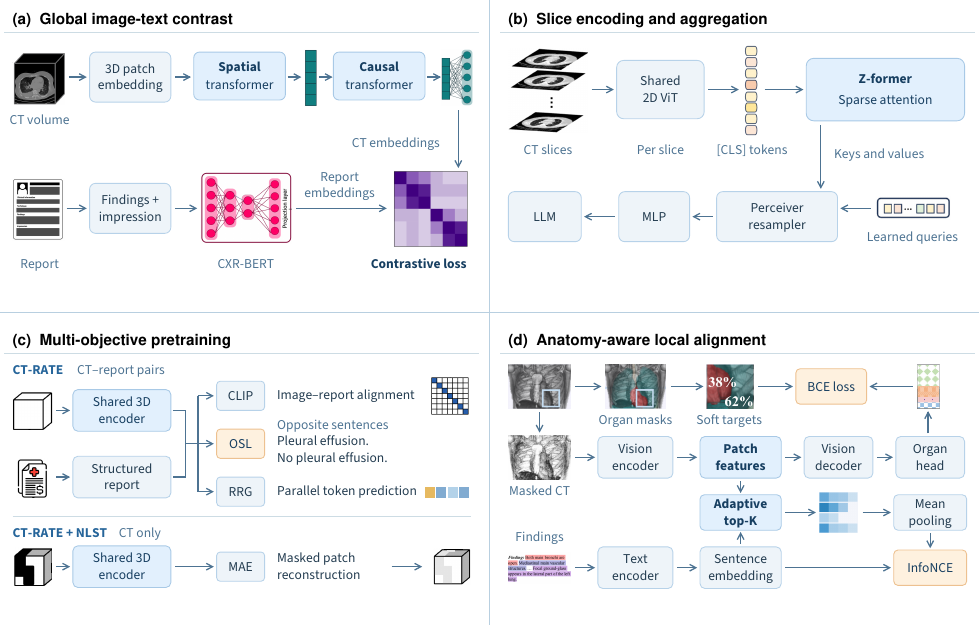}}
  {CT-CLIP~\citep{hamamci2026generalist}\encrelated{M3D-CLIP~\citep{bai2024m3d}, DCFormer~\citep{ates2025dcformer}, Merlin~\citep{blankemeier2026merlin}}}
  {MS-VLM~\citep{lee2026read}\encrelated{HLIP~\citep{zhao2025towards}, Med-2E3~\citep{shi2025med}}}
  {COLIPRI~\citep{wald2026comprehensive}\encrelated{MG-3D~\citep{ni2026mg}, Cardiac-CLIP~\citep{hu2025cardiac}}}
  {ASAP~\citep{wang2026asap}\encrelated{CT-GLIP~\citep{lin2024ct}, fVLM~\citep{shui2025large}, SigVLP~\citep{wang2026sigvlp}}}
\caption{Visual encoding and pretraining for CT report generation, adapted from the first study cited in each panel.
The sentence pair in (c) is illustrative. Panel (d) shows two of ASAP's four training objectives.}
\label{fig:visual-encoding}
\end{figure}

To report a small pulmonary nodule, a model must distinguish it from nearby vessels, trace it across slices, and locate it within the lung. A representation that supports the statement ``a nodule is present'' may still lack the detail needed to describe its size or location. We therefore ask when the encoder combines information across slices, what it learns during pretraining, and which parts of the image it associates with a report statement. We then examine how to test whether the resulting features support report generation.
Figure~\ref{fig:visual-encoding} illustrates these choices in four systems. Table~\ref{tab:encoders} covers 43 encoders and frameworks for learning transferable CT representations, ordered by year of first public description and alphabetically within each year.

\subsection{Encoder Architectures}
\label{sec:encoder-architectures}

The labels 2D, 2.5D, and 3D can obscure an important difference between encoders. Two systems described as 2.5D may stack adjacent slices as input channels or encode each slice independently and combine the outputs. In the first case, the encoder can compare intensities across adjacent slices from the outset. In the second, it can compare only what the slice representations retain.
In CT-CLIP (Figure~\ref{fig:visual-encoding}a), a token already spans multiple slices before the first attention layer. The 3D patch embedding combines voxels within a block, spatial attention relates blocks within a plane, and causal attention connects successive planes along the depth axis~\citep{hamamci2026generalist}. M3D-CLIP also starts with volumetric patches~\citep{bai2024m3d}. CT2Rep uses the spatial and causal attention sequence in a report generator~\citep{hamamci2024ct2rep}.

MS-VLM (Figure~\ref{fig:visual-encoding}b) first summarizes each slice with a single classification token from a shared 2D vision transformer. Its Z-former applies sparse attention across these tokens. Learned queries in a Perceiver resampler then pool the contextualized features for the language model~\citep{lee2026read}. The first cross-slice comparison thus operates on slice summaries rather than spatially indexed patches. Adapt2D-3DCT takes an intermediate approach: its lower layers attend within each slice and its upper layers apply 3D attention while patch locations are still available~\citep{yu2026adapting}.
The dimensionality of the pretrained weights can also be misleading. Merlin expands filters from a 2D ResNet-152 along the depth axis, so its convolutions operate on volumes from the start~\citep{blankemeier2026merlin}. DCFormer, used in Med3DVLM, reduces the cost of volumetric convolution by separating operations along the height, width, and depth axes~\citep{ates2025dcformer,xin2025med3dvlm}.

The physical extent of an input patch along each axis depends on both the number of voxels and their spacing. Doubling the distance between slice centers doubles the depth covered by the same number of slice intervals. Subsampling can also remove the only slice on which a small finding is visible. SigVLP varies the number of 3D chunks with scan depth~\citep{wang2026sigvlp}. CT-SSG incorporates physical spacing directly by weighting the edges of a graph whose nodes represent adjacent slice triplets~\citep{di2025structured}.
Even when sampling preserves a nodule, averaging features over many slices can dilute its contribution. LowRank-CTRG separates patterns common to many slices from slice-specific features while modeling continuity between neighbors~\citep{tian2025feature}. CT-Scroll combines attention across nearby slices with attention across the scan~\citep{di2025imitating}. A low detection score alone cannot distinguish a missed input slice from a loss of detail during aggregation.

Additional context can come from another view of the same volume or from another series. MvKeTR applies CT-ViT to axial, coronal, and sagittal views~\citep{deng2025mvketr}. Med-2E3 combines 2D SigLIP slice features with 3D M3D-CLIP features from the same scan and uses text to weight individual slices~\citep{shi2025med}. Neither strategy supplies observations from a series the model never received. For examinations with multiple series, HLIP first aggregates slices within each scan and then combines scans into a study representation~\citep{zhao2025towards}.

\subsection{Visual Pretraining}
\label{sec:pretrain}

An encoder can learn from a nodule even when the report omits it. Reconstructing the affected patch requires information about local appearance, whereas matching a scan to its report rewards information that distinguishes the paired text from alternatives. Neither objective on its own requires the model to name the nodule. Table~\ref{tab:encoders} lists the training objectives and, for image--text alignment, the model that encodes the text. This model can differ from the decoder that later writes the report.

The spatial precision of an image-derived target depends on what the encoder must recover. SwinUNETR combines reconstruction of missing regions with rotation prediction and contrastive learning~\citep{tang2022self}. For two overlapping crops, VoCo trains the model to predict how much anatomy the crops share through the similarity of their representations~\citep{wu2024voco}. By matching features at corresponding voxels within the overlap, vox2vec specifies where the shared anatomy lies~\citep{goncharov2023vox2vec}.
The target can itself be a learned representation. In self-distillation, a teacher supplies features for a student to predict from another view of the image. Curia learns from individual CT and MRI slices, whereas VoxelFM uses 3D crops~\citep{dancette2025curia,morenoaguado2026learningrobustvisualfeatures}. This distinction also applies within one model. MS-VLM uses self-distillation for the slice encoder and trains the Z-former to recover masked slice embeddings from the surrounding sequence~\citep{lee2026read}. The latter task teaches the model relationships across slices without requiring a paired report.

A radiologist's report supplies supervision at several levels. CT-CLIP compares a volume embedding with embeddings of its paired report and other reports in the batch (Figure~\ref{fig:visual-encoding}a)~\citep{hamamci2026generalist}. A few distinctive observations may suffice to identify the correct report. When the encoder is trainable, report generation can provide it with feedback from individual text tokens. The more words the decoder can already see, the more it can rely on language patterns to predict the rest.
Clinical annotations differ in what they tell the encoder about location. Merlin supplements scan--report matching with phenotype labels derived from diagnosis codes~\citep{blankemeier2026merlin}. A code associates a condition with a patient but does not identify the relevant voxels. SuPreM provides voxel-level targets for abdominal organs and tumors~\citep{li2024well}. Organ boundaries can help locate an observation, although they do not specify which abnormalities warrant mention.

An encoder can learn from unpaired scans before or alongside image--text training. SPECTRE first learns visual features through self-distillation and then aligns scans with reports~\citep{claessens2026scalingselfsupervisedcrossmodalpretraining}. FlexiCT progresses from axial slices to volumes before introducing text supervision~\citep{li2026universal}. In contrast, the full COLIPRI-CRM model alternates between paired and image-only batches during joint training (Figure~\ref{fig:visual-encoding}c)~\citep{wald2026comprehensive}.
On paired CT-RATE examples, COLIPRI combines contrastive language--image pretraining (CLIP), opposite sentence loss (OSL), and radiology report generation (RRG). These objectives ask the model to match a scan to its report, distinguish a statement from its negation, and predict report tokens, respectively. The final model predicts masked report tokens in parallel, with clinical subsection headings visible. Unlike a next-token decoder, it cannot use the preceding findings as a shortcut. On image-only batches from CT-RATE and the National Lung Screening Trial (NLST), a masked autoencoder (MAE) reconstructs missing CT patches. This schedule lets the same visual encoder learn from both data sources without masking the image used for report matching~\citep{wald2026comprehensive}.

Training counts require similar care. The large-scale VoCo study used 160,167 CT volumes~\citep{wu2025large}, SPECTRE used 229,619 image series~\citep{claessens2026scalingselfsupervisedcrossmodalpretraining}, and FlexiCT used 266,227 CT volumes from 56 datasets~\citep{li2026universal}. Several series can belong to one examination, and only some scans may contribute paired text. Table~\ref{tab:encoders} retains the original units, using the large-scale extension for VoCo and the transfer cohort for SuPreM~\citep{li2024well}.

The VoCo study held the M2KT reporting pipeline fixed and compared pretrained with randomly initialized Swin encoders on CTRG-Chest~\citep{wu2025large}. Across three backbone sizes, pretraining improved BLEU-4 by 0.81 to 1.79 points on a 0--100 scale. This result concerns word sequence overlap. COLIPRI instead measured agreement between abnormality labels extracted from generated and reference findings on CT-RATE~\citep{wald2026comprehensive}. With masked reconstruction, median RadBERT macro F1 rose from 40.8 to 44.1 when pretraining omitted the RRG objective and from 39.8 to 44.9 when it included RRG. Both comparisons also added NLST scans, so neither isolates the effect of reconstruction from that of additional data.

\subsection{Image--Text Alignment}
\label{sec:image-text-alignment}

Image--text alignment varies in the granularity of the visual and textual units paired during training. Global objectives match a volume or study to an entire report (Figure~\ref{fig:visual-encoding}a). Local objectives associate regions or selected patches with individual observations (Figure~\ref{fig:visual-encoding}d). Table~\ref{tab:encoders} and Figure~\ref{fig:taxonomy} use ``Global + local'' for methods that combine both objectives.
CT-CLIP and M3D-CLIP pool visual features before comparing a volume with a report or case description~\citep{hamamci2026generalist,bai2024m3d}. A model could match a scan to a report describing both a right pleural effusion and coronary artery calcification using the effusion alone. In a study with multiple series, some findings may be visible in only one series. HLIP pools information across series so that no single series has to account for the entire report~\citep{zhao2025towards}. In both settings, the encoder may retain spatial information, but the loss provides no direct supervision for locating each finding.

Anatomical masks can guide the selection of either visual features or report text. CT-GLIP pools features within an organ and pairs them with anatomical descriptions or diagnoses expanded using an abnormality dictionary~\citep{lin2024ct}. Similarly, fVLM matches features from a masked region to sentences about that region~\citep{shui2025large}. SigVLP uses masks to identify the organs present in a 3D chunk, then selects observations about those organs to pair with the chunk~\citep{wang2026sigvlp}. In each case, the organ provides a coarse location. Its boundary alone cannot pinpoint a lesion within it.

A focal nodule may occupy only a few patches, whereas a diffuse lung opacity may extend across many. ASAP adapts the number of patches to each sentence in the findings section (Figure~\ref{fig:visual-encoding}d)~\citep{wang2026asap}. It predicts $K$ from the sentence embedding, ranks visible patches by their cosine similarity to that embedding, and averages the features of the top $K$ patches. A symmetric contrastive loss (InfoNCE) aligns the pooled features with the sentence.
Organ masks provide a separate training signal in ASAP. For each patch, the fraction of voxels assigned to each organ serves as a soft target. A prediction head estimates these fractions from intermediate features of the vision decoder using binary cross-entropy (BCE). ASAP trains this head jointly with sentence--patch alignment, masked image modeling and masked language modeling~\citep[Eq.~15]{wang2026asap}. The masks thus supervise anatomical prediction without restricting patch selection to an organ boundary.

Organ-specific text can guide feature aggregation even without segmentation masks. StructObs learns a query for each anatomical structure, pools patch features into an observation token and aligns that token with the corresponding report features. The same queries later guide patch selection for generation~\citep{liu2025structure}. Jolia combines query alignment to organ-specific report sections with a global scan--report objective~\citep{khlaut2026jolia}. A query could still recognize a pleural effusion while selecting patches on the wrong side of the chest. Assessing laterality therefore requires a separate spatial evaluation.

The choice of negative examples also shapes what the encoder learns. If two patients both have a right pleural effusion, treating one patient's description as a negative example for the other's scan can penalize a clinically valid match. StructObs softens contrastive targets using text similarity~\citep{liu2025structure}, while fVLM accounts for similarities between descriptions of the same region across patients~\citep{shui2025large}. Conversely, nearly identical sentences can express opposite findings. COLIPRI trains the model to distinguish between opposing statements about the same scan, illustrated by ``Pleural effusion'' and ``No pleural effusion'' in Figure~\ref{fig:visual-encoding}c~\citep{wald2026comprehensive}.
On MedVL-CT69K, reports generated with fVLM achieved a GREEN score of 37.2, compared with 33.4 for a CLIP baseline~\citep{shui2025large}. Both systems used frozen encoders and the same BERT-base decoder architecture. The comparison evaluated anatomical pooling and similarity-aware training together, so the contribution of each component remains unclear. The higher report-level score also leaves open whether the generated reports located individual findings more accurately.

\subsection{Encoder Evaluation and Comparison}
\label{sec:enc-summary}

\begin{figure}[!ht]
\centering
\includegraphics[width=\linewidth]{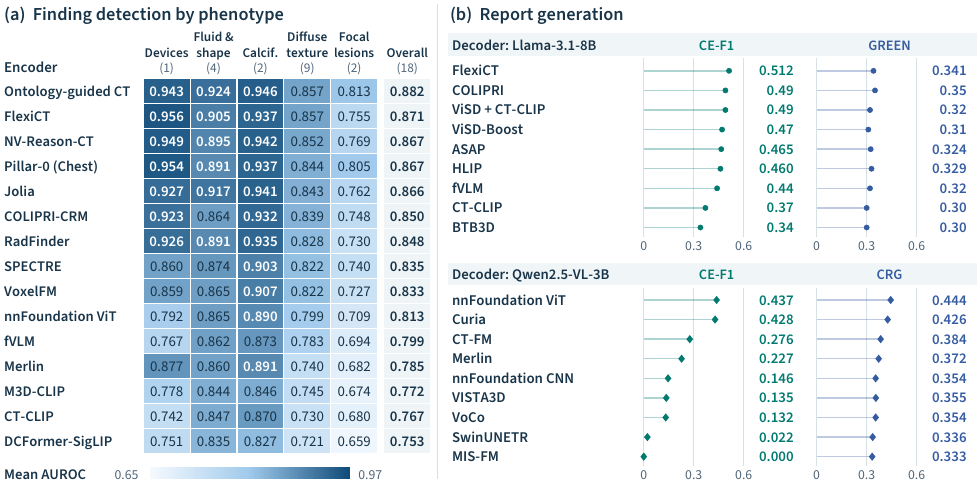}
\caption{Frozen visual encoders on CT-RATE.
(a) Mean AUROCs computed from Liu et al.~\citep{liu2026ontologyguidedchestctfoundation} using the phenotype groups of Chevli et al.~\citep{chevli2026bigbrightinvisiblefrozenfeature}.
(b) Report generation results from Liang and Xu~\citep{liang2026cheap} (top) and Harsy et al.~\citep{harsy2026nnfoundation} (bottom).}
\label{fig:encoder-evaluation}
\end{figure}

A pulmonary nodule may be detectable in the encoder's features yet absent from the generated report. A classifier trained on frozen features measures how reliably the finding can be detected from those features. Evaluating the generated text reveals whether the system reports the finding and describes it accurately. Figure~\ref{fig:encoder-evaluation} presents both types of evidence on CT-RATE. The two panels use different configurations and protocols, so they cannot trace the same nodule from detection to description.

Liu et al.~\citep{liu2026ontologyguidedchestctfoundation} trained multilayer perceptron probes to detect 18 findings and evaluated them on 3,002 CT-RATE validation series. Depending on the encoder, the probe received a frozen global representation or pooled frozen tokens with a learned query. We grouped the published AUROCs by phenotype using the taxonomy of Chevli et al.~\citep{chevli2026bigbrightinvisiblefrozenfeature} and averaged them within each group (Figure~\ref{fig:encoder-evaluation}a). Parentheses indicate group sizes. Because the overall mean weights each finding equally, the nine diffuse texture findings account for half of the score.

Focal lesions had the lowest mean AUROC of the five groups in all 15 configurations. The overall mean can conceal differences even within this small group. NV-Reason-CT and Pillar-0 (Chest) both scored 0.867 overall at the reported precision, but their focal lesion means were 0.769 and 0.805. Of the two findings in this group, lung nodules accounted for most of the difference (0.757 versus 0.818), with a smaller gap for lymphadenopathy (0.781 versus 0.792)~\citep{liu2026ontologyguidedchestctfoundation}. For nodule reporting, the individual nodule AUROC is more informative than either mean. It still leaves the accuracy of the reported size and location untested.

In report generation, encoder rankings also depend on the evaluation metric. Among the Llama-3.1-8B configurations from CheapCT~\citep{liang2026cheap} shown in Figure~\ref{fig:encoder-evaluation}b, FlexiCT achieved the highest CE-F1 (0.512), whereas COLIPRI achieved the highest GREEN score (0.35). The figure shows the ORCA pooling variants for BTB3D, COLIPRI, and CT-CLIP.
In a separate Qwen2.5-VL-3B study, nnFoundation ViT and Curia achieved abnormality-label F1 scores of 0.437 and 0.428, respectively~\citep{harsy2026nnfoundation}. That study selected the field of view and learning rate separately for each encoder. We use CE-F1 as a common label for abnormality agreement, but the studies do not establish that their extraction and averaging procedures coincide. We therefore interpret differences within each study.

Probe results can help narrow the choice of encoders for reporting experiments. Across its original nine encoder and pooling configurations, CheapCT found a Spearman correlation of $\rho=0.90$ between disease-probe AUROC and report CE-F1 with Llama-3.1-8B~\citep{liang2026cheap}. These configurations included several pooling variants of the same encoder and differ from the nine rows in Figure~\ref{fig:encoder-evaluation}b. The study also used the same validation patients for checkpoint selection and scoring. In a separate benchmark of ten encoders, rankings varied across linear probing, nearest-neighbor prediction and zero-shot matching~\citep{chevli2026bigbrightinvisiblefrozenfeature}.

For encoder selection, the probe should target findings relevant to the intended patient population and use features comparable to the decoder's inputs. A probe on one pooled vector, for example, cannot assess the different spatial scales that U-VLM supplies to different language-model layers~\citep{shi2026u}. The shortlisted encoders can then be compared on a separate set of patients, with the decoder and training budget held fixed where possible. For pulmonary nodules, this comparison should cover detection, location and size in the generated reports. Interpreting the results also requires the input resolution, the components updated during training and the visual token counts before and after compression (Section~\ref{sec:compression}).

\begingroup
\scriptsize\overviewfont
\hypersetup{urlcolor=[HTML]{116B68}}
\setlength{\tabcolsep}{1.0pt}
\setlength{\LTcapwidth}{\linewidth}
\newcommand{\encfields}{\overviewlabel{Encoder} & \overviewlabel{Access} & \overviewlabel{Vision model} & \overviewlabel{Text encoder} & \overviewlabel{Input} & \overviewlabel{Training data} & \overviewlabel{Training scale} & \overviewlabel{Training objectives} & \overviewlabel{Alignment}\\}
\begin{longtable}{@{\extracolsep{\fill}}L{.163}@{\hspace{1.2pt}}c@{\hspace{2.4pt}}L{.107}L{.106}L{.078}L{.116}L{.099}L{.171}L{.073}@{}}
\caption{Visual encoders relevant to 3D CT report generation.}\label{tab:encoders}\\
\toprule\encfields\midrule\endfirsthead
\multicolumn{9}{@{}l}{Visual encoders for CT (continued)}\\
\toprule\encfields\midrule\endhead
\midrule\multicolumn{9}{r@{}}{Continued on next page}\\\endfoot
\bottomrule
\multicolumn{9}{@{}p{\linewidth}@{}}{\raggedright \overviewlabel{Access:} \codeicon{1} Official code or pretrained weights; \codeicon{0} no release identified as of December 16, 2026. Some releases are partial or require approval.}\\
\multicolumn{9}{@{}p{\linewidth}@{}}{\raggedright \overviewlabel{Scale:} Study-specific units; pairs denote image--text pairs. $^\dagger$ Full cohort rather than training split; --- unverified count.}\\
\multicolumn{9}{@{}p{\linewidth}@{}}{\raggedright \overviewlabel{Alignment:} Global: scan or study; Local: region or finding; --- no explicit image--text alignment.}\\
\multicolumn{9}{@{}p{\linewidth}@{}}{\raggedright \overviewlabel{Text encoder:} --- No text encoder for alignment. $^*$HLIP uses CXR-BERT on CT-RATE. $^{\ddagger}$Based on the linked implementation. REAF pairs BiomedBERT with a CXR-BERT tokenizer.}\\
\endlastfoot
\addlinespace[1.7pt]\methodentry{SwinUNETR}{Tang et al.}{2021}{tang2022self} & \releasedcode{https://github.com/Project-MONAI/research-contributions/tree/main/SwinUNETR/Pretrain} & 3D Swin & \textcolor{gray}{---} & 3D crops & Public CT cohorts & 5,050 CT scans & Inpainting, rotation and contrast & -- \\
\addlinespace[1.7pt]\methodentry{TransVW}{Haghighi et al.}{2021}{haghighi2021transferable} & \releasedcode{https://github.com/fhaghighi/TransVW} & 3D U-Net & \textcolor{gray}{---} & 3D crops & LUNA16 & 623 CT scans & Visual word prediction and restoration & -- \\
\addlinespace[1.7pt]\methodentry{MIS-FM}{Wang et al.}{2023}{wang2023mis} & \releasedcode{https://github.com/openmedlab/MIS-FM} & PCT-Net & \textcolor{gray}{---} & Fused 3D crops & PData-110k & $\sim$110k CT scans & Voxel-wise mixing weight prediction & -- \\
\addlinespace[1.7pt]\methodentry{SuPreM}{Li et al.}{2023}{li2024well} & \releasedcode{https://github.com/MrGiovanni/SuPreM} & 3D U-Net, Swin UNETR or SegResNet & \textcolor{gray}{---} & Volume & AbdomenAtlas 1.1 & 2,100 CT scans & Supervised organ and tumor segmentation & -- \\
\addlinespace[1.7pt]\methodentry{T3D}{Liu et al.}{2023}{liu2025t3d} & \unreleasedcode & 3D ResNet-50 & MedCPT & Volume, crops & CT-3DVLP & 52,639 pairs$^\dagger$ & Scan--report contrast and text-guided crop matching & Global \\
\addlinespace[1.7pt]\methodentry{vox2vec}{Goncharov et al.}{2023}{goncharov2023vox2vec} & \releasedcode{https://github.com/mishgon/vox2vec} & 3D FPN & \textcolor{gray}{---} & Overlapping crops & Thoracic and abdominal CT & $>$6,550 CT scans & Voxel contrast in crop overlaps & -- \\
\addlinespace[1.7pt]\methodentry{CT-CLIP}{Hamamci et al.}{2024}{hamamci2026generalist} & \releasedcode{https://github.com/ibrahimethemhamamci/CT-CLIP} & CT-ViT & CXR-BERT & Volume & CT-RATE & 20,000 patients & Volume--report contrast & Global \\
\addlinespace[1.7pt]\methodentry{CT-GLIP}{Lin et al.}{2024}{lin2024ct} & \unreleasedcode & 3D nnU-Net or MiT & ClinicalBERT & Volume & Organ-annotated CT & 44,011 organ pairs$^\dagger$ & Organ contrast with anatomy and diagnosis & Local \\
\addlinespace[1.7pt]\methodentry{M3D-CLIP}{Bai et al.}{2024}{bai2024m3d} & \releasedcode{https://github.com/BAAI-DCAI/M3D} & 3D ViT & BERT & Volume & M3D-Cap & 120k pairs$^\dagger$ & Volume--caption contrast & Global \\
\addlinespace[1.7pt]\methodentry{Merlin}{Blankemeier et al.}{2024}{blankemeier2026merlin} & \releasedcode{https://github.com/StanfordMIMI/Merlin} & 3D ResNet-152 & Clinical Longformer & Volume & Merlin & 15,331 scans & Report contrast and phenotype prediction & Global \\
\addlinespace[1.7pt]\methodentry{MG-3D}{Ni et al.}{2024}{ni2026mg} & \releasedcode{https://github.com/Xuefeng-Ni/MG-3D} & 3D Swin & RadBERT & Volume & CT-RATE & 47,149 volumes & Scan--report contrast, sentence similarity and reconstruction & Global \\
\addlinespace[1.7pt]\methodentry{VoCo}{Wu et al.}{2024}{wu2024voco,wu2025large} & \releasedcode{https://github.com/Luffy03/Large-Scale-Medical} & 3D Swin & \textcolor{gray}{---} & 3D crops & PreCT-160K & 160,167 CT volumes & Volume contrast based on spatial overlap & -- \\
\addlinespace[1.7pt]\methodentry{Cardiac-CLIP}{Hu et al.}{2025}{hu2025cardiac} & \releasedcode{https://github.com/Sliver-g/Cardiac-CLIP} & 3D ViT-B/32 & PubMedBERT & Volume & Cardiac CT; chest CT for masking & 11,106 pairs & Masked reconstruction and pathology-weighted contrast & Global \\
\addlinespace[1.7pt]\methodentry{COLIPRI}{Wald et al.}{2025}{wald2026comprehensive} & \releasedcode{https://huggingface.co/microsoft/colipri} & Primus-M & CXR-BERT & Volume & CT-RATE; NLST (images only) & 22,676 paired volumes & Report contrast and generation, negation and masked reconstruction & Global \\
\addlinespace[1.7pt]\methodentry{CT-FM}{Pai et al.}{2025}{pai2025visionfoundationmodelscomputed} & \releasedcode{https://github.com/project-lighter/CT-FM} & SegRes\allowbreak Encoder & \textcolor{gray}{---} & 3D crops & Multiple CT cohorts & 148k scans & Within-scan crop contrast & -- \\
\addlinespace[1.7pt]\methodentry{CT-Scroll}{Di Piazza et al.}{2025}{di2025imitating} & \releasedcode{https://huggingface.co/theodpzz/ct-scroll/tree/main/ckpt} & ResNet + scroll attn. & \textcolor{gray}{---} & Slice triplets & CT-RATE & 17,799 patients & Multilabel abnormality classification & -- \\
\addlinespace[1.7pt]\methodentry{CT-SSG}{Di Piazza et al.}{2025}{di2025structured} & \releasedcode{https://huggingface.co/theodpzz/ct-ssg} & ResNet-18 + spacing-aware graph & \textcolor{gray}{---} & Slice triplets & CT-RATE (5-fold) & 21,304 patients$^\dagger$ & Multilabel abnormality classification & -- \\
\addlinespace[1.7pt]\methodentry{Curia}{Dancette et al.}{2025}{dancette2025curia} & \releasedcode{https://huggingface.co/raidium/curia} & 2D ViT-B/L & \textcolor{gray}{---} & Slices & CT and MRI & $>$200M images & DINOv2 self-distillation & -- \\
\addlinespace[1.7pt]\methodentry{DCFormer}{Ates et al.}{2025}{ates2025dcformer} & \releasedcode{https://github.com/mirthAI/DCFormer} & Axis-wise 3D CNN & CXR-BERT & Volume & CT-RATE & 20,000 patients & Volume--report contrast & Global \\
\addlinespace[1.7pt]\methodentry{fVLM}{Shui et al.}{2025}{shui2025large} & \releasedcode{https://github.com/alibaba-damo-academy/fvlm} & 3D ViT-B & BERT & Volume & MedVL-CT69K & 64,476 patients & Similarity-weighted organ--text contrast & Local \\
\addlinespace[1.7pt]\methodentry{HLIP}{Zhao et al.}{2025}{zhao2025towards} & \releasedcode{https://github.com/zch0414/hlip} & Hierarchical ViT-B & PubMedBERT$^*$ & Multiple series & Head and chest CT, brain MRI & 244,253 head CT studies & Study--report contrast & Global \\
\addlinespace[1.7pt]\methodentry{Med3DInsight}{Chen et al.}{2025}{chen2025enhancing} & \unreleasedcode & nnFormer and slice queries & CLIP & Volume & 3DSeg-8, M3D & 24,140 volume--slice--text triplets & Slice--caption matching across anatomical planes & Local \\
\addlinespace[1.7pt]\methodentry{MedVista3D}{Li et al.}{2025}{li2025medvista3d} & \unreleasedcode & 3D ViT-B or UniMISS-Small & CXR-BERT & Volume & CT-RATE with RadGenome labels & 24,128 volumes & Scan, organ and disease alignment & Global + local \\
\addlinespace[1.7pt]\methodentry{Pillar-0}{Agrawal et al.}{2025}{agrawal2025pillar0newfrontierradiology} & \releasedcode{https://github.com/YalaLab/pillar-pretrain} & Atlas & Qwen3-\allowbreak Embedding-8B & Volume & Head, chest and abdominopelvic CT & 86,411 chest CTs & Asymmetric volume--report contrast & Global \\
\addlinespace[1.7pt]\methodentry{RadZero3D}{Park et al.}{2025}{park2025radzero3d} & \unreleasedcode & V-JEPA 2 ViT & Sentence-BERT & Slice pairs & CT-RATE & 43,016 scans & Multi-positive finding contrast & Local \\
\addlinespace[1.7pt]\methodentry{SPECTRE}{Claessens et al.}{2025}{claessens2026scalingselfsupervisedcrossmodalpretraining} & \releasedcode{https://github.com/cclaess/SPECTRE} & Local and global ViTs & Qwen3-\allowbreak Embedding-\allowbreak 0.6B & Crops $\to$ volume & NLST, CT-RATE, INSPECT, Merlin and others & 229,619 series & Self-distillation followed by scan--report contrast & Global \\
\addlinespace[1.7pt]\methodentry{VELVET-Med}{Zhang et al.}{2025}{zhang2025velvet} & \releasedcode{https://github.com/ZiyangZhang0511/VELVET-Med} & 3D Swin & TriBERT & Volume & M3D-Cap & 38,875 pairs & Matching at report, sentence and word levels & Global + local \\
\addlinespace[1.7pt]\methodentry{ViSD-Boost}{Cao et al.}{2025}{cao2025boosting} & \releasedcode{https://github.com/alibaba-damo-academy/ViSD-Boost} & 3D ResNet-18 & BERT & Volume & CT-RATE & 20,000 patients & Organ/disease contrast and normality modeling & Local \\
\addlinespace[1.7pt]\methodentry{ASAP}{Wang et al.}{2026}{wang2026asap} & \releasedcode{https://github.com/ToniChopp/ASAP} & 3D ViT-B & CXR-BERT & Volume & CT-RATE & 47,149 pairs & Masked prediction, organ labels and sentence contrast & Local \\
\addlinespace[1.7pt]\methodentry{CAPTOR}{Jean-Mactoux et al.}{2026}{jeanmactoux2026captorvisionlanguagefoundationmodel} & \releasedcode{https://github.com/Guerbet-AI/CAPTOR} & 3D ResNet-152 & Clinical Longformer & 3D crops & Oncologic CT & 25,512 pairs & Contrast between regional crops and full findings & Global \\
\addlinespace[1.7pt]\methodentry{Curia-2}{Saporta et al.}{2026}{saporta2026curia2scalingselfsupervisedlearning} & \releasedcode{https://huggingface.co/raidium/curia-2} & 2D ViT-B/L/g & \textcolor{gray}{---} & Slices & CT and MRI & -- & Self-distillation with anatomy-guided masking & -- \\
\addlinespace[1.7pt]\methodentry{FlexiCT}{Li et al.}{2026}{li2026universal} & \releasedcode{https://github.com/ricklisz/FlexiCT} & Inflated ViT-B & Qwen3-\allowbreak Embedding-\allowbreak 0.6B & Slices $\to$ volume & 56 CT datasets & 266,227 volumes; 63,710 pairs & Self-distillation followed by caption contrast and negation & Global \\
\addlinespace[1.7pt]\methodentry{Jolia}{Khlaut et al.}{2026}{khlaut2026jolia} & \releasedcode{https://huggingface.co/raidium/Jolia} & Atlas with organ queries & Qwen3-\allowbreak Embedding-8B & Volume & CT-RATE, INSPECT, Merlin & 74,434 pairs & Scan--report and organ--section contrast & Global + local \\
\addlinespace[1.7pt]\methodentry{Jolia 2}{Khlaut et al.}{2026}{khlaut2026jolia2reconcilingvisionlanguage} & \unreleasedcode & Hiera-CT & Qwen3-\allowbreak Embedding-8B & Volume & CT-RATE, INSPECT, Merlin & 58,379 pairs & Scan/organ contrast, self-supervision and segmentation & Global + local \\
\addlinespace[1.7pt]\methodentry{nnFoundation}{Harsy et al.}{2026}{harsy2026nnfoundation} & \releasedcode{https://github.com/MIC-DKFZ/nnssl/tree/nnFoundation} & ResEnc-L or Primus & \textcolor{gray}{---} & 3D crops & CT, MRI and PET & 2.1M volumes & Masked autoencoding & -- \\
\addlinespace[1.7pt]\methodentry{Ontology-guided CT}{Liu et al.}{2026}{liu2026ontologyguidedchestctfoundation} & \unreleasedcode & V-JEPA 2.1 ViT-B & CXR-BERT & Volume & Chest CT & 115,314 studies & Report, organ, finding and attribute alignment & Global + local \\
\addlinespace[1.7pt]\methodentry{RADAR (DAMO)}{Zhang et al.}{2026}{zhang2026expert} & \releasedcode{https://github.com/alibaba-damo-academy/damo-radar} & 3D U-Net & BERT-base uncased$^{\ddagger}$ & Volume & Abdominal CT with contrast & $>$400k exams & Organ--text contrast and segmentation & Local \\
\addlinespace[1.7pt]\methodentry{RadFinder}{Ging et al.}{2026}{ging2026learningreadlookdiseaseaware} & \releasedcode{https://github.com/lmb-freiburg/radfinder} & SPECTRE + global transformer & Qwen3-\allowbreak Embedding-\allowbreak 0.6B & Volume & RefCT, CT-RATE, Merlin, INSPECT & 159k pairs (78k RefCT) & Report contrast, finding labels and slice--text matching & Global + local \\
\addlinespace[1.7pt]\methodentry{REAF}{He et al.}{2026}{he2026reaf} & \releasedcode{https://github.com/HiLab-git/REAF} & Scan/slice ViT-B & BiomedBERT$^{\ddagger}$ & Volume & CT-RATE & -- & Saliency-weighted report contrast & Global \\
\addlinespace[1.7pt]\methodentry{SigVLP}{Wang et al.}{2026}{wang2026sigvlp} & \releasedcode{https://github.com/WongJiayi/ReciproVox/tree/main/third_party/SigVLP} & 3D SigLIP 2-L & SigLIP 2-L$^{\ddagger}$ & 3D chunks & CT-RATE & -- & Chunk--organ text contrast & Local \\
\addlinespace[1.7pt]\methodentry{TotalFM}{Yamamoto et al.}{2026}{yamamoto2026totalfm} & \releasedcode{https://github.com/jichi-labo/TotalFM} & 3D ViT & Japanese ModernBERT & Organ crops & J-MID & 57k cases & Masked reconstruction and organ--sentence contrast & Local \\
\addlinespace[1.7pt]\methodentry{ULTRA}{Yu et al.}{2026}{yu2026ultraunifiedliftedtransformer} & \unreleasedcode & Lifted transformer & Qwen3-\allowbreak Embedding-\allowbreak 0.6B & Volume & CT-RATE, INSPECT, Merlin; CXR & 58k CT scans & Modality-specific contrast and classification & Global \\
\addlinespace[1.7pt]\methodentry{VoxelFM}{Moreno-Aguado et al.}{2026}{morenoaguado2026learningrobustvisualfeatures} & \releasedcode{https://github.com/rmaguado/VoxelFM} & 3D ViT & \textcolor{gray}{---} & 3D crops & CT-RATE, Merlin, NLST and others & $>$137k studies & DINO self-distillation & -- \\
\end{longtable}
\endgroup

\FloatBarrier
\section{Token Compression}
\label{sec:compression}

\begin{figure}[!htbp]
\centering
\includegraphics[width=\textwidth]{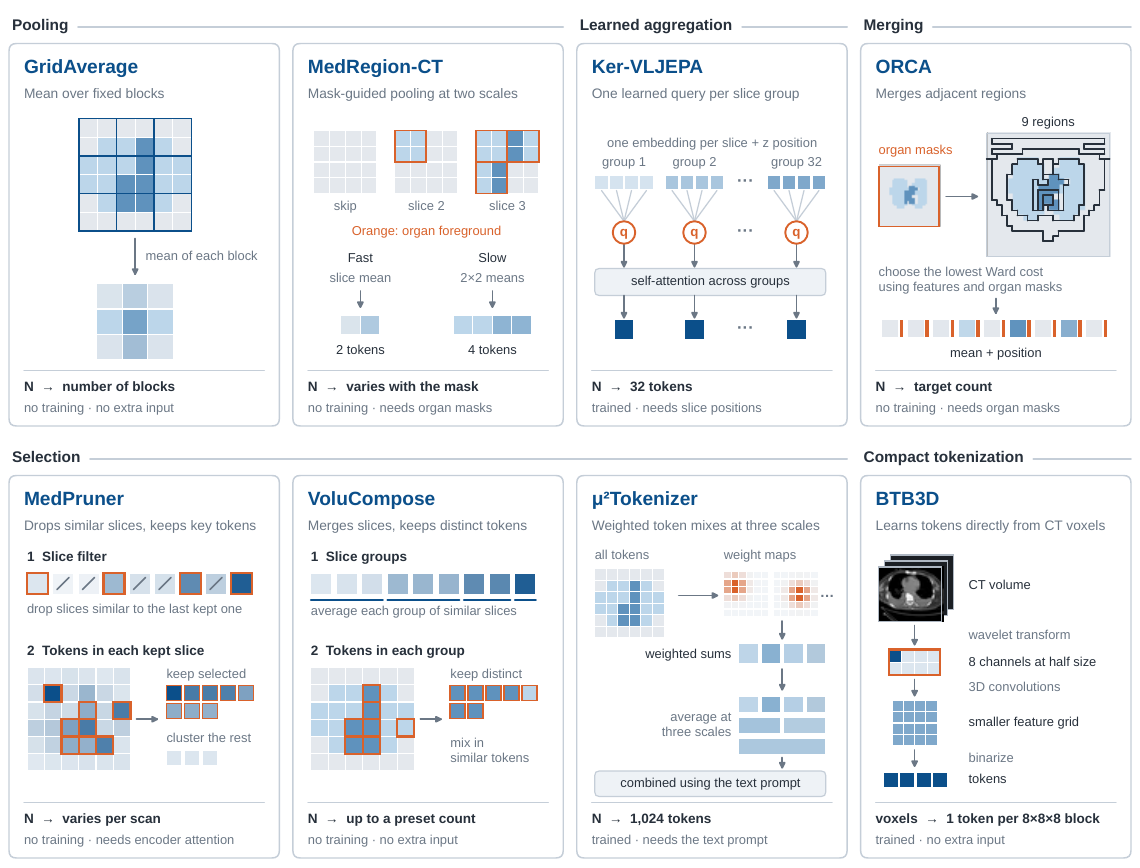}
\caption{Eight mechanisms for visual token compression in CT reporting.}
\label{fig:token-compression}
\end{figure}

Adjacent CT slices often show much of the same anatomy. Passing every encoded patch to a language model can therefore consume much of its context window with repeated observations. Token compression shortens this sequence. The challenge is to distinguish redundant views from subtle changes across slices that reveal a finding or define its extent.
For a slice-wise encoder that produces $T$ tokens for each of $D$ slices, the sequence length is $N=DT$. More generally, given an encoder output $Z\in\mathbb{R}^{N\times d}$, we write
\begin{equation}
Z_{\mathrm{c}}=h_{\mathrm{comp}}(Z)\in\mathbb{R}^{K\times d'},\qquad K<N,\qquad \rho=N/K,
\label{eq:token-compression}
\end{equation}
where $K$ is the output token count and $d$ and $d'$ are the input and output feature dimensions. The ratio $\rho$ measures the reduction in sequence length alone. For tokenizers that operate directly on CT voxels, we describe the spatial reduction from the voxel grid to the latent grid instead~\citep{hamamci2026better}. Figure~\ref{fig:token-compression} illustrates representative operations. Table~\ref{tab:compress} compares their use in reporting systems, including token budgets, auxiliary inputs, and training requirements.

\subsection{Compression Mechanisms}
\label{sec:compression-mechanisms}

Two choices determine what an output token represents: which input features contribute to it and how the model combines them. Image and video models offer examples of similarity-based merging, attention-guided pruning, and coarse-to-fine aggregation~\citep{bolya2022token,chen2024image,shang2025llava,yang2025visionzip,li2025tokenpacker}. In CT, the order of slices and the location of anatomical structures can also guide these choices.

\paragraph{Pooling and local aggregation.}
GridAverage replaces each regular block of the 3D feature grid with its mean~\citep{liang2026orca}. M3D-LaMed restores the grid from the encoder sequence and averages each $2\times2\times2$ block before projection, reducing $2{,}048$ tokens to $256$~\citep{bai2024m3d}. E3D-GPT also uses regular neighborhoods but learns the weights through strided 3D convolutions~\citep{lai2024e3d}.
MedRegion-CT uses a foreground mask of major organs to pool features at two scales~\citep[Eqs.~2--3]{kyung2026regionawaremultimodallargelanguage}. The fast pathway averages all spatial tokens on each slice containing foreground, yielding one token per retained slice. The slow pathway uses $2\times2$ average pooling within slices and retains local tokens at positions selected by the subsampled mask. Concatenating the two sequences gives $K=K_{\mathrm{fast}}+K_{\mathrm{slow}}$ visual tokens. This count varies with the mask and excludes the separate segmentation and attribute tokens.

\paragraph{Learned queries and soft selection.}
A learned query gathers information by assigning attention weights to input features. The number of queries determines the output count, but the features that contribute to each output can vary across scans. RadFM uses 32 latent queries per image or volume~\citep{wu2025towards}. Ker-VLJEPA also produces 32 tokens, but each query initially attends to a different depth interval. The model adds physical slice positions to the slice embeddings and applies global self-attention after summarizing the intervals~\citep{bumgardner2026curriculum}. In $\mu^2$Tokenizer, soft selection forms weighted sums of visual features rather than retaining individual tokens. The model combines features at three pooling scales and uses text-conditioned attention with $1{,}024$ learned queries in the reported configuration~\citep{10.1007/978-3-032-04971-1_1}.

\paragraph{Selection and pruning.}
MedPruner compares each slice with the last retained slice and skips encoding when the mean absolute pixel difference falls below a threshold. Within retained slices, it ranks tokens by encoder attention, keeps the highest-ranked tokens until their cumulative attention reaches a second threshold, and clusters the rest into summaries~\citep{liu2026medpruner}. CARVE instead divides the volume into depth intervals based on changes in slice features. It selects a set of tokens, called anchors, from representative slices but searches all slices for additional tokens that capture local changes~\citep{yi2026carve}. Thus, a slice that contributes no anchor can still supply evidence of a focal finding.

\paragraph{Merging and spatial constraints.}
Merging methods differ in whether visually similar features must also be spatially close. MedARC uses encoder attention, similarity to the prompt, and features from a frozen 3D model to score tokens. It retains salient tokens separately, samples anchors from the remaining tokens, and assigns each other token to its most visually similar anchor regardless of spatial distance~\citep{zhu2026medarc}. ORCA restricts each merge to adjacent regions on the 3D grid. It selects the pair with the smallest increase in within-region squared error (Ward's criterion), using both visual features and organ coverage. Each output combines the region's mean visual feature with an encoding of its centroid~\citep{liang2026orca}.

Selection and merging can also operate at different spatial scales. VoluCompose averages features at corresponding grid positions across similar consecutive slices. It uses hyperbolic distances to allocate tokens across slice groups, select distinctive anchors, and refine each anchor using its neighbors in feature space~\citep{ye2026volucomposeconstructingcompactvolumetric}. CARVE keeps the additional tokens retrieved across slices separate and merges eligible features only with nearby anchors in the same depth interval~\citep{yi2026carve}.

\paragraph{Spatial rearrangement and compact tokenization.}
Argus moves neighboring spatial features into the channel dimension before a two-layer projection~\citep{liu2025argus}. This rearrangement, termed pixel shuffle in the paper, produces fewer but wider tokens. The rearrangement itself can preserve all feature values, even though the subsequent projection may discard information.
BTB3D learns a compact representation directly from CT voxels. A 3D Haar wavelet transform produces eight frequency channels at half the resolution along each axis. Strided 3D convolutions further reduce the grid, and the sign of each feature determines its binary code~\citep{hamamci2026better}. Figure~\ref{fig:token-compression} illustrates the configuration with one latent token per $8\times8\times8$ voxels. This describes the sampling density of the latent grid, not the number of encoder tokens merged into each output.

\subsection{Information Preservation}
\label{sec:compression-information}

Consider a report describing a small solid nodule in the right upper lobe. The generator needs local evidence to characterize the nodule and a wider view of the lung to place it relative to the lobar fissures. Slice selection can remove the few views in which the nodule is visible. Pooling can retain those views but average the nodule's features with those of surrounding lung. Both operations may leave enough information to identify the lung while obscuring the finding itself.
In MedRegion-CT, a mask can miss a small nodule but still include other lung tissue on the same slice~\citep{kyung2026regionawaremultimodallargelanguage}. The nodule may then contribute to the slice mean even if the slow pathway retains no local token at its position. If the mask misses all foreground on that slice, neither pathway retains a token from it. Reg2RG processes the full volume and regional textures in separate streams and encodes mask geometry separately~\citep{chen2025large}. Such designs make it important to ask which findings remain visible in the global representation when the regional features miss them.

The position of a token in a regular grid indicates where its features originated. NV-Reason-CT retains the full encoder sequence and supplies the grid dimensions to the language model for positional encoding~\citep{myronenko2026nvreasonct3dvisuallanguage}. After compression, different spatial cues answer different questions. Physical slice positions in Ker-VLJEPA indicate depth along the scan, whereas the centroid of an ORCA region locates its center in three dimensions~\citep{bumgardner2026curriculum,liang2026orca}. A centroid alone does not describe the region's extent or the position of a lesion within it. In the ORCA study, adding centroid encodings to baseline compressors improved probe performance primarily for organ position~\citep{liang2026orca}. Whether a generated report assigns a nodule to the correct lobe requires a separate lesion-level assessment.

A report can correctly mention a nodule yet misstate its diameter, attenuation, or location. We therefore recommend checking whether the report identifies each lesion and, for matched lesions, whether it describes these attributes correctly. Comparing the same cases before and after compression can reveal errors concentrated in small lesions. Probes of the compressed features and image reconstruction provide complementary evidence about what the representation retains~\citep{liang2026orca,hamamci2026better}. Neither establishes which details the generator actually uses.
Coverage also matters when a prompt directs attention to a specific region. In medical visual question answering, Photon uses the instruction to guide token removal, while M3D-QAdapter samples tokens from regions identified by the question and retains a global token~\citep{fang2026photon,liu2026m3dqadapter}. A correct answer to a question about a lung nodule gives little evidence that the same representation supports reporting an incidental adrenal lesion visible on the scan. For full reports, evaluation should therefore include findings outside the region named in the prompt.

\subsection{Learning and Integration}
\label{sec:compression-integration}

Table~\ref{tab:compress} distinguishes built-in methods, which form part of the tokenizer or the image--language interface, from plug-in methods, which can be inserted into an existing pipeline. This distinction describes where compression occurs. A separate question is which components learn to produce or use the shorter sequence.
Training can determine what each visual token represents before the model ever sees a report. BTB3D learns its compact codes by reconstructing CT volumes~\citep{hamamci2026better}. Ker-VLJEPA instead freezes the slice encoder and trains a module to aggregate its embeddings across depth~\citep{bumgardner2026curriculum}. Even a fixed pooling rule can be part of a learned interface. M3D-LaMed initially freezes both the vision encoder and the language model and trains the projection that maps pooled features into the language model's embedding space~\citep{bai2024m3d}.

A training-free compression rule can still be paired with a generator adapted to its outputs. The MedARC study first adapted the vision--language model to the target dataset, then froze it during compression experiments~\citep{zhu2026medarc}. In contrast, the ORCA study trained a projector and fine-tuned the language model with low-rank adapters for each compression configuration~\citep{liang2026orca}. The first protocol tests how well an existing model tolerates a change in its visual input. The second tests how well a model can use that input after adaptation.

A pipeline that stores only the final encoder features cannot directly apply MedPruner's slice filter or recover the attention scores it uses for token selection~\citep{liu2026medpruner}. ORCA can operate on stored features if their grid coordinates and aligned organ masks are available~\citep{liang2026orca}. MedARC also uses the prompt to score tokens, so changing the clinical question may change which features the compressor retains~\citep{zhu2026medarc}. These requirements determine which intermediate results can be reused across requests for the same scan.
ORCA returns a specified number of tokens, whereas VoluCompose caps the output at $\lfloor\eta N\rfloor$ for retention fraction $\eta$~\citep{liang2026orca,ye2026volucomposeconstructingcompactvolumetric}. A fixed fraction therefore allows longer sequences for larger inputs. When visual and text tokens share a context window, the budget must accommodate all visual streams, including any auxiliary tokens, while leaving room for the prompt and report.

Table~\ref{tab:compress} compares nine methods that introduce a dedicated compression strategy or a compact volumetric tokenizer for CT reporting. We exclude systems that reduce the sequence solely through standard pooling, strided downsampling, or reuse of an existing resampler. Within each group, we order methods by year of first public description and alphabetically within each year.

\begin{table}[!htb]
\centering
\scriptsize
\setlength{\tabcolsep}{3pt}
\caption{Visual token compression for CT report generation.}
\label{tab:compress}
\overviewfont
\begin{tabularx}{\linewidth}{@{}L{.19}cYL{.16}L{.092}L{.15}@{}}
\toprule
\overviewlabel{Method} & \overviewlabel{Access} & \overviewlabel{Compression mechanism} & \overviewlabel{Additional inputs} & \overviewlabel{Training} & \overviewlabel{Token budget} \\
\midrule
\overviewgroup{6}{Built-in methods}
\addlinespace[2pt]
\methodentry{BTB3D}{Hamamci et al.}{2025}{hamamci2026better} & \releasedcode{https://github.com/ibrahimethemhamamci/BTB3D} & Applies a Haar transform and strided 3D convolutions, then quantizes the features into binary codes. & --- & Yes & Latent grid\newline $K=D'H'W'$ \\
\addlinespace[4pt]
\methodentry{MedRegion-CT}{Kyung et al.}{2025}{kyung2026regionawaremultimodallargelanguage} & \releasedcode{https://github.com/babbu3682/MedRegion-CT} & Combines one mean per foreground-bearing slice with local averages selected by the mask. & Predicted organ masks & No & Mask-dependent\newline $K=K_{\mathrm{fast}}+K_{\mathrm{slow}}$ \\
\addlinespace[4pt]
\methodentry{$\mu^2$Tokenizer}{Li et al.}{2025}{10.1007/978-3-032-04971-1_1} & \releasedcode{https://github.com/Siyou-Li/u2Tokenizer} & Learns weights to combine tokens at multiple scales and uses text to guide aggregation. & Instruction and relative positions & Yes & Fixed\newline $K=1{,}024$ \\
\addlinespace[4pt]
\methodentry{Ker-VLJEPA}{Bumgardner et al.}{2026}{bumgardner2026curriculum} & \releasedcode{https://huggingface.co/IBI-CAAI/Ker-VLJEPA-3B} & Uses one query per depth interval, then applies self-attention across intervals. & Physical slice positions & Yes & Fixed\newline $K=32$ \\
\addlinespace[6pt]
\overviewgroup{6}{Plug-in methods}
\addlinespace[2pt]
\methodentry{CARVE}{Yi et al.}{2026}{yi2026carve} & \unreleasedcode & Allocates tokens across depth intervals, selects anchors and local details, and merges nearby features. & Slice order and encoder attention & No & Target retention fraction \\
\addlinespace[4pt]
\methodentry{MedARC}{Zhu et al.}{2026}{zhu2026medarc} & \releasedcode{https://github.com/AbsterZhu/MedARC} & Retains salient tokens and merges redundant tokens into visually similar anchors. & Attention, text, and 3DINO features & No & Adaptive to scan and prompt \\
\addlinespace[4pt]
\methodentry{MedPruner}{Liu et al.}{2026}{liu2026medpruner} & \releasedcode{https://github.com/CUHK-AIM-Group/MedPruner} & Filters similar slices, retains high-attention tokens, and clusters the remaining tokens. & Original slices and encoder attention & No & Adaptive to scan \\
\addlinespace[4pt]
\methodentry{ORCA}{Liang et al.}{2026}{liang2026orca} & \releasedcode{https://github.com/renjie-liang/ORCA-3DCT} & Merges adjacent regions using anatomical guidance and encodes their centroids. & Organ masks and grid coordinates & No & User-specified\newline count $K$ \\
\addlinespace[4pt]
\methodentry{VoluCompose}{Ye et al.}{2026}{ye2026volucomposeconstructingcompactvolumetric} & \releasedcode{https://github.com/yezanting/VoluCompose} & Groups similar slices and refines distinctive anchors using neighbors in feature space. & Encoder attention for calibration only & No & Upper bound\newline $K\leq\lfloor\eta N\rfloor$ \\
\bottomrule
\end{tabularx}
\par\smallskip
\raggedright
\overviewlabel{Access:} \codeicon{1} Public code or weights (linked); \codeicon{0} no public release identified.\par
\overviewlabel{Training:} Whether the compression operation itself requires training. MedRegion-CT trains the interface but uses fixed pooling.\par
\overviewlabel{Token budget:} $K$ counts outputs of the listed component. For MedRegion-CT, only fast and slow visual tokens are counted. $D',H',W'$ are latent grid dimensions, $N$ is the input token count, and $\eta$ is the retention fraction.
\end{table}

\subsection{Quality and Efficiency}
\label{sec:compression-evaluation}

Comparisons at a common output budget test how well different compressors use the available tokens. Where feasible, an uncompressed baseline using the same encoder features also shows how shortening the sequence affects report quality, latency, and memory.
At matched visual token budgets, Suprijadi et al. found that anatomy-guided cropping improved clinical macro F1 over whole-volume input in 19 of 20 combinations of encoder, projector, and dataset across CT-RATE and Merlin~\citep{suprijadi2026resolution}. Yet the lung crops excluded some structures described in the reference reports. Better agreement on a predefined set of abnormality labels can therefore coexist with less evidence for other statements in the report. When a method changes the field of view, evaluation should identify which reference findings fall outside the retained anatomy.

To isolate the effect of the compression rule, use the same patients, input resolution, field of view, encoder, and decoder. Keep the projector and adaptation schedule fixed where possible. If a method requires a different projector, report its input width and which components were retrained. The connector comparisons in Argus and DesignSpace illustrate how the mapping from visual features to language embeddings can change alongside the token count~\citep{liu2025argus,baharoon2025exploring}.

Training costs depend on which stages a study includes. BTB3D used 64 H100 GPUs to train its tokenizer and 40 H100s for report generation~\citep{hamamci2026better}. Estimating GPU-hours also requires the duration of each stage. CT-GRAPH reports approximately 10 GPU-hours for its pipeline using frozen features~\citep{kalisch2025ct}. Such estimates need to specify whether they include pretraining and feature extraction.

In an AMOS-MM report generation experiment with Hulu-Med-7B, CARVE retained 19.3\% of the visual tokens~\citep{yi2026carve}. Compared with the full sequence, latency fell from 9.21 to 6.10 seconds, while ROUGE-L fell from 41.28 to 36.84. The change in text overlap does not establish which clinical findings, if any, were lost. Choosing a budget also requires checking the finding-level errors described in Section~\ref{sec:compression-information}.
The ORCA study illustrates why the time saved depends on which stage dominates generation~\citep{liang2026orca}. With Llama-3.1-8B on an NVIDIA B200, reducing the visual input from $13{,}824$ to $216$ tokens shortened the initial processing of the input sequence (prefill) from 371.5 to 11.8\,ms. Language-model time per report fell more modestly, from 1.84 to 1.43 seconds, because generating the report token by token accounted for most of the remaining time. On a 24\,GB NVIDIA L4, the shorter sequence fit in memory while the full sequence did not.

For deployment, peak memory and elapsed time should cover the entire path from CT input to completed report, including any mask prediction, encoding, compression and decoding. Comparisons also require the hardware, numerical precision, batch size and report length. For adaptive methods, the median token count describes a typical input, while the upper tails of the token count, latency and memory distributions reveal demands that averages can conceal. A budget selected on validation patients should be tested on separate patients to verify that the generator still reports the required findings and their attributes across the full anatomical region of interest.
\FloatBarrier

\section{Report Generation Models}
\label{sec:language}

Sections~\ref{sec:tokenization} and~\ref{sec:compression} examined how models encode 3D CT volumes and compress the resulting visual representations. We now consider how models select and organize findings in a report. Different statements require different evidence. The current CT may reveal a liver lesion and its location within a hepatic segment. Assessing growth requires comparison with the same lesion on an earlier examination of the patient.

\begin{figure}[!ht]
\centering
\includegraphics[width=\textwidth]{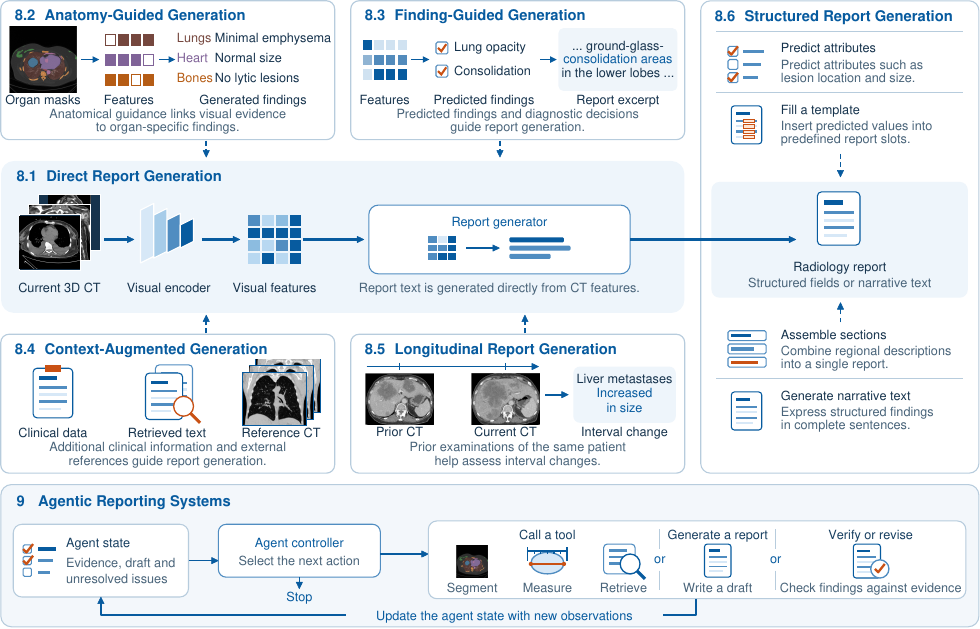}
\caption{Report generation mechanisms and agentic workflows for 3D CT reporting.}
\label{fig:report-generation}
\end{figure}

Figure~\ref{fig:report-generation} shows how the evidence available to the generator can vary. A decoder can write directly from the current CT (Sec.~\ref{sec:basic-generation}), focus on particular anatomical regions (Sec.~\ref{sec:regional-generation}) or draw on predicted findings (Sec.~\ref{sec:diagcond}). Clinical information and examples from other patients can guide what to include and how to phrase it (Sec.~\ref{sec:rag-generation}). Earlier examinations of the same patient support comparisons over time (Sec.~\ref{sec:longitudinal}). The dashed arrows indicate optional paths. Any of these approaches can produce structured output: the model can fill fields, assemble sections or turn a structured record into a narrative (Sec.~\ref{sec:structured-generation}).

These mechanisms can be combined. For example, CPR-RAG and ALTER both use anatomy to select evidence, but CPR-RAG retrieves organ descriptions from other cases, whereas ALTER compares regions across visits by the same patient~\citep{yang-etal-2026-cpr,li2026alter}. The distinction matters when evaluating a claim of interval change. Section~\ref{sec:reported-performance} examines which comparisons the published results support, and Sec.~\ref{sec:report-generation-discussion} considers how to trace errors to particular stages of generation. Section~\ref{sec:agentic} turns to systems that use intermediate observations to decide whether to seek more evidence, revise a report or stop.

\FloatBarrier
Table~\ref{tab:report-generators} summarizes 143 configurations from 142 papers. For each configuration, we distinguish the inputs available at inference from supervision used only during training. Where a paper describes several decoders, we identify the one used for reporting and omit model sizes that the paper gives inconsistently. We include methods that process CT volumes or multiple slices. Two related systems use a single slice and fall outside this scope: TGMT selects the slice with the largest visible tumor extent~\citep{10781518}, and the spine reporting method of Batool et al.\ uses one manually selected sagittal image per case~\citep{10904465}.

\begingroup
\scriptsize
\overviewfont
\newcommand{\partialmark}{\makebox[0pt][l]{\textsuperscript{\(\dagger\)}}}
\newcommand{\inventoryentry}{\addlinespace[2.8pt]\methodentry}
\setlength{\tabcolsep}{2pt}
\setlength{\LTcapwidth}{\linewidth}
\begin{longtable}{@{\extracolsep{\fill}}L{.18}cL{.177}L{.157}L{.115}L{.119}L{.146}@{}}
\caption{CT reporting methods and configurations.}\label{tab:report-generators}\\
\toprule
\overviewlabel{Method} & \overviewlabel{Code} & \overviewlabel{Core mechanism} & \overviewlabel{Inference inputs} & \overviewlabel{Generator} & \overviewlabel{Evaluation data} & \overviewlabel{Reporting scope} \\
\midrule
\endfirsthead
\multicolumn{7}{@{}l}{CT reporting methods (continued)}\\
\toprule
\overviewlabel{Method} & \overviewlabel{Code} & \overviewlabel{Core mechanism} & \overviewlabel{Inference inputs} & \overviewlabel{Generator} & \overviewlabel{Evaluation data} & \overviewlabel{Reporting scope} \\
\midrule
\endhead
\midrule
\multicolumn{7}{r@{}}{Continued on next page}\\
\endfoot
\bottomrule
\multicolumn{7}{@{}p{\linewidth}@{}}{\raggedright
\overviewlabel{Code:} \codeicon{1} Linked implementation \quad
\codeicon{1}\textsuperscript{\(\dagger\)} Component only \quad
\codeicon{0} No public code found by December 16, 2026. Trained weights may be unavailable.\par
\overviewlabel{Method:} Grouped by year of first public description. We use verified author spellings and descriptive labels for unnamed systems.\par
\overviewlabel{Core mechanism:} One key training or inference step. \quad
\overviewlabel{Inference inputs:} Include intermediate predictions but omit routine instructions.\par
\overviewlabel{Generator:} The reporting model or output head. Sizes refer to checkpoints. ``Unverified'' means we could not identify the decoder.\par
\overviewlabel{Evaluation data:} RadGenome denotes RadGenome-ChestCT. RAD-ChestCT provides labels for scoring findings extracted from reports.\par
\overviewlabel{Reporting scope:} Requested or evaluated outputs. Studies may score multiple outputs together.}\\
\endlastfoot
\overviewgroup{7}{2021}
\inventoryentry{Liver CT fields}{Loveymi et al.}{2021}{loveymi2021automatic} & \unreleasedcode & Learn separate features for each field & Nine CT slices; annotated lesion box and liver contours & Field predictors & ImageCLEF 2015 liver CT & Binary and multiple-choice fields \\*
\inventoryentry{Medical-VLBERT}{Liu et al.}{2021}{9509365} & \unreleasedcode & Alternate text pretraining and image-based generation & CT lesion features & Medical-VLBERT & Chinese COVID-19 CT & COVID-19 CT reports \\
\inventoryentry{WGAM + KIRN}{Yang et al.}{2021}{9669626} & \unreleasedcode & Guide attention with lesions and decoding with keywords & Brain CT features & Recurrent decoder & BCT-CHR & Brain CT reports \\
\overviewgroup{7}{2022}
\inventoryentry{CT2Rep (Lung-RADS)}{Chang et al.}{2022}{chang2022deep} & \unreleasedcode & Apply Lung-RADS rules to predicted attributes & Nodule features from semiautomatic masks & Templates & Taipei Medical University CT & Templated Lung-RADS reports \\
\overviewgroup{7}{2023}
\inventoryentry{PGCA}{Shi et al.}{2023}{shi-etal-2023-granularity} & \unreleasedcode & Align image regions and words through a pathology graph & Brain CT features & KIRN recurrent decoder & BCT-CHR & Chinese brain CT reports \\*
\inventoryentry{RadFM}{Wu et al.}{2023}{wu2025towards} & \releasedcode{https://github.com/chaoyi-wu/RadFM} & Pool scan features with learned Perceiver queries & Image features & MedLLaMA-13B & RadBench (mixed modalities) & Image captions \\
\inventoryentry{SL-DG}{Tang et al.}{2023}{tang2024work} & \unreleasedcode & Select slices and combine template and abnormality predictions & Sampled CT slices & Two-branch Transformer & CTRG-Brain; CTRG-Chest & Brain and chest reports \\
\inventoryentry{T3D}{Liu et al.}{2023}{liu2025t3d} & \unreleasedcode & Project frozen features pretrained across views & Frozen CT features & Qwen2.5-7B & CT-RATE & Chest CT reports \\
\inventoryentry{WGAM-HI}{Zhang et al.}{2023}{ZHANG2023107650} & \unreleasedcode & Align slices with sentences and lesions with words & Brain CT series & Two-level decoder & Brain CT & Brain CT reports \\
\overviewgroup{7}{2024}
\inventoryentry{3D-CT-GPT}{Chen et al.}{2024}{chen20243d} & \unreleasedcode & Pool and project 3D features as a visual prefix & Pooled 3D CT features & Vicuna-7B & CT-RATE subset; Dataset-XY & CT reports \\*
\inventoryentry{3DLVR}{Du et al.}{2024}{10822272} & \unreleasedcode & Adapt across domains using optimal transport & Chest CT; prior use unverified & Unverified & CT-RATE & Chest CT reports \\
\inventoryentry{BrainGPT}{Li et al.}{2024}{li2025towards} & \releasedcode{https://github.com/charlierabea/FORTE} & Tune on clinical instructions and sets of slices & Sampled brain CT slices & LLaMA-7B & 3D-BrainCT; CQ500 (labels) & Brain CT reports \\
\inventoryentry{C2RG}{Ye et al.}{2024}{10821939} & \unreleasedcode & Connect a cardiac ViT to an LLM via a Q-Former & Coronary CTA features & ChatGLM-6B & Coronary CTA (118 patients) & Coronary CTA reports \\
\inventoryentry{CRHAN}{Zhang et al.}{2024}{10561569} & \unreleasedcode & Model common and rare pathology co-occurrence & Brain CT features & Attention decoder & Brain CT & Brain CT reports \\
\inventoryentry{CT2Rep}{Hamamci et al.}{2024}{hamamci2024ct2rep} & \releasedcode{https://github.com/ibrahimethemhamamci/CT2Rep} & Condition decoding on relational memory & Current CT features & Transformer with memory & CT-RATE (initial release) & Findings only \\
\inventoryentry{CT2RepLong}{Hamamci et al.}{2024}{hamamci2024ct2rep} & \releasedcode{https://github.com/ibrahimethemhamamci/CT2Rep} & Fuse prior and current evidence with hierarchical memory & Current CT; prior CT and report & Multimodal transformer & CT-RATE (1,689 pairs) & Findings only \\
\inventoryentry{CT-AGRG}{Di Piazza et al.}{2024}{di2025ct} & \unreleasedcode & Predict abnormalities, then describe each one & CT features; predicted abnormalities & Biomedical GPT-2 & CT-RATE & Finding-specific sentences \\
\inventoryentry{CT-CHAT}{Hamamci et al.}{2024}{hamamci2026generalist} & \releasedcode{https://github.com/ibrahimethemhamamci/CT-CHAT} & Tune on instructions using frozen CT-CLIP features & CT-CLIP features & Llama-3.1 (8B, 70B) & CT-RATE; RAD-ChestCT & Chest CT reports \\
\inventoryentry{Dia-LLaMA}{Chen et al.}{2024}{chen2025dia} & \releasedcode{https://github.com/zhi-xuan-chen/Dia-LLaMA} & Use disease prototypes to prompt the decoder & CT features; predicted diagnoses & Llama-2-7B & CTRG-Chest & Chest CT reports \\
\inventoryentry{E3D-GPT}{Lai et al.}{2024}{lai2024e3d} & \unreleasedcode & Aggregate features with 3D convolutions & 3D CT features & Vicuna-7B & CT-RATE; BIMCV-R & CT reports \\
\inventoryentry{GHCL}{Shen et al.}{2024}{shen2024ghcl} & \unreleasedcode & Order training cases by estimated difficulty & Brain CT features & Unverified & BCT-CHR & Brain CT reports \\
\inventoryentry{M3D-LaMed}{Bai et al.}{2024}{bai2024m3d} & \releasedcode{https://github.com/BAAI-DCAI/M3D} & Pool 3D patches and project them into the LLM & Pooled CT features & Llama-2-7B & M3D-Cap & CT captions \\
\inventoryentry{Med-2E3}{Shi et al.}{2024}{shi2025med} & \releasedcode{https://github.com/MSIIP/Med-2E3} & Weight slices by instruction and fuse with 3D features & 3D features; instruction-weighted slices & Phi-3-mini & CT-RATE; M3D-Cap & Chest reports and CT captions \\
\inventoryentry{Merlin}{Blankemeier et al.}{2024}{blankemeier2026merlin} & \releasedcode{https://github.com/StanfordMIMI/Merlin} & Generate and assemble organ-system sections & CT features; section request & RadLLaMA-7B & Merlin (internal) & Organ sections and combined findings \\
\inventoryentry{MG-3D}{Ni et al.}{2024}{ni2026mg} & \releasedcode{https://github.com/Xuefeng-Ni/MG-3D} & Fine-tune the encoder with a knowledge-guided decoder & Pretrained CT features & Knowledge-based transformer & CTRG-Chest & Chest CT reports \\
\inventoryentry{MS-VLM}{Lee et al.}{2024}{lee2026read} & \unreleasedcode & Model slice dependencies with sparse attention & Ordered CT slice features & Vicuna-7B v1.5 & CT-RATE (3,039 volumes) & Findings only \\
\inventoryentry{MvKeTR}{Deng et al.}{2024}{deng2025mvketr} & \releasedcode{https://github.com/xiweideng/MvKeTR} & Fuse multiple views with retrieved reports & Multi-view CT; retrieved report embeddings & R2GenCMN decoder & CTRG-Chest & Chest CT findings \\
\inventoryentry{PCRL}{Zheng et al.}{2024}{zheng-etal-2024-see} & \releasedcode{https://github.com/Chauncey-Jheng/PCRL-MRG} & Pretrain with regional and textual pathology cues & Brain CT features & Llama-3-8B & CTRG-Brain subset & Chinese brain CT reports \\
\inventoryentry{Reg2RG}{Chen et al.}{2024}{chen2025large} & \releasedcode{https://github.com/zhi-xuan-chen/Reg2RG} & Train the decoder to link regions to their descriptions & CT features; anatomical masks & Llama-2-7B-Chat & RadGenome; CTRG-Chest & Regional findings and reports \\
\inventoryentry{Tissue-guided learning}{Shi et al.}{2024}{shi2024prior} & \unreleasedcode & Contrast scans and reports using tissue labels & Brain CT series & Unverified & BCT-CHR & Brain CT reports \\
\inventoryentry{ViT3D alignment}{Li et al.}{2024}{li2024vit3d} & \unreleasedcode & Project pooled features into a medical LLM & Pooled CT features & Asclepius-Llama3-8B & AMOS-MM validation & Chest, abdomen and pelvis descriptions \\
\inventoryentry{VividMed}{Luo et al.}{2024}{luo2025vividmed} & \releasedcode{https://github.com/function2-llx/MMMM} & Optionally localize phrases while decoding & CT features; grounding mode & Vicuna-7B v1.5 & Filtered CT-RATE & Findings and impression; optional grounding \\
\overviewgroup{7}{2025}
\inventoryentry{Abn-BLIP}{Zhong et al.}{2025}{zhong2026abn} & \releasedcode{https://github.com/zzs95/abn_blip} & Assign visual queries to specific abnormalities & Abnormality-aligned CTPA features & Llama-3 & BUH; INSPECT & Structured CTPA findings \\*
\inventoryentry{Argus}{Liu et al.}{2025}{liu2025argus} & \unreleasedcode & Pack neighboring patches by pixel shuffle before projection & Packed CT tokens & Llama-3.1 (8B, 70B) / 3.2 (3B) & CT-3DRRG (three test sets) & Chest reports and CTPA impressions \\
\inventoryentry{BTB3D}{Hamamci et al.}{2025}{hamamci2026better} & \releasedcode{https://github.com/ibrahimethemhamamci/BTB3D} & Quantize features from a 3D wavelet encoder & Quantized CT tokens & Llama-3.1-8B & CT-RATE; RAD-ChestCT & Findings and impression \\
\inventoryentry{Clinical context}{Di Piazza et al.}{2025}{di2025integrating} & \unreleasedcode & Add indications and demographics to CT features & CT; clinical indication, age and sex & CT2Rep / GPT-2 & CT-RATE (1,531 volumes) & Chest CT reports \\
\inventoryentry{COLIPRI}{Wald et al.}{2025}{wald2026comprehensive} & \releasedcode{https://huggingface.co/microsoft/colipri}\partialmark & Project frozen patch features into the language model & Frozen CT patch features & Qwen2.5 & CT-RATE validation & Findings only \\
\inventoryentry{Contrastive tuning}{Su et al.}{2025}{SU2025103240} & \unreleasedcode & Mine hard negatives for contrastive training & CT features & Multimodal LLM & CTRG-Brain; CTRG-Chest & Brain and chest reports \\
\inventoryentry{CT-Agent}{Mao et al.}{2025}{mao2026ct} & \unreleasedcode & Use regional answers to retrieve examples for synthesis & CT slices; regional answers; retrieved examples & LLaVA-Med tools; DeepSeek-V3 planner & CT-RATE & Findings by region \\
\inventoryentry{CT-ClearView}{Su et al.}{2025}{su2025clearview} & \unreleasedcode & Train against reports with inserted clinical errors & Sampled slice features & Llama-3-8B-Instruct & CTRG-Brain; CTRG-Chest & Brain and chest reports \\
\inventoryentry{CT-GRAPH}{Kalisch et al.}{2025}{kalisch2025ct} & \releasedcode{https://github.com/hakal104/CT-GRAPH} & Propagate information over an anatomical graph & CT features; predicted anatomical masks & Llama-2-7B & CT-RATE scans; RadGenome text & Chest CT findings \\
\inventoryentry{CTPA-Agent}{Zhong et al.}{2025}{zhong2025vision} & \releasedcode{https://github.com/zzs95/CTPA-Agent} & Combine regional findings and emphasize embolism & Predicted CTPA findings; regional descriptions & Llama-3 writer & BUH; INSPECT; JHU & Findings and impression \\
\inventoryentry{CT-SSG}{Di Piazza et al.}{2025}{di2025structured} & \unreleasedcode & Train a decoder on frozen slice-graph features & CT slice triplets; slice spacing & Autoregressive decoder & CT-RATE (5 folds) & Chest CT reports \\
\inventoryentry{Hulu-Med}{Jiang et al.}{2025}{jiang2025hulumedtransparentgeneralistmodel} & \releasedcode{https://github.com/ZJUI-AI4H/Hulu-Med} & Prune redundant visual tokens across slices & Ordered CT slices & Qwen2.5 (7B, 32B) / Qwen3-14B & AMOS-MM & Findings and impression \\
\inventoryentry{Interactive lesion reporting}{Gu et al.}{2025}{gu2025interactive} & \unreleasedcode & Segment lesions and predict attributes jointly & CT; lesion point prompts & Attribute head & KiTS23; MSD; private CT & Five lesion attributes \\
\inventoryentry{LUMEN}{Chang et al.}{2025}{CHANG2025104931} & \unreleasedcode & Detect and characterize nodules before drafting & Low-dose CT; predicted nodule attributes & LLM & Lung screening CT & Nodule reports \\
\inventoryentry{M3}{Hosseini et al.}{2025}{hosseini2025m3} & \releasedcode{https://github.com/serag-ai/M3} & Tune a 3D vision-language model for reports and VQA & CT features; target region & Phi-3-mini & AMOS-MM & Regional findings \\
\inventoryentry{Med3DVLM}{Xin et al.}{2025}{xin2025med3dvlm} & \releasedcode{https://github.com/mirthAI/Med3DVLM} & Fuse shallow and deep features in a two-stream projector & Low- and high-level CT features & Qwen2.5-7B & M3D-Cap & CT captions \\
\inventoryentry{MedRegion-CT}{Kyung et al.}{2025}{kyung2026regionawaremultimodallargelanguage} & \releasedcode{https://github.com/babbu3682/MedRegion-CT} & Combine regional features with lesion measurements & CT; predicted masks; lesion measurements & Llama-3.1-8B & RadGenome; Asan Medical Center & Six organ-system sections \\
\inventoryentry{MedVista3D}{Li et al.}{2025}{li2025medvista3d} & \unreleasedcode & Pretrain on scan, organ and disease descriptions & Pretrained CT features & Llama-3.1 & CT-RATE & Chest CT reports \\
\inventoryentry{MEPNet}{Zhang et al.}{2025}{zhang2025mepnet} & \releasedcode{https://github.com/YanzhaoShi/MEPNet} & Adjust prompts to how well each entity is learned & Slice features; learned entity prompts & Llama-3-8B & CTRG-Brain subset; BCT-CHR & Chinese brain CT reports \\
\inventoryentry{$\mu^2$LLM}{Li et al.}{2025}{10.1007/978-3-032-04971-1_1} & \releasedcode{https://github.com/Siyou-Li/u2Tokenizer} & Use text to weight tokens at multiple scales & Instruction-conditioned CT tokens & Llama-3.2 or Phi-3 (unclear) & CT-RATE; AMOS-MM; AbdomenAtlas 3.0 & Chest, abdominal and pelvic reports \\
\inventoryentry{RadGPT}{Bassi et al.}{2025}{bassi2025radgpt} & \releasedcode{https://github.com/MrGiovanni/RadGPT} & Fill a measurement template and rewrite it as prose & Structured measurements; matched style examples & Templates; Llama-3.1-70B & AbdomenAtlas 3.0; UCSF & Structured and narrative tumor reports \\
\inventoryentry{Radiologist Copilot}{Yu et al.}{2025}{yu2025radiologist} & \unreleasedcode & Plan regional analysis, select a template and revise & CT; predicted masks; tool findings; template & Qwen3-32B agent & AMOS-MM liver validation & Liver findings and impression \\
\inventoryentry{Recurrent features}{Tian et al.}{2025}{tian2025recurrent} & \unreleasedcode & Fuse recurrent slice features with stereo attention & Ordered CT slice features & Qwen2-VL-2B & M3D-Cap & CT captions \\
\inventoryentry{Region-guided VLM}{Buess et al.}{2025}{11287353} & \unreleasedcode & Select a representative slice per segmented region & One CT slice per segmented region & 2D VLM & AMOS-MM & Regional descriptions \\
\inventoryentry{Report augmentation}{Baharoon et al.}{2025}{baharoon2025exploring} & \releasedcode{https://github.com/bowang-lab/AMOS-MM-Solution} & Extend drafts with queried findings and normal templates & CT draft; predicted binary answers & LLaVA-style models & AMOS-MM validation; hidden test & Regional findings only \\
\inventoryentry{RRG-DPO}{Liu et al.}{2025}{liu2025rrg} & \releasedcode{https://github.com/ccarliu/RRG-DPO} & Tune preferences on clinically conflicting report pairs & Base-model CT features & CT2Rep / 3D-CT-GPT & CT-RATE (1,204 volumes) & Chest CT reports \\
\inventoryentry{SAMF}{Hosseini et al.}{2025}{hosseini2025slices} & \releasedcode{https://github.com/serag-ai/SAMF} & Fuse slice and volume features by prompt & Slice and aggregated volume features & Phi-3-mini & CT-RATE & Chest CT reports \\
\inventoryentry{SCALE-VLP}{Mahdizadeh et al.}{2025}{mahdizadeh2025scale} & \unreleasedcode & Weight contrastive pairs by spatial and clinical similarity & Pretrained CT features & Llama-2-7B & CT-RATE; external BIMCV-R & CT reports \\
\inventoryentry{S-LMR}{Tian et al.}{2025}{tian2025feature} & \releasedcode{https://github.com/synlp/S-LMR-CTRG} & Separate shared anatomy from slice-specific residuals & Shared anatomy and slice residuals & Qwen2-VL-2B & CT-RATE; M3D-Cap & CT-RATE findings; M3D captions \\
\inventoryentry{Structure observation}{Liu et al.}{2025}{liu2025structure} & \releasedcode{https://github.com/ccarliu/CTRG} & Select image patches with learned anatomical queries & CT patches selected by anatomical queries & BERT / Llama-2-7B & CT-RATE (1,204 volumes); CTRG-Chest & Findings only \\
\inventoryentry{VELVET-Med}{Zhang et al.}{2025}{zhang2025velvet} & \unreleasedcode & Pretrain by matching reports, sentences and words & Pretrained CT features & Medical Llama family & Filtered M3D-Cap & CT captions \\
\inventoryentry{ViSD-Boost}{Cao et al.}{2025}{cao2025boosting} & \releasedcode{https://github.com/alibaba-damo-academy/ViSD-Boost} & Learn normal anatomy and contrast disease features & Organ-level CT features & BLIP-style decoder & MedVL-CT69K & Abdominal CT reports \\
\overviewgroup{7}{2026}
\inventoryentry{2D slice selection}{Lian et al.}{2026}{lian2026data} & \unreleasedcode & Fuse spatial and frequency features from selected slices & Selected CT slices and local features & Llama-2-7B & M3D-Cap & CT captions \\*
\inventoryentry{2D MLLM adaptation}{Yu et al.}{2026}{yu2026adapting} & \unreleasedcode & Route slice features to experts by instruction & Adapted slice features & Phi-3-V & M3D-Cap & CT captions \\
\inventoryentry{3B adaptation}{Baid et al.}{2026}{BaiUjj_LowRank_MICCAISAT2026} & \unreleasedcode & Tune low-rank adapters on multiwindow slices & Selected multiwindow head CT slices & Qwen2.5-VL-3B & HEADLINE local and official validation & Findings and impression \\
\inventoryentry{AbSteering}{Fang et al.}{2026}{fang2026unleashing} & \unreleasedcode & Elicit abnormality reasoning and tune preferences & CT slice sequence & Qwen2.5-VL-7B / InternVL3-8B & CT-RATE validation & Findings and impression \\
\inventoryentry{ACS--GPT-2}{Aderinto and Ghaziasgar}{2026}{aderinto2027novel} & \unreleasedcode & Cross-attend to features from three anatomical planes & 3D CT features from three planes & GPT-2 & CT-RATE & Chest CT reports \\
\inventoryentry{AdaRAG-CT}{Liang et al.}{2026}{liang2026beyond} & \releasedcode{https://github.com/renjie-liang/Adaptive-RAG-for-3DCT-Report-Generation} & Retrieve on demand and regenerate a sentence & CT features; sentences retrieved as needed & Llama-3.1-8B / 3.3-70B & CT-RATE (2,987 volumes) & Findings and impression \\
\inventoryentry{ALTER}{Li et al.}{2026}{li2026alter} & \releasedcode{https://github.com/peytonkarlie/ALTER} & Compare regions across scans when a prior exists & Current CT; prior CT and report if available & RadLLaMA-7B & RadGenome validation; CTRG-Chest test & Regional reports \\
\inventoryentry{ASAP}{Wang et al.}{2026}{wang2026asap} & \releasedcode{https://github.com/ToniChopp/ASAP} & Pretrain with organ labels and sentence contrast & Pretrained CT features & M2KT reporting head & CTRG-Chest; CT-RATE & Chest CT reports \\
\inventoryentry{Astra}{Wang et al.}{2026}{wang2026astra} & \releasedcode{https://github.com/zh-Wang-Med/Astra} & Standardize report style and reward diagnostic consistency & CT features; anatomical template & Qwen2.5-VL & CTRgDB; six external cohorts & Findings; INSPECT impressions \\
\inventoryentry{Candidate selection}{Yoshimoto}{2026}{YosSho_Head_MICCAISAT2026} & \unreleasedcode & Choose between generated and cluster-based reports & CT slices; generated and medoid reports & T5-small; boosted selector & HEADLINE internal holdout & Selected head CT reports \\
\inventoryentry{CARVE}{Yi et al.}{2026}{yi2026carve} & \unreleasedcode & Select and merge tokens within depth intervals & Selected and merged CT tokens & Hulu-Med-7B & AMOS-MM & CT reports \\
\inventoryentry{CIRCA}{Bellmann et al.}{2026}{BelLou_CIRCA_MICCAISAT2026} & \unreleasedcode & Fuse soft-tissue windows and project bone slabs & Windowed CT slices; bone projections & Qwen2.5-VL-7B & HEADLINE local and official validation & Findings and assessment \\
\inventoryentry{CLarGen}{Maye-Lasserre et al.}{2026}{maye2026generating} & \releasedcode{https://github.com/ai-med/CLarGen} & Detect findings and retrieve matching reports & Predicted findings; retrieved reports; age and sex if available & MedGemma-27B & CT-RATE & Findings and impression \\
\inventoryentry{ConDiff}{Li et al.}{2026}{li2026positivenegativeunmentionedconstrained} & \unreleasedcode & Plan finding states and denoise masked text & CT; regional masks; predicted finding states & LLaDA-8B & RadGenome validation; CTRG-Chest test & Assembled regional reports \\
\inventoryentry{CPR-RAG}{Yang et al.}{2026}{yang-etal-2026-cpr} & \releasedcode{https://github.com/aimed-gist/cpr-rag} & Rerank cases by disease co-occurrence & CT features; retrieved regional text & Llama-3.1-8B & RadGenome validation & Organ-specific findings \\
\inventoryentry{CT-DiagVLM}{Shi et al.}{2026}{shi2026disease} & \unreleasedcode & Align disease queries with hybrid CNN and ViT features & CT features & BERT-base decoder & CT-RATE; RAD-ChestCT & Chest CT reports \\
\inventoryentry{CT enterography}{Minoccheri et al.}{2026}{10.1117/1.JMI.13.6.064501} & \unreleasedcode & Generate from images or retrieved impressions & CT montage or CT-retrieved text & MedGemma-4B & Enterography cohort & Impressions \\
\inventoryentry{CTInstruct}{Lei et al.}{2026}{lei2026versatile} & \releasedcode{https://github.com/ljy19970415/CTInstruct} & Align features at multiple scales before instruction tuning & Aggregated slice features & Qwen2-VL-7B & RP3D-Cap & Image captions \\
\inventoryentry{CT-RetrievR}{Buess et al.}{2026}{buess2026ct} & \unreleasedcode & Assemble retrieved sentences using pathology thresholds & CT embeddings; retrieved sentences & Retrieval only & CT-RATE & Sentence-based reports \\
\inventoryentry{DCP-PD}{Wang et al.}{2026}{wang2026enhancing} & \unreleasedcode & Drop findings from training prompts & CT features; predicted finding list & Llama-3-8B-Instruct & CT-RATE; RAD-ChestCT & Structured chest reports \\
\inventoryentry{DEAR}{Zhou et al.}{2026}{zhou2026mitigating} & \releasedcode{https://github.com/SCU-zly/DEAR} & Align organs and lesions in separate attention streams & CT; shared organ and lesion phrase lists & Llama-3-8B & CT-RATE; BIMCV-R (custom splits) & CT-RATE findings; BIMCV-R reports \\
\inventoryentry{DeCAD}{Wang et al.}{2026}{wang2026decomposedescribenarrowingdiagnosistoreport} & \unreleasedcode & Diagnose first, then compose text by region & Regional CT features; predicted diagnoses & Qwen3-4B & CT-RATE; Merlin & Assembled regional reports \\
\inventoryentry{Decision-first}{Lee et al.}{2026}{lee2026closingperceptionreportgapchest} & \unreleasedcode & Generate finding decisions before prose & Axial CT slices; generated finding states & Qwen3-VL-8B & CT-RATE (original and corrected) & Findings and impression \\
\inventoryentry{Diag2RG}{Huo et al.}{2026}{huo2026diag2rg} & \unreleasedcode & Model dependencies among segmented regions & Segmented chest regions & Text decoder & Two chest CT cohorts & Chest CT reports \\
\inventoryentry{Diagnose Before Reporting}{Chen et al.}{2026}{chen2026diagnosereportinganatomyguideddiagnostic} & \releasedcode{https://github.com/yinghemedical/VLM3D-2025} & Prompt the writer with regional diagnoses & CT; regional classifier predictions & Qwen3-8B & CT-RATE; VLM3D public test & Findings and impression \\
\inventoryentry{DiffVP}{Tian et al.}{2026}{tian2026diffvp} & \releasedcode{https://github.com/ArielTYH/DiffVP} & Turn differences from a normal scan into visual prompts & CT; sampled normal CT; predicted cues; masks on RadGenome & Llama-2-7B & RadGenome; CTRG-Chest & Region-based chest reports \\
\inventoryentry{Dual-LLM CTRG}{Liu et al.}{2026}{liu2026mimicking} & \releasedcode{https://github.com/ccarliu/CTRG/tree/Mimicking-Radiologists} & Propose abnormalities, then filter patches for reporting & CT; predicted abnormalities; clinical history if available & Two Llama-3.2-3B models & CT-RATE; CTRG-Chest & CT-RATE reports; CTRG findings \\
\inventoryentry{E-Head}{Kondo and Kasai}{2026}{KonSat_EHead_MICCAISAT2026} & \unreleasedcode & Pool tokens per series and combine both series & Bone and soft-tissue series & Qwen3.5-4B & HEADLINE local and official validation & Findings and assessment \\
\inventoryentry{Entity-aware priors}{Yang et al.}{2026}{YanSha_EntityAware_MICCAISAT2026} & \unreleasedcode & Prompt with predicted findings and diagnoses & CT; predicted finding and diagnosis labels & Qwen3.5 & HEADLINE local and official validation & Findings and assessment \\
\inventoryentry{ERBrain}{Chen et al.}{2026}{Chen2026.07.11.26357421} & \unreleasedcode & Prioritize critical signs in training and prompting & Volumetric brain CT & DeepSeek-R1-Distill-Qwen-32B & Internal and three external cohorts & Chinese brain CT reports \\
\inventoryentry{Evidence checklists}{Heng et al.}{2026}{HenYue_Balancing_MICCAISAT2026} & \unreleasedcode & Check retrieved findings against the current scan & CT; retrieved positive and negative findings & Qwen2.5-7B & CT-RATE validation & Chest CT reports \\
\inventoryentry{EXACT-CHAT}{Bai et al.}{2026}{bai2026exactexplainableanomalyawarevision} & \releasedcode{https://github.com/JasonW375/EXACT} & Condition text on predicted disease states & CT features; disease predictions; draft for revision & Llama-3.1-8B; GPT-4.1 editor & CT-RATE; MianYang; RAD-ChestCT & Initial and revised reports \\
\inventoryentry{Finding-aware alignment}{Park et al.}{2026}{ParJin_FindingAware_MICCAISAT2026} & \releasedcode{https://github.com/JINAILAB/Headline-CT-report-challenge} & Align patches with findings during encoder training & Soft-tissue head CT series & Qwen2.5-7B & HEADLINE internal validation & Findings and assessment \\
\inventoryentry{FiReGen}{Kachole and Bakas}{2026}{KacSan_FiReGen_MICCAISAT2026} & \releasedcode{https://github.com/IUCompPath/MICCAI26_Challenge_HEADLINE} & Select by consensus across report candidates & CT; retrieved reports; optional generated draft & Qwen2.5-1.5B draft & HEADLINE internal (100 cases) & Selected head CT reports \\
\inventoryentry{FORA}{Er et al.}{2026}{er2026reliable} & \releasedcode{https://github.com/forithmus/FORA} & Generate from localized clinical concepts & CT tokens; finding plan; measurements and local views & Gemma-4-31B-it & Internal; Merlin; CT-RATE & Findings only \\
\inventoryentry{HEMP}{Xu et al.}{2026}{xu-etal-2026-hemp} & \unreleasedcode & Align entities to image tokens and retrieve report cues & CT features; training-report memory & MedGemma-4B & CTRG-Brain subset; CTRG-Chest & Brain and chest reports \\
\inventoryentry{HiFi-Rep}{Limaroon et al.}{2026}{LimKee_HiFiRep_MICCAI2026} & \releasedcode{https://github.com/rqobistp/HiFi-Rep} & Pack patches from three planes into feature channels & CT slices in three planes & MedGemma-4B & CT-RATE validation & Chest CT reports \\
\inventoryentry{HoloCT}{Xie et al.}{2026}{xie20263d} & \releasedcode{https://github.com/alibaba-damo-academy/HoloCT} & Train jointly on CT reporting and segmentation & CT; reporting or grounding prompt & Qwen3-VL (4B, 8B) & CT-RATE-RG and 10 others & Narrative, structured and grounded reports \\
\inventoryentry{Jolia}{Khlaut et al.}{2026}{khlaut2026jolia} & \releasedcode{https://huggingface.co/raidium/Jolia}\partialmark & Decode each organ section from frozen features & CT features; organ request & Qwen3.5-9B & Merlin (5,125 reports) & Findings by organ \\
\inventoryentry{Ker-VLJEPA}{Bumgardner et al.}{2026}{bumgardner2026curriculum} & \releasedcode{https://huggingface.co/IBI-CAAI/Ker-VLJEPA-3B} & Pool depth intervals with learned queries & Slice features; physical slice positions & Llama-3.2-3B & CT-RATE (2,984 volumes) & Findings only \\
\inventoryentry{Lesion evidence tokens}{Zhao et al.}{2026}{10.1007/978-3-032-38062-3_31} & \unreleasedcode & Pool visual evidence into a small set of tokens & CT; attribute query & M3D / InternVL3.5 / Qwen2.5-VL & Ovarian CT; LIDC-IDRI & Categorical lesion attributes \\
\inventoryentry{LLM-CAD}{Ji et al.}{2026}{11711048} & \unreleasedcode & Constrain drafting to measured vascular evidence & CTA measurements and vessel assignments & LLM & Abdominal CTA (105 cases) & Aneurysm CTA drafts \\
\inventoryentry{LungCA framework}{Katar et al.}{2026}{katar2026explainable} & \unreleasedcode & Pool slice features with learned queries & Five slices selected by a radiologist & GPT-2 & LungCA (77 test patients) & Parenchymal findings in Turkish and English \\
\inventoryentry{Mamba-FactAlign}{Li et al.}{2026}{li2026volumetric} & \unreleasedcode & Gate visual prompts and reward clinical accuracy & CT features from multiple views & Text decoder & CTRG-Chest & Chest CT reports \\
\inventoryentry{MARCH}{Lin et al.}{2026}{lin2026march} & \unreleasedcode & Draft, retrieve evidence and resolve agent disagreements & CT draft; regional findings; retrieved cases & Llama-2-7B; GPT-4.1, GPT-4o & RadGenome & Findings only \\
\inventoryentry{Med3D-R1}{Lai et al.}{2026}{lai2026med3d} & \releasedcode{https://github.com/laihaoran/Med3D-R1} & Upweight abnormality tokens in supervised tuning & CT features & Qwen2.5-3B & CT-RATE validation & Findings and impression \\
\inventoryentry{MedARC}{Zhu et al.}{2026}{zhu2026medarc} & \releasedcode{https://github.com/AbsterZhu/MedARC} & Keep salient tokens and merge similar ones & CT tokens; prompt; 3DINO salience & Qwen3-VL-4B & CT-RATE validation & Chest CT reports \\
\inventoryentry{MedPruner}{Liu et al.}{2026}{liu2026medpruner} & \releasedcode{https://github.com/CUHK-AIM-Group/MedPruner} & Skip similar slices and prune tokens by attention & Pruned CT tokens & Hulu-Med / MedGemma / Qwen3-VL & AMOS-MM & Findings and impression \\
\inventoryentry{MedScribe}{Orlando et al.}{2026}{orlando2026medscribe} & \unreleasedcode & Select local evidence until the agent stops & Template or draft; CT measurements; retrieved text & Llama-3.1-8B & CT-RATE; RAD-ChestCT & Template completion or draft revision \\
\inventoryentry{MonteRET}{Lin et al.}{2026}{lin2026monteret} & \unreleasedcode & Revise a draft using regional retrieval & CT draft; region-matched reports & Llama-2-7B-Chat draft & RadGenome; Weill Cornell & Findings only \\
\inventoryentry{Multi-study VLM}{Shukla et al.}{2026}{ShuRah_AUnified_MICCAISAT2026} & \unreleasedcode & Combine text generation with contrastive learning & One or more CT or MRI volumes & MMed-Llama-3-8B & Penn Medicine BioBank (CT/MRI) & CT and MRI reports \\
\inventoryentry{nnFoundation}{Harsy et al.}{2026}{harsy2026nnfoundation} & \releasedcode{https://github.com/MIC-DKFZ/nnssl/tree/nnFoundation} & Adapt frozen 3D features with a spatial projector & Frozen CNN or ViT CT features & Qwen2.5-VL-3B & CT-RATE; Merlin & Chest and abdominal reports \\
\inventoryentry{NV-Reason-CT}{Myronenko et al.}{2026}{myronenko2026nvreasonct3dvisuallanguage} & \releasedcode{https://github.com/NVIDIA-Medtech/NV-Reason-CT} & Reward agreement on sets of abnormal findings & 3D CT volume & Qwen3.5-4B & CT-RATE; Merlin; RAD-ChestCT & Chest findings and impression; Merlin findings \\
\inventoryentry{OmniCT}{Lin et al.}{2026}{lin2026omnict} & \releasedcode{https://github.com/alibaba-damo-academy/OmniCT} & Fuse global and organ features & Slice triplets; mask-selected organ features & Qwen2.5-3B & CT-RATE & Chest reports scored by labels \\
\inventoryentry{ORCA}{Liang et al.}{2026}{liang2026orca} & \releasedcode{https://github.com/renjie-liang/ORCA-3DCT} & Merge adjacent regions using anatomy & CT tokens; predicted masks; coordinates & Llama-3.1-8B & CT-RATE & Chest CT reports \\
\inventoryentry{Organ-aware follow-up}{Chen et al.}{2026}{CheYan_OrganAware_MICCAISAT2026} & \unreleasedcode & Train on organ-specific and full follow-up reports & Current and prior CT; prior report; generated organ summaries & Qwen2.5-7B & Longitudinal abdominal CT & Structured tumor follow-up reports \\
\inventoryentry{ORGANIC-3D}{Liu et al.}{2026}{liu2026organic3d} & \releasedcode{https://github.com/lzl199704/organic3d} & List findings from organ features before drafting & Organ tokens; predicted findings & Qwen3.5-4B & CT-RATE; Merlin & Free-text and label-based reports \\
\inventoryentry{RAD3D-Prefix}{Sharma et al.}{2026}{sharma2026revisiting} & \unreleasedcode & Combine image features and diagnostic scores in a prefix & CT features; diagnostic logits & Llama-3.2-1B & CT-RATE; INSPECT (custom split) & CT-RATE findings; INSPECT impressions \\
\inventoryentry{RadAgent}{Roschewitz et al.}{2026}{roschewitz2026radagent} & \releasedcode{https://github.com/eth-medical-ai-lab/rad-agent} & Check a draft with tools and revise & Draft; checklist; CT tool outputs & CT-CHAT draft; Qwen3-14B agent & CT-RATE; RAD-ChestCT & Chest report revision \\
\inventoryentry{RadCite}{Zheng et al.}{2026}{zheng2026grounding} & \unreleasedcode & Link statements to indexed regions & Indexed CT region tokens and measurements & Qwen3-8B & Filtered CT-RATE validation & Grounded findings and impression \\
\inventoryentry{RadSight}{Liu et al.}{2026}{liu2026radsight} & \releasedcode{https://github.com/alibaba-damo-academy/damo-RadSight} & Train perception and diagnosis before reporting & 3D CT features & Qwen3-VL (4B, 8B) & CT-RATE & Findings and impression \\
\inventoryentry{Rad-VL-JEPA}{Wang et al.}{2026}{wang2026decouplingperceptiongenerationagentic} & \unreleasedcode & Select visual queries and edit a draft using the answers & Retrieved reports; clinical context; prior reports if available; visual answers & Claude Opus 5.5 editor & CT-RATE validation & Revised findings and impression \\
\inventoryentry{RAGOR-CT}{Chen et al.}{2026}{chen2026ragor} & \unreleasedcode & Choose image, text or no retrieval per organ & CT; predicted masks; optional retrieved evidence & Llama-3.1-8B & CT-RATE; RAD-ChestCT; Merlin & Chest and abdominal reports \\
\inventoryentry{ReadCT}{Monshi and Monshi}{2026}{monshi2026readct} & \unreleasedcode & Compress 3D features into a visual prefix & Volumetric chest CT features & LSTM & CT-RATE; external BIMCV-R & Findings only \\
\inventoryentry{RegionGate-CT}{Rahman et al.}{2026}{rahman2026regiongate} & \unreleasedcode & Gate global context by anatomical region & Global and regional CT features; geometry & LLM & RadGenome & Anatomically grounded reports \\
\inventoryentry{RenalCLIP}{Tao et al.}{2026}{tao2026disease} & \releasedcode{https://github.com/dt-yuhui/RenalCLIP} & Project frozen renal features into an LLM & Expert-reviewed 3D kidney crop & BioMistral-7B & Internal renal CT & Single-kidney findings and impression \\
\inventoryentry{Resolution study}{Suprijadi et al.}{2026}{suprijadi2026resolution} & \unreleasedcode & Compare Curia resampling with Primus projection & Lung or body crop from predicted masks & Gemma-3-4B / Qwen3-VL-2B & CT-RATE; Merlin & Chest reports; Merlin findings or full reports \\
\inventoryentry{CTRuleBank}{Liang et al.}{2026}{liang2026learningrulebankrevise} & \releasedcode{https://github.com/renjie-liang/CT-RuleBank} & Apply learned editing rules or leave the draft unchanged & Draft; applicable rules; CT predictions and measurements & gpt-oss-120b editor & CT-RATE (1,564 scans) & Local report revision \\
\inventoryentry{SegReg-Rep}{Li et al.}{2026}{li2026segreg} & \releasedcode{https://github.com/BlueRainbow2000/SegReg-Rep}\partialmark & Pretrain on segmented regions and matching text & CT features; anatomical segmentation & Qwen2.5-3B & CT-RATE & Findings only \\
\inventoryentry{SelfCue / SelfCue-KD}{Liang et al.}{2026}{liang2026selfcue} & \releasedcode{https://github.com/renjie-liang/SelfCue-CT} & Contrast cue conditions or distill the decoder & CT; probe predictions for SelfCue only & Llama-3.1-8B / MedGemma-27B & CT-RATE (1,564 or 2,987 volumes) & Findings and impression \\
\inventoryentry{SliceWorld}{Tian et al.}{2026}{tian2026sliceworld} & \releasedcode{https://github.com/synlp/SliceWorld} & Track anatomy, lesions and uncertainty across slices & Ordered slice-state features & Qwen3 (1.7B, 4B) / Ministral-3-3B & CT-RATE; M3D-Cap & Chest reports and CT captions \\
\inventoryentry{Sparse concept channels}{Nooralahzadeh et al.}{2026}{nooralahzadeh2026sparse} & \unreleasedcode & Edit a normal template using ten channels per finding & Predicted findings from frozen CT features & Corpus-based template & CT-RATE (1,564 scans) & Findings only \\
\inventoryentry{Stone pre-report}{Karatoprak et al.}{2026}{karatoprak2026automated} & \unreleasedcode & Localize kidneys and characterize stones & Predicted stone features and kidney location & Templates & Noncontrast CT (fivefold CV) & Stone pre-reports \\
\inventoryentry{TACMRN}{He et al.}{2026}{he2026tacmrn} & \unreleasedcode & Fuse features across scales with triple attention & Brain CT features & Unverified & CTRG-Brain & Brain CT reports \\
\inventoryentry{TIF-GRPO}{Lin et al.}{2026}{lin2026regulating} & \releasedcode{https://github.com/ZJU4HealthCare/TIF-GRPO}\partialmark & Penalize omissions and false findings in GRPO & CT features & Qwen3-VL-4B & CT-RATE-Report; AMOS-MM-Report & Findings and impression \\
\inventoryentry{TotalFM}{Yamamoto et al.}{2026}{yamamoto2026totalfm} & \releasedcode{https://github.com/jichi-labo/TotalFM}\partialmark & Generate sections from organ crops and identities & Organ crops; organ identities & RadLLaMA-7B & Merlin & Organ-system sections \\
\inventoryentry{ULTRA-VLM}{Yu et al.}{2026}{yu2026ultraunifiedliftedtransformer} & \unreleasedcode & Pack adjacent patches before projection & CT features; optional predicted findings & Qwen3.5-9B & CT-RATE (3,039 volumes) & Findings and impression \\
\inventoryentry{U-VLM}{Shi et al.}{2026}{shi2026u} & \releasedcode{https://github.com/yinghemedical/U-VLM} & Inject encoder features at matching decoder layers & Hierarchical CT features & Six-layer transformer & CT-RATE; AbdomenAtlas 3.0 & Chest reports; abdominal tumor reports \\
\inventoryentry{VoluCompose}{Ye et al.}{2026}{ye2026volucomposeconstructingcompactvolumetric} & \releasedcode{https://github.com/yezanting/VoluCompose} & Group similar slices and combine anchor tokens & Compressed CT tokens & Hulu-Med / MedGemma / Qwen2.5-VL / Qwen3-VL & AMOS-MM & Findings and impression \\
\end{longtable}
\endgroup

\subsection{Direct Report Generation}
\label{sec:basic-generation}

In direct report generation, a decoder writes from visual features of the current CT examination. It learns which observations to mention and how to describe them without requiring a separate prediction of each finding or a description of each region. A task instruction can specify the requested output, such as the findings section, without providing any observations about the patient. Both task-specific decoders and pretrained language models can generate reports this way.
Following Eq.~\eqref{eq:ct-visual-pipeline}, let $V$ denote the CT volume and $X$ the visual embeddings supplied to the decoder. The mapping $P$ combines optional compression and projection of the encoder output. Given an optional instruction $q$, an autoregressive decoder with parameters $\theta$ assigns the following probability to a report $R=(y_1,\ldots,y_T)$:
\begin{equation}
X=P(f_{\mathrm{enc}}(V)), \qquad
p_\theta(R\mid V,q)=\prod_{t=1}^{T}p_\theta(y_t\mid y_{<t},X,q).
\label{eq:direct-report-generation}
\end{equation}
\pagebreak[3]

As a report grows, the decoder needs access both to the image and to what it has already written. CT2Rep maintains a relational memory of preceding decoder outputs and uses it to adjust the scale and shift parameters of layer normalization in its transformer decoder~\citep{hamamci2024ct2rep}. This memory tracks the current report. CT2RepLong also incorporates information from an earlier visit (Sec.~\ref{sec:longitudinal}). ReadCT keeps the image available throughout generation: the CT representation initializes the hidden state of a single-layer long short-term memory (LSTM) decoder, provides a visual prefix and modulates token features at every step~\citep{monshi2026readct}.

For a pretrained language model, the mapping $P$ determines how CT features enter a sequence of text embeddings. M3D-LaMed pools spatial features from a 3D encoder and inserts the projected embeddings into the sequence~\citep{bai2024m3d}. Similarly, 3D-CT-GPT supplies pooled volumetric features as a visual prefix to Vicuna-7B~\citep{chen20243d}. CT-CHAT learns a multimodal projector while keeping the CT-CLIP encoder frozen~\citep{hamamci2026generalist}. The way neighboring features are combined matters for small structures. Averaging can obscure differences between patches, whereas Argus moves neighboring patch features into separate channels before projection~\citep{liu2025argus}.
The mapping can also weight slices differently. MS-VLM first relates slices through sparse attention, then uses learned queries to summarize the sequence for the decoder~\citep{lee2026read}. Med-2E3 combines volumetric features with slice features weighted by their relevance to the instruction~\citep{shi2025med}. In this case, $P$ in Eq.~\eqref{eq:direct-report-generation} also depends on $q$. An instruction can therefore change which slices contribute most without telling the decoder that a particular abnormality is present.

To determine whether generation is direct, it matters when the model uses diagnostic information. CT-SSG trains a slice graph encoder to classify abnormalities, freezes it and trains an autoregressive decoder on its features~\citep{di2025structured}. The decoder receives the features rather than the classifier's decisions. CT-ClearView uses reports with deliberately introduced clinical errors during training but generates reports from the patient's CT slices at inference~\citep{su2025clearview}. Even an explicit list of findings need not guide generation. In the structured training format of NV-Reason-CT, the list follows the report and supplies a reward signal~\citep{myronenko2026nvreasonct3dvisuallanguage}. Those later tokens cannot guide words already generated.
A direct decoder can describe an unexpected observation outside a predefined disease vocabulary. If it omits a small pulmonary nodule, however, the report alone cannot tell us whether the representation retained the relevant detail or the decoder failed to use it. The next two subsections examine what becomes observable when a model explicitly selects a region or predicts a finding before writing.

\subsection{Anatomy-Guided Generation}
\label{sec:regional-generation}

\begin{figure}[!htbp]
\centering
\begingroup
\setlength{\unitlength}{\dimexpr\linewidth/470\relax}
\newcommand{\panelcredit}[3]{\overviewfont\mdseries\fontsize{6.8}{7.5}\selectfont
  \textbf{#1~\citep{#2}}\enspace\raisebox{.4ex}{\rule{.8pt}{.8pt}}\enspace Related: #3}
\begin{picture}(470,244)
\put(0,0){\includegraphics[width=\linewidth]{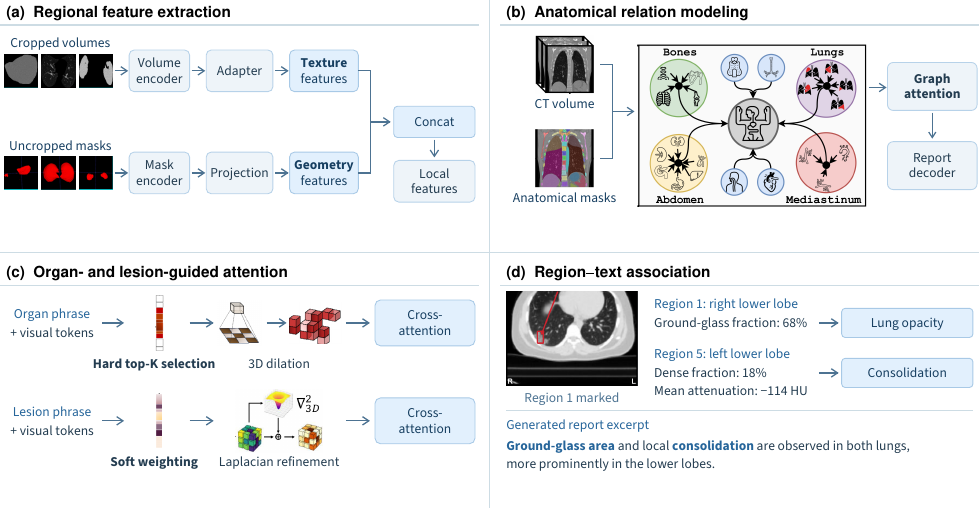}}
\put(3,129){\panelcredit{Reg2RG}{chen2025large}{OmniCT~\citep{lin2026omnict}, SegReg-Rep~\citep{li2026segreg}}}
\put(243,129){\panelcredit{CT-GRAPH}{kalisch2025ct}{Diag2RG~\citep{huo2026diag2rg}, PGCA~\citep{shi-etal-2023-granularity}}}
\put(3,4){\panelcredit{DEAR}{zhou2026mitigating}{ViSD-Boost~\citep{cao2025boosting}}}
\put(243,4){\panelcredit{RadCite}{zheng2026grounding}{Reg2RG~\citep{chen2025large}, VividMed~\citep{luo2025vividmed}}}
\end{picture}
\endgroup
\caption{Anatomy-guided CT report generation.}
\label{fig:regional-findings}
\end{figure}
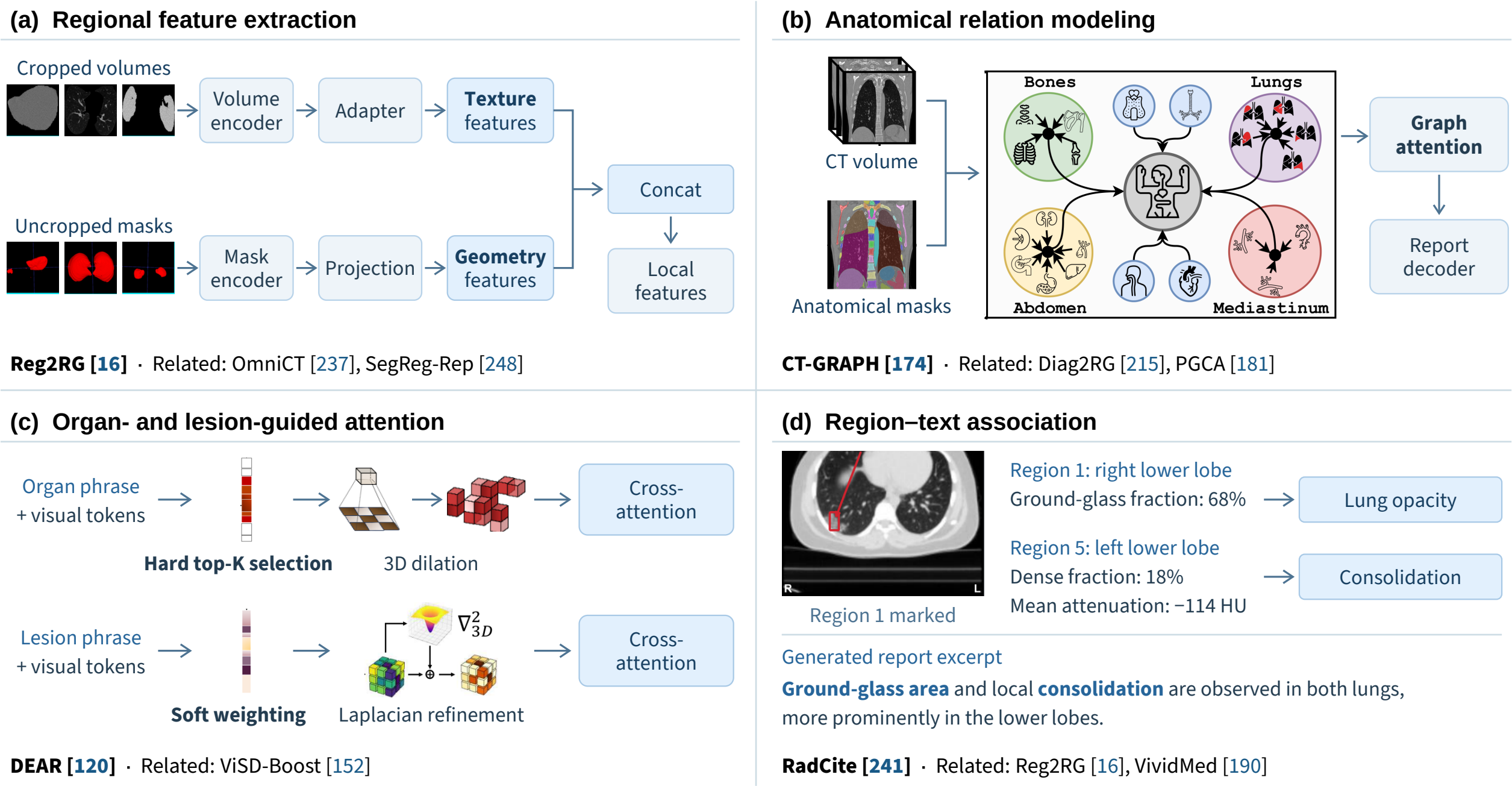

A pulmonary nodule may be visible on only a few slices. Describing its margins requires local detail, whereas assigning it to the correct lobe requires a wider view. Anatomy-guided methods address both needs by selecting features from specific regions and relating those features to surrounding structures. Some also link individual statements in the report to the regions that support them (Fig.~\ref{fig:regional-findings}).

A crop preserves local detail but can obscure the region's position in the volume. Reg2RG encodes the crop for texture and the uncropped mask for size and position (Fig.~\ref{fig:regional-findings}a). It concatenates the two representations for each region and supplies them to the decoder alongside whole-volume features. Varying the order of regions during training encourages the model to identify each structure from its features rather than its position in the sequence~\citep{chen2025large}. Graphs make relationships between regions explicit. For brain CT, PGCA connects tissue and lesion nodes and uses contrastive learning to align their features with individual words~\citep{shi-etal-2023-granularity}. CT-GRAPH pools features within segmentation masks and uses graph attention to combine them hierarchically, first across related structures and then at a global node~\citep{kalisch2025ct} (Fig.~\ref{fig:regional-findings}b).

Learned queries can select local evidence without segmentation masks. Liu et al.\ learn a query for each anatomical structure and supply the decoder with a summary of the structure and the patches most similar to its query~\citep{liu2025structure}. Lesions, however, are less predictable in location and extent than organs. DEAR uses separate cross-attention streams for the two (Fig.~\ref{fig:regional-findings}c). For an organ phrase, it selects the $K$ most similar visual tokens and expands the region by 3D morphological dilation. For a lesion phrase, it weights tokens by phrase similarity, applies a 3D Laplacian filter to the weighted features and adds the scaled response to the original tokens to emphasize boundaries~\citep[Eqs.~7--8]{zhou2026mitigating}. The phrases direct attention without indicating whether a particular lesion is present.

A model can learn to associate regions with text without showing the reader which region supports a given statement. SegReg-Rep pairs segmented regions with their descriptions during contrastive pretraining and transfers the visual encoder to a report generator~\citep{li2026segreg}. MedRegion-CT supplies regional features and measurements derived from predicted masks at generation time~\citep{kyung2026regionawaremultimodallargelanguage}. To make the association available for review, VividMed can localize phrases as it generates them~\citep{luo2025vividmed}, while RadCite links a region's mask, visual token and measurements through a common index. In Fig.~\ref{fig:regional-findings}d, a right lower lobe region with a ground-glass fraction of 68\% is associated with lung opacity, while a left lower lobe region with a dense fraction of 18\% is associated with consolidation~\citep[Figs.~3--4]{zheng2026grounding}. These fractions describe tissue composition, not diagnostic confidence. The generated report summarizes bilateral involvement, predominantly in the lower lobes, without retaining the individual links. Section~\ref{sec:grounding} discusses how to evaluate such associations.

Conversely, an organ heading in the report does not tell us whether the model examined a crop or the whole volume. Merlin encodes the entire CT, generates a section for each requested organ system and combines the sections into the findings~\citep{blankemeier2026merlin}. Jolia likewise answers separate organ prompts from a single projected representation of the scan~\citep{khlaut2026jolia}. TotalFM uses the same section prompts as Merlin but encodes organ crops and adds learned embeddings for organ identity. For the kidney section, it concatenates the left and right kidney representations before passing them to the Q-Former~\citep{yamamoto2026totalfm}.
Checking whether the report covers each organ can miss a more consequential disagreement. In one Reg2RG example, the generated text describes the liver but denies a space-occupying lesion, whereas the reference describes lesions in both lobes~\citep[Fig.~4, upper case]{chen2025large}. The two reports alone cannot locate the error in segmentation, feature extraction or writing. An intermediate assessment would let us ask a narrower question: did the model predict a lesion that the report subsequently denied?

\subsection{Finding-Guided Generation}
\label{sec:diagcond}

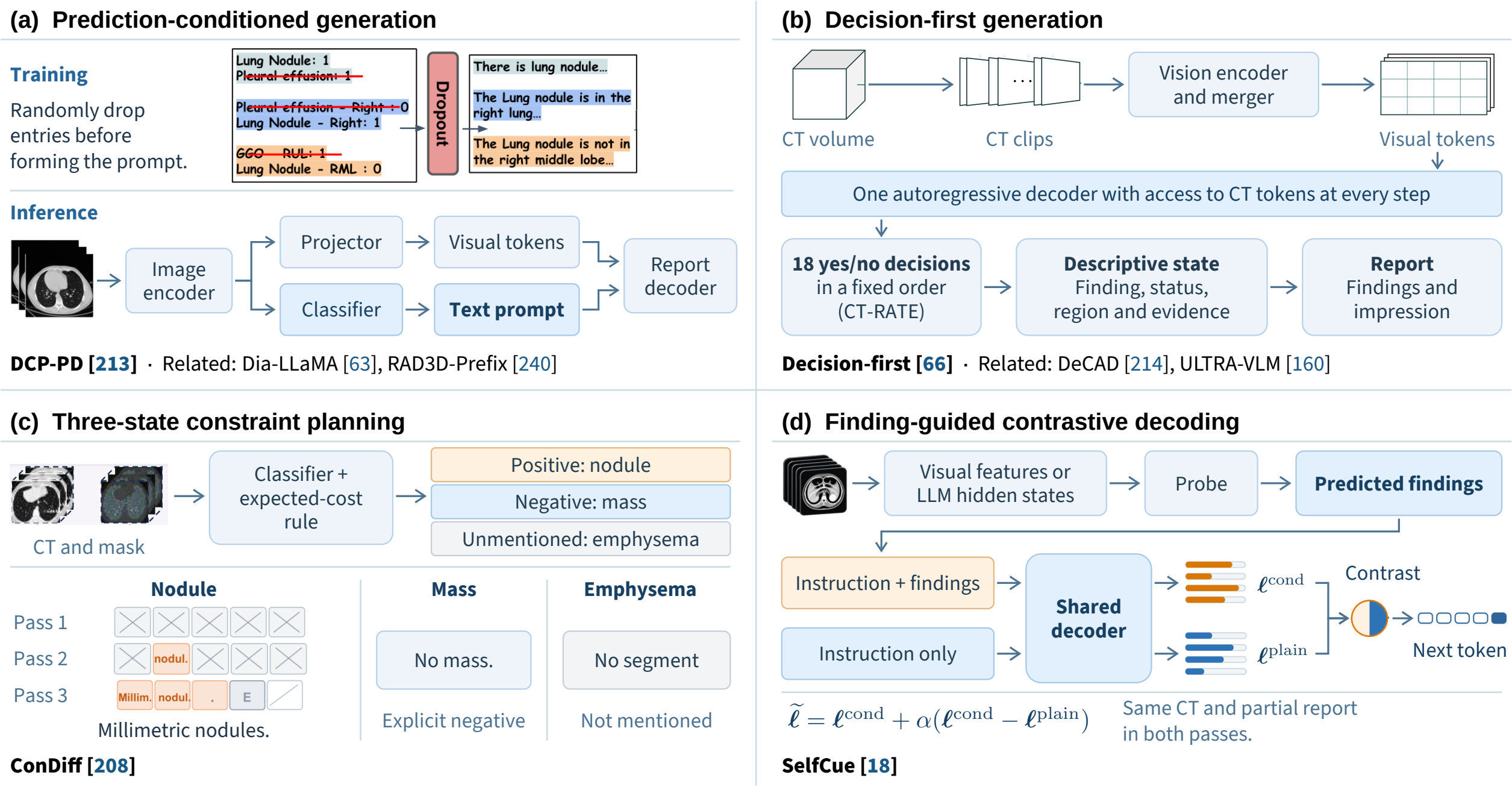
\begin{figure}[!htbp]
\centering
\begingroup
\setlength{\unitlength}{\dimexpr\linewidth/470\relax}
\newcommand{\panelcredit}[2]{\overviewfont\mdseries\fontsize{6.8}{7.5}\selectfont
  \textbf{#1~\citep{#2}}}
\newcommand{\relatedwork}{\enspace\raisebox{.4ex}{\rule{.8pt}{.8pt}}\enspace Related: }
\newcommand{\logitlabel}[2]{\color[HTML]{173F61}\resizebox{#1\unitlength}{!}{$#2$}}
\begin{picture}(470,244)
\put(0,0){\includegraphics[width=\linewidth]{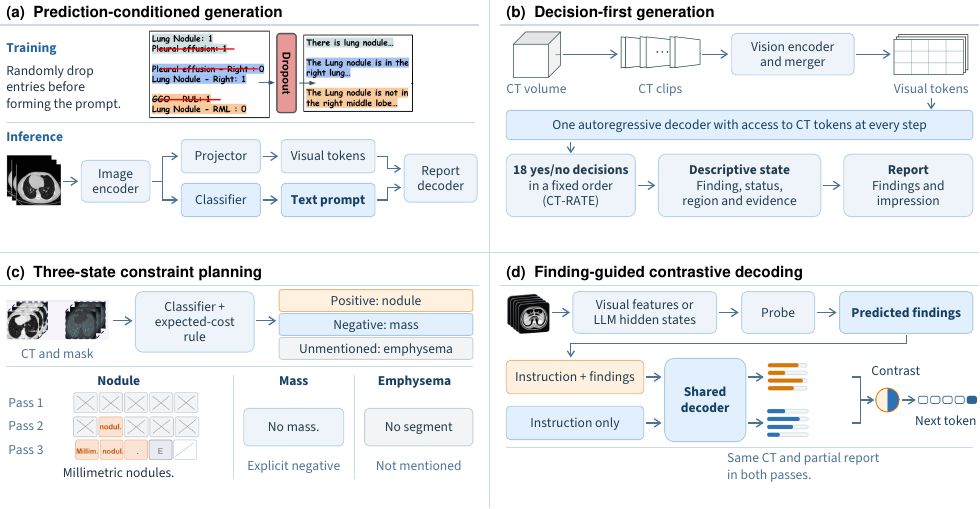}}
\put(3,129){\panelcredit{DCP-PD}{wang2026enhancing}\relatedwork Dia-LLaMA~\citep{chen2025dia}, RAD3D-Prefix~\citep{sharma2026revisiting}}
\put(243,129){\panelcredit{Decision-first}{lee2026closingperceptionreportgapchest}\relatedwork DeCAD~\citep{wang2026decomposedescribenarrowingdiagnosistoreport}, ULTRA-VLM~\citep{yu2026ultraunifiedliftedtransformer}}
\put(3,4){\panelcredit{ConDiff}{li2026positivenegativeunmentionedconstrained}}
\put(243,4){\panelcredit{SelfCue}{liang2026selfcue}}
\put(391,60){\logitlabel{15}{\boldsymbol{\ell}^{\mathrm{cond}}}}
\put(391,38){\logitlabel{16}{\boldsymbol{\ell}^{\mathrm{plain}}}}
\put(245,18){\logitlabel{94}{\widetilde{\boldsymbol{\ell}}=\boldsymbol{\ell}^{\mathrm{cond}}+\alpha(\boldsymbol{\ell}^{\mathrm{cond}}-\boldsymbol{\ell}^{\mathrm{plain}})}}
\end{picture}
\endgroup
\caption{Finding-guided CT report generation, adapted from the first study cited in each panel.}
\label{fig:finding-guidance}
\end{figure}

Finding-guided systems make an assessment of the current CT available to the generator before it writes the corresponding description (Fig.~\ref{fig:finding-guidance}). Comparing that assessment with the reference and the generated report can help distinguish a missed prediction from an omission during writing. What we can check depends on the detail of the prediction. A positive label for pulmonary nodules lets us check whether the report mentions nodules, but says nothing about their number, size or lobar distribution.

Whether the writer can recover those details depends in part on its access to the image. Dia-LLaMA compares visual features with learned disease prototypes and supplies diagnostic prompts alongside image embeddings~\citep{chen2025dia}. RAD3D-Prefix combines diagnostic scores and visual features in a learned prefix~\citep{sharma2026revisiting}. DCP-PD keeps the two inputs separate: at inference, a classifier supplies entries for a text prompt and a projector supplies visual tokens (Fig.~\ref{fig:finding-guidance}a). During training, the model randomly drops entries before formatting the prompt, exposing the writer to incomplete lists~\citep{wang2026enhancing}. In CLarGen, the language model instead receives predicted findings, retrieved reports and available demographic information~\citep{maye2026generating}. A similar case can suggest how to describe a nodule but cannot supply a diameter missing from the current patient's data.

The decoder itself can make the initial assessment. On CT-RATE, Decision-first uses one autoregressive decoder to answer 18 yes/no questions in a fixed order, describe the observations and supporting evidence, and write the findings and impression (Fig.~\ref{fig:finding-guidance}b). The decoder retains access to CT tokens throughout~\citep{lee2026closingperceptionreportgapchest}. Each answer, including a negative one, can be checked against the subsequent text. DeCAD pairs assessments with descriptions by anatomical region and retains the descriptions for report scoring~\citep{wang2026decomposedescribenarrowingdiagnosistoreport}. In its optional guided mode, ULTRA-VLM generates an abnormality list before the report and removes the list for evaluation~\citep{yu2026ultraunifiedliftedtransformer}. Scoring only the final text cannot distinguish a writer that contradicts a correct assessment from one that faithfully repeats an incorrect assessment.

Deciding whether an abnormality is present differs from deciding whether to mention it. CT-AGRG generates a sentence for each predicted abnormality~\citep{di2025ct}. ConDiff instead plans what to say about each observation within a region. A classifier estimates the probabilities of three reporting states, and a rule selects the state with the lowest expected cost~\citep{li2026positivenegativeunmentionedconstrained}. In Fig.~\ref{fig:finding-guidance}c, the plan calls for a positive statement about nodules and an explicit negative statement about a mass. Both receive text segments. Emphysema receives none, which leaves its presence unresolved. Masked diffusion fills the segments under their respective constraints. If one sentence describes several observations, the model can mark them as covered to avoid repetition.

In Appendix Table~A.5 of the CLarGen study, the detector missed 25.5\% of all reference-positive labels on the CT-RATE validation set. After retrieval and generation, the reports omitted 34.4\% of all reference-positive labels, and macro F1 fell from 51.90 to 49.70~\citep{maye2026generating}. The comparison spans retrieval, writing and label extraction from the generated text. FORA isolates omissions during writing by holding the predicted findings fixed. It supplies finding probabilities, locations of supporting evidence and automated measurements when available, alongside CT tokens and local views. The authors held the plans fixed for 500 CT validation examinations and compared reports before and after direct preference optimization~\citep[Sec.~2.4 and Supplementary Fig.~12]{er2026reliable}. Of the reference findings already in the plans, the supervised writer omitted 72.1\%, compared with 40.8\% after optimization. This denominator excludes findings missed during planning.

SelfCue intervenes at each token choice (Fig.~\ref{fig:finding-guidance}d). A probe predicts abnormalities from visual embeddings or language model hidden states. The same decoder processes the CT and partial report twice, once with the predicted abnormalities in the prompt and once without them. SelfCue boosts tokens whose logits increase with the added information and appends the selected token to both branches~\citep[Eq.~(1)]{liang2026selfcue}. In one CT-RATE case, both the reference and the predicted list include consolidation. Ordinary conditioning leaves it unmentioned, whereas contrastive decoding brings it into the report~\citep[Fig.~4]{liang2026selfcue}. The reference also describes a hiatal hernia absent from the predictions and all generated reports.

\subsection{Context-Augmented Generation}
\label{sec:rag-generation}

The reason for ordering a CT can change what deserves mention. If the referring clinician asks whether a patient has a pulmonary embolism, an explicit negative finding answers the question. The request itself does not establish whether an embolus is present. Di Piazza et al.\ encoded the clinical indication separately from the CT and examined how adding the indication, age and sex affected report generation with CT2Rep and CT-AGRG~\citep{di2025integrating}. Because the three inputs were added together, the comparison cannot isolate the contribution of the referral question. An indication reconstructed from the completed report may also reveal information unavailable when the radiologist first interpreted the scan.

\begin{figure}[!htbp]
\centering
\begingroup
\setlength{\unitlength}{\dimexpr\linewidth/470\relax}
\newcommand{\sourcecredit}[2]{\overviewfont\fontsize{6.8}{7.5}\selectfont\textbf{#1~\citep{#2}}}
\begin{picture}(470,254)
\put(0,0){\includegraphics[width=\linewidth]{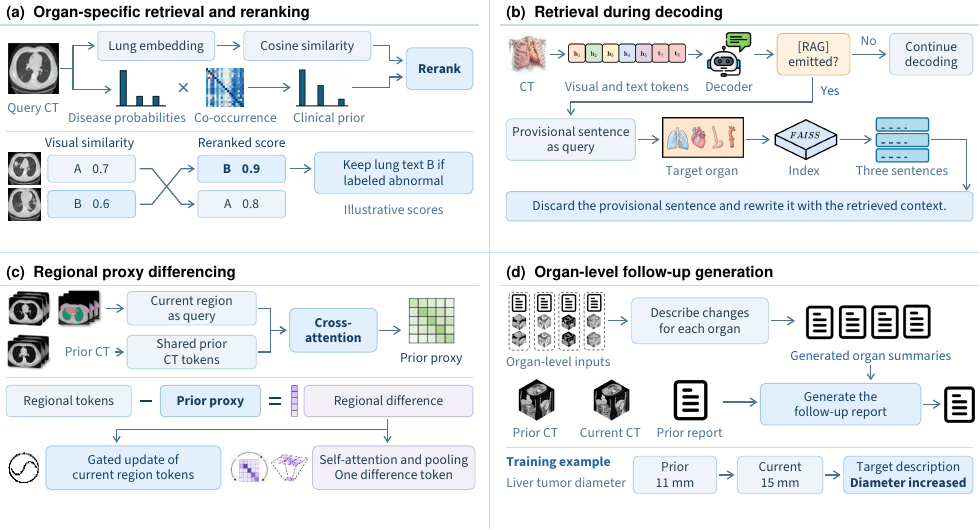}}
\put(3,139){\sourcecredit{CPR-RAG}{yang-etal-2026-cpr}}
\put(243,139){\sourcecredit{AdaRAG-CT}{liang2026beyond}}
\put(3,7){\sourcecredit{ALTER}{li2026alter}}
\put(243,7){\sourcecredit{Chen et al.}{CheYan_OrganAware_MICCAISAT2026}}
\end{picture}
\endgroup
\caption{Context-augmented and longitudinal CT report generation.}
\label{fig:context-history}
\end{figure}
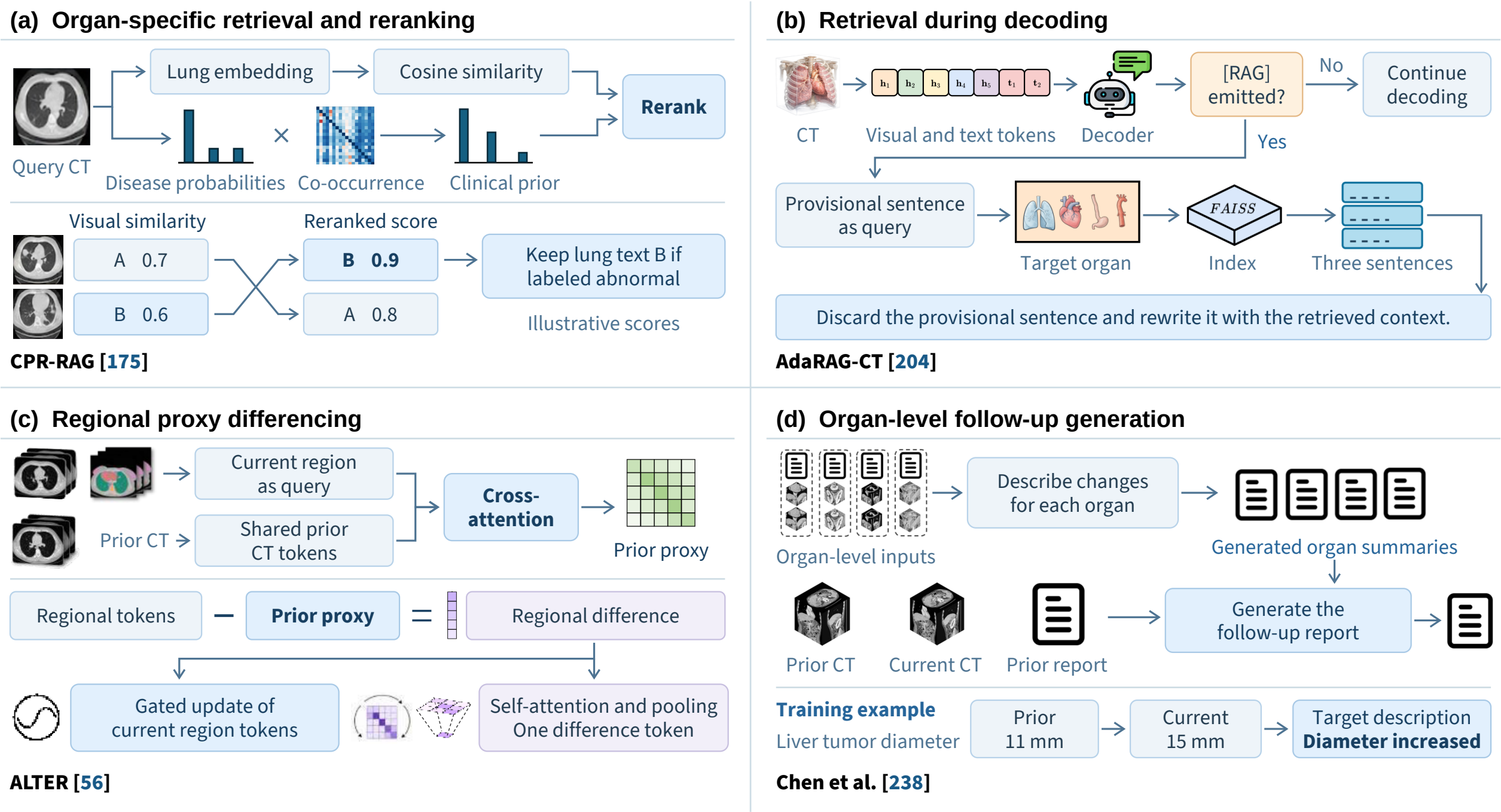

When the context comes from another patient, the retrieval query shapes which similarities the system looks for. MvKeTR combines retrieved report embeddings with features from multiple CT views~\citep{deng2025mvketr}. CLarGen uses predicted findings to retrieve reports with matching abnormality profiles~\citep{maye2026generating}. Two examinations may share a label for pleural effusion yet differ in laterality, extent and associated lung findings. A retrieved sentence may offer useful phrasing yet describe an effusion on the wrong side.
Organ-specific retrieval limits how much unrelated material reaches the writer. CPR-RAG (Fig.~\ref{fig:context-history}a) reranks visually similar cases using predicted disease probabilities, training-set co-occurrences and candidate labels. It discards the top candidate's organ text if that organ is labeled normal~\citep[Eqs.~5--7]{yang-etal-2026-cpr}. RAGOR-CT makes a separate choice for each organ among image retrieval, text retrieval and no retrieval~\citep{chen2026ragor}. In the text route, the model compares its description of the current organ with descriptions generated by the same model for training cases. It returns the reference paragraph paired with the selected description. An error in the initial description can thus lead the writer to an accurate account of a different abnormality.

The timing of retrieval determines how much text the model must reconsider. MonteRET uses region-matched reports to revise a draft generated from the current CT~\citep{lin2026monteret}. AdaRAG-CT can intervene during decoding. In the Text2Text variant (Fig.~\ref{fig:context-history}b), the decoder emits a retrieval token, generates a provisional sentence and uses it as a query. It then discards that sentence and writes it again with the retrieved context. The two-stage variant first narrows the search to 20 visually similar training cases~\citep{liang2026beyond}. In one chest CT example, the output without retrieval lists the femoral, popliteal and tibial arteries, well outside the field of view. The regenerated sentence instead describes calcification involving the aortic arch and coronary arteries, both mentioned in the reference~\citep[Fig.~3]{liang2026beyond}. The revision corrects the anatomical scope of the sentence. Verifying the extent of calcification still requires the scan.

Retrieved text can also serve as a list of claims to check. Heng et al.\ converted retrieved reports into checklists that distinguish positive, negative and conflicting statements for verification against the current CT~\citep{HenYue_Balancing_MICCAISAT2026}. Across four retrieval strategies on CT-RATE, adding the checklists to the prompt without further training reduced false positives but increased omissions and lowered macro-F1 under the 18-label evaluation. Counting only unsupported mentions would therefore favor a writer that also left out more reference findings.
Two CPR-RAG examples illustrate why the source of each claim matters~\citep[Fig.~5]{yang-etal-2026-cpr}. In both, a retrieved lung description mentions nodules. In one case the resulting report recovers nodules missed by the baseline. In the other, the reference explicitly denies a nodular lesion, yet the generated report describes small nodules as ``stable.'' A description from another patient cannot support the word ``stable.''

When the reference is another patient's CT, its usefulness can depend on the source dataset. DiffVP constructs visual prompts from differences between the current CT and a randomly sampled normal CT~\citep{tian2026diffvp}. On RadGenome-ChestCT, clinical F1 fell from 42.10 to 12.80 when all normal references came from CTRG instead of the target dataset, below the 15.90 baseline without feature differences. Differences between patients can reflect normal anatomical variation or acquisition conditions as well as disease. They cannot establish interval change.

\subsection{Longitudinal Report Generation}
\label{sec:longitudinal}

An earlier report may give the location and diameter of a pulmonary nodule. The earlier CT also lets the model inspect features that the radiologist did not describe. Either source may help the model recognize the nodule on the current scan, even if the generated report says nothing about its stability. Longitudinal reporting therefore raises two distinct questions: does access to the patient's history improve the description of current findings, and does the report accurately describe what changed?

Some systems require both an earlier CT and its report, while others can use the scan alone. CT2RepLong applies cross-attention in both directions between the earlier CT and its accompanying report. It combines the resulting representations in a longitudinal memory that the decoder uses when writing the current findings~\citep{hamamci2024ct2rep}. ALTER uses the immediately preceding CT even if its report is unavailable. If that volume is missing, ALTER disables the operations that depend on it rather than substituting an older scan~\citep{li2026alter}. An evaluation can therefore include many examinations for which the model saw only the current scan. Section~\ref{sec:reported-performance} examines how prior availability affects the interpretation of aggregate scores.

When both scans are available, the model still has to decide which regions to compare. In ALTER, each current region queries a shared encoding of the prior volume through cross-attention (Fig.~\ref{fig:context-history}c). The result is a weighted representation of earlier anatomy, which the authors call a regional proxy. ALTER subtracts the proxy from the current regional features. A gate controls how much of this difference enters the updated features. A separate path uses self-attention, pooling and projection to summarize the difference in a single token~\citep[Eqs.~(5)--(7)]{li2026alter}. This approach avoids explicit voxel-level registration, but a regional match does not establish lesion identity. If several metastases occupy one liver lobe, for example, the largest lesion at the second visit may differ from the one measured at the first. Even the absence of a visible counterpart is ambiguous if the earlier scan did not cover the site.

To address the second question, a model can learn to describe interval change explicitly. Chen et al.\ first generate organ-level descriptions from paired abdominal CT examinations. They then combine these descriptions with both full volumes and the prior report to write the follow-up report~\citep{CheYan_OrganAware_MICCAISAT2026}. Figure~\ref{fig:context-history}d illustrates how the authors construct a training target: the earlier and current reports give maximum liver tumor diameters of 11~mm and 15~mm, respectively, and the target states that the diameter increased~\citep[Fig.~1a]{CheYan_OrganAware_MICCAISAT2026}. During training, a separate regression objective uses the ratio of automatically segmented tumor volume to organ volume as a measure of tumor burden. This quantity describes the organ as a whole. It can increase as new lesions appear even if the measured lesion remains stable.

Two follow-up reports illustrate the distinction between detecting disease, describing the direction of change and quantifying it~\citep[Fig.~2]{CheYan_OrganAware_MICCAISAT2026}. In the first, both the baseline and the organ-aware model identify liver metastases. The baseline describes them as stable in size and number, whereas the organ-aware report agrees with the reference that they became smaller and fewer. A label for the presence of metastases would give both reports equal credit. In the second, the reference describes an increase in diameter from approximately 9.1~cm to 11~cm. The organ-aware report gives the direction of change and the current diameter but omits the earlier measurement. Even a correct judgment of growth can thus leave the reader unable to determine its magnitude from the report alone.

\subsection{Structured Report Generation}
\label{sec:structured-generation}

\begin{figure}[!ht]
\centering
\reportgrid{\includegraphics{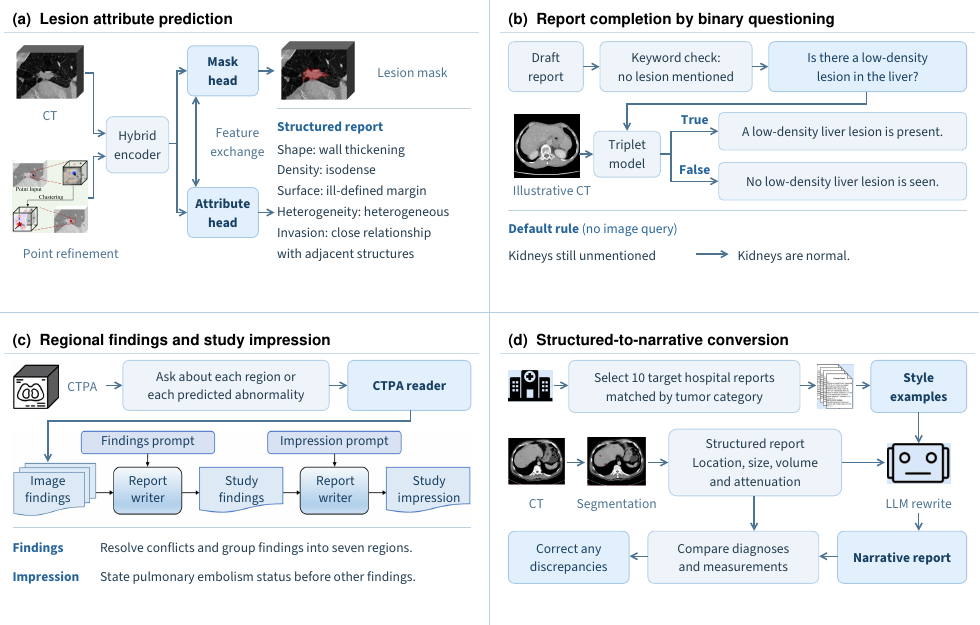}}
  {Gu et al.~\citep{gu2025interactive}}
  {Baharoon et al.~\citep{baharoon2025exploring}}
  {Zhong et al.~\citep{zhong2025vision}}
  {RadGPT~\citep{bassi2025radgpt}}
\caption{Structured CT report generation.}
\label{fig:structured-cases}
\end{figure}

The missing measurement in the follow-up example would be easy to spot in a record with separate fields for the earlier and current diameters. A lesion identifier and examination dates would also let a reader check which observations the model compared. Figure~\ref{fig:structured-cases} illustrates several ways to organize report content. A model can predict individual attributes, assemble sentences or sections, or turn a structured record into a narrative. These choices can be made independently.

A field with a fixed set of answers lends itself to classification. Loveymi et al.\ learn features specific to binary and multiple-choice questions about the liver and its lesions, using annotated liver contours and a lesion box~\citep{loveymi2021automatic}. Gu et al.\ use point prompts to identify a target lesion. Their segmentation and attribute prediction branches exchange features through cross-attention to produce a mask and five categorical attributes~\citep{gu2025interactive}. Zhao et al.\ instead pool visual features into a small set of tokens that supplement the image tokens when a multimodal model answers attribute questions~\citep{10.1007/978-3-032-38062-3_31}. With an explicitly marked target, an accurate answer shows that the system can characterize that lesion. It does not establish that the system could find every lesion in the volume.

Translating a field into prose requires knowing what its values mean. In the example from Gu et al.\ (Fig.~\ref{fig:structured-cases}a), the field named ``Invasion'' records a close relationship with adjacent structures~\citep[Fig.~1 and Table~1]{gu2025interactive}. Proximity alone does not establish invasion. A rule that converted this value into a positive statement of invasion would introduce an error even if the model selected the intended category. Chang et al.\ make the intermediate rules explicit for lung nodules: predicted characteristics and size inform the Lung-RADS category, and the system fills predefined slots with the nodule attributes and risk assessment~\citep{chang2022deep}.

CT-AGRG generates a sentence for each predicted abnormality, whereas CT-RetrievR retrieves sentences and uses a similarity threshold to determine pathology presence~\citep{di2025ct,buess2026ct}. If the system misses an abnormality, it may produce no sentence about it. An organ-based outline reserves space for a description even when the model detects no abnormality. In CT pulmonary angiography, Zhong et al.\ (Fig.~\ref{fig:structured-cases}c) consolidate image-level observations into seven anatomical categories, explicitly label normal regions and summarize the findings in an impression that addresses pulmonary embolism first~\citep{zhong2025vision}.

A statement of normality can reflect either an image assessment or a default rule. Baharoon et al.\ check the draft for missing findings. If the draft says nothing about liver lesions, they ask a model whether the CT shows a low-density liver lesion and map its answer to a positive or negative sentence. Figure~\ref{fig:structured-cases}b illustrates both possible answers; neither is a prediction for the CT shown. A separate rule labels unmentioned organs as normal without consulting the image again~\citep{baharoon2025exploring}. The authors' diagram illustrates the risk: the draft describes an enlarged spleen, yet the appended sentence states that its size is normal~\citep[Fig.~2]{baharoon2025exploring}. Checking coverage alone would miss this contradiction.

Holding the predicted findings fixed helps isolate the effect of wording. Nooralahzadeh et al.\ compare several ways of expressing the same binary detections, including a list of present and absent findings, edits to a common normal report and generation by a frozen language model~\citep{nooralahzadeh2026sparse}. ORGANIC-3D compares directly generated prose with reports assembled from answers to individual finding questions~\citep{liu2026organic3d}. Here the questions can change the predictions themselves, a distinction that matters when interpreting the scores in Sec.~\ref{sec:reported-performance}.

\pagebreak[3]
A narrative should preserve uncertainty about what a measurement represents. LLM-CAD records vascular measurements, candidate vessel assignments and confidence in those assignments separately, allowing the writer to retain a measurement while qualifying which vessel it belongs to~\citep{11711048}. RadGPT (Fig.~\ref{fig:structured-cases}d) derives tumor locations and measurements from segmentations and uses ten reports from the target institution, matched by tumor category, as style examples. It then extracts diagnoses and quantitative details from the structured and narrative versions to check for discrepancies~\citep{bassi2025radgpt}.
In RadGPT's example, the narrative gives the dimensions ($3.1\times2.7$~cm) and volume ($10.9$~cm$^3$) of a liver mass. The impression retains the dimensions and hepatic segments but omits the volume~\citep[Fig.~1]{bassi2025radgpt}. An impression can omit detail without contradicting the findings. Even perfect agreement between the two texts cannot reveal an error in the underlying segmentation.

\FloatBarrier
\subsection{Quantitative Comparison}
\label{sec:reported-performance}

Tables~\ref{tab:performance-ctrate}--\ref{tab:performance-specific} contain 199 result rows covering 125 of the 143 configurations in Table~\ref{tab:report-generators}, drawn from 124 papers. We generally select one configuration per paper and dataset, retaining paired results when they help assess a design choice, such as revising a draft. Table~\ref{tab:performance-other} collects additional datasets and protocols, and Table~\ref{tab:performance-specific} lists study-specific outcomes. Of the 851 scores, 836 come from the original papers. Fourteen come from BTB3D's reevaluation of the official CT2Rep and CT-CHAT checkpoints under a common CT-RATE protocol~\citep{hamamci2026better}. We mark the remaining score, RadAgent's approximate macro F1, as an estimate derived from the reported improvement~\citep[Fig.~2B]{roschewitz2026radagent}.

Across the selected evaluations, METEOR scores are available for 89 of the 124 papers, ROUGE-L for 78 and BLEU-4 for 72. The clinical F1 columns cover 60 papers and GREEN covers 23, with only 11 represented in both. We count each paper once per metric, even when it contributes several configurations. We use blue for extractor-based matching and green for GREEN (Sec.~\ref{sec:report-metrics}). Darker shades indicate larger values within a metric, not a ranking of methods. Tables~\ref{tab:performance-ctrate}--\ref{tab:performance-specific} report scores on a 0--100 scale to two decimal places unless otherwise indicated. A dash denotes an unlisted result.

\paragraph{Comparability across studies.}
A CT-RATE test case can represent a reconstruction or an entire examination. The original validation set contains 3,039 reconstructions from 1,564 studies of 1,304 patients. Removing 37 non-chest volumes leaves 3,002 reconstructions and all 1,564 studies~\citep{myronenko2026nvreasonct3dvisuallanguage}. Scoring each reconstruction separately gives more weight to studies with more reconstructions. SelfCue's COLIPRI evaluation instead retains one volume per study~\citep{liang2026selfcue}. Even within the Decision-first row of Table~\ref{tab:performance-ctrate}, clinical scores refer to the corrected 3,002 volumes and text scores to the original 3,039~\citep{lee2026closingperceptionreportgapchest}.

The test population and the target text also vary within benchmarks. On INSPECT (Table~\ref{tab:performance-inspect}), Argus uses 4,080 test cases, whereas RAD3D-Prefix uses a stratified split with 3,506 test scans~\citep{liu2025argus,sharma2026revisiting}. On CTRG-Chest (Table~\ref{tab:performance-ctrg-chest}), Astra evaluates 324 cases~\citep{wang2026astra} and ALTER evaluates 362~\citep{li2026alter}. On AMOS-MM (Table~\ref{tab:performance-amos-mm}), evaluations differ in the regions and report sections included~\citep{hosseini2025m3,baharoon2025exploring}. Taking the arithmetic mean of section scores gives each section equal weight, whereas concatenating the sections allows longer descriptions to contribute more words.
Changing the target can move clinical and lexical scores in opposite directions. On Merlin, Suprijadi et al.\ report clinical F1 of 49.00 for findings and 50.00 for the full report with Primus and Qwen3-VL-2B, while BLEU-4 falls from 13.50 to 12.10~\citep{suprijadi2026resolution}. Table~\ref{tab:performance-merlin} lists the findings result.

Clinical F1 also depends on the label set and averaging rule. RRG-DPO averages F1 across examples using 14 CheXbert labels, whereas NV-Reason-CT uses CT-RATE RadBERT weights and excludes its auxiliary finding list from report scoring~\citep{liu2025rrg,myronenko2026nvreasonct3dvisuallanguage}. An average over examinations gives each examination equal weight. A macro average over labels gives rare and common findings equal weight.
Changing the scorer alone can alter the result. Baid et al.\ scored the same predictions for 681 head CT studies twice. The HEADLINE composite fell from 65.36 to 17.94 when they applied baseline rescaling to BERTScore~\citep{BaiUjj_LowRank_MICCAISAT2026}. BERTScore F1 carries 70\% of the composite weight. Their official score of 24.61 comes from a separate 500-study validation cohort (Table~\ref{tab:performance-headline}). Tokenization also matters: on CTRG-Brain, PCRL reports BLEU-4 of 30.90 with Jieba and 45.30 with the LLaMA tokenizer, while F1 over 24 clinical keywords remains 70.60~\citep{zheng-etal-2024-see}. Table~\ref{tab:performance-ctrg-brain} uses the Jieba results for PCRL.

A shared model name is therefore a weak basis for comparing results across papers. For M3D-Cap captions, M3D-LaMed reports BLEU of 15.15 and METEOR of 14.38 for its MLP configuration~\citep[Table~3]{bai2024m3d}. Med-2E3 lists 37.30 and 36.74 for M3D-LaMed~\citep[Table~II]{shi2025med}. We retain the original values in Table~\ref{tab:performance-m3d-cap}. Whether the checkpoints, cases and scorers match is unclear, so the gap cannot be attributed to a particular modeling choice. We therefore turn to within-study comparisons.

\paragraph{Findings and attributes in generated reports.}
A model can name a finding correctly but place it in the wrong lobe. In the DCP-PD ablation, the classifier still sees the CT when the writer receives only the predicted findings. Giving the writer visual tokens as well raises CT-RATE macro F1 from 60.00 to 60.30. The lobar analysis reveals what the overall score obscures: F1 improves for every reported pairing of a finding (nodules, consolidation or ground-glass opacity) with a lung lobe~\citep{wang2026enhancing}.
SelfCue isolates a change in decoding. The authors compare ordinary conditioning and contrastive decoding using the same COLIPRI and Llama-3.1-8B checkpoint. Macro F1 at a threshold of 0.5 rises from 43.00 to 48.10, while GREEN remains 51.00. The distilled student requires no finding list at inference and scores 46.20 and 51.00, respectively~\citep{liang2026selfcue}.

Asking about individual findings changes the task further. ORGANIC-3D reports finding F1 of 56.80 for free text and 59.60 for reports assembled from binary answers on CT-RATE. On Merlin the corresponding scores are 37.70 and 48.20~\citep{liu2026organic3d}. The gap is 2.80 points on CT-RATE and 10.50 on Merlin. Neither difference tells us how much the questions improved recognition and how much the answer format made recognized findings easier to extract.

In evaluations of lesion attributes, the target lesion may already be marked. Gu et al.\ report mean accuracy of 75.90 over five attributes on the standard test set and 58.30 for two lesion types excluded from training, gallstones and liver cysts~\citep{gu2025interactive}. Neither score measures detection of unmarked lesions. Table~\ref{tab:performance-specific} lists the standard result alongside other study-specific outcomes, including RenalCLIP's median expert rating of 2.67 out of 5 for report accuracy~\citep{tao2026disease}. We retain the five-point scale because an ordinal rating is not a proportion of correct predictions.

\paragraph{Effects of retrieval and revision.}
Retrieval can improve average agreement while reducing it for specific findings. On CT-RATE, weighted clinical F1 rises from 45.50 for the 8B base model to 48.00 for two-stage AdaRAG-CT. F1 increases from 64.10 to 74.80 for pleural effusion but falls from 32.90 to 20.70 for lymphadenopathy~\citep{liang2026beyond}. The comparison evaluates the trained retrieval system as a whole. Attributing either change to the content of a retrieved sentence would require varying that sentence while holding the case and model fixed.

EXACT-CHAT permits a comparison before and after GPT-4.1 revises the draft using the model's disease predictions. On CT-RATE, RadBERT recall rises from 37.10 to 73.00, precision changes from 41.00 to 41.40 and F1 rises from 31.00 to 50.10. ROUGE-L falls from 32.80 to 32.00. On RAD-ChestCT, recall also increases, from 29.80 to 61.00, but precision falls from 46.90 to 40.60~\citep[Supplementary Tables~6 and~7]{bai2026exactexplainableanomalyawarevision}. On RAD-ChestCT, the reference consists of dataset labels rather than report text (Table~\ref{tab:performance-rad-chestct}). The revision makes more predicted findings explicit without a second reading of the CT. Recall measures how many reference findings the report covers but cannot show how many unsupported statements the revision adds.

\paragraph{Prior examinations and interval change.}
CT2RepLong evaluates 1,689 longitudinal pairs from 169 validation patients, so multiple pairs can share a patient or a scan~\citep{hamamci2024ct2rep}. On the same longitudinal subset, clinical F1 is 52.50 for a baseline trained on current scans alone, 52.40 with the prior report, 53.00 with the prior volume and 53.30 with simple fusion of both. Cross-attention between the two historical inputs yields 53.60. The 1.10-point gain measures agreement on current findings, leaving change detection untested.
In ALTER, only 260 of 1,564 RadGenome-ChestCT validation studies had an eligible prior, and none of the 362 CTRG-Chest test studies did. On RadGenome-ChestCT (Table~\ref{tab:performance-radgenome}), BLEU-4 rises from 25.20 for the baseline to 27.90 for ALTER overall and from 25.80 to 29.20 without priors. On the 260 studies with priors, BLEU-4 falls from 22.30 to 21.60 while ROUGE-L rises from 33.80 to 35.40~\citep{li2026alter}. None of these comparisons isolates the contribution of history. That requires testing the same model on the same cases with and without the prior.

Chen et al.\ score the organ and direction of tumor change extracted from follow-up reports. With both scans and the prior report available throughout, accuracy rises from 47.59 to 48.93 with organ-level supervision and to 50.71 after adding tumor-burden regression. ROUGE-L changes from 29.98 to 30.65 and then to 30.34~\citep{CheYan_OrganAware_MICCAISAT2026}. The last step improves agreement on organ and direction despite slightly lower text overlap. Even when the direction is correct, lesion identity and the two measurements require separate checks (Sec.~\ref{sec:longitudinal}).

CT-$\Delta$Bench evaluates reports devoted to interval change. After fine-tuning on all 2,638 training pairs, DeltaMed achieved a Change-F1 of 19.80 compared with 15.77 for MedGemma given both scans directly~\citep{tang2026ct}. DeltaMed still missed 83.01\% of reference events. In a separate zero-shot comparison, generating a report for each scan and then comparing the two texts improved Change-F1 over direct paired input for three of five models. Any finding omitted from both intermediate reports leaves the final writer without textual evidence of its evolution. The study evaluated 169 validation pairs and reported no separate test set.

\paragraph{Generalization to external cohorts.}
When the authors evaluated ReadCT on 1,515 external BIMCV-R studies without further tuning, BLEU-4 fell from 29.17 on CT-RATE to 0.07 on BIMCV-R, while BERTScore F1 fell from 89.51 to 81.26~\citep{monshi2026readct}. The authors describe shorter references and substantial vocabulary differences on BIMCV-R (Table~\ref{tab:performance-bimcv}). Neither score establishes whether the reports preserve the clinical observations. Scores from an LLM evaluator can also vary substantially across cohorts. MedRegion-CT reports GREEN of 45.55 internally on RadGenome-ChestCT and 15.72 in a zero-shot evaluation of 500 cases from Asan Medical Center (AMC)~\citep[Table~1]{kyung2026regionawaremultimodallargelanguage}. Acquisition protocols, disease prevalence and reporting conventions can all change together. A useful first step in explaining a drop in external performance is to identify which observations the model missed or added and check them against the scans.

\FloatBarrier
\begingroup
\scriptsize\overviewfont
\setlength{\tabcolsep}{2.2pt}
\renewcommand{\arraystretch}{1.18}
\begin{longtable}{@{\extracolsep{\fill}}L{.18}c*{9}{r}L{.235}@{}}
\caption[Reported results on CT-RATE.]{Reported results on CT-RATE.\enspace\anatomytag{Chest CT}}\label{tab:performance-ctrate}\\
\toprule
 &  & \multicolumn{4}{c}{\shortstack{\overviewlabel{Extractor-Based}\\\overviewlabel{Matching}}} & \multicolumn{1}{c}{\shortstack{\overviewlabel{LLM-as-}\\\overviewlabel{Judge}}} & \multicolumn{4}{c}{\overviewlabel{Text Similarity}} &  \\
\cmidrule(lr){3-6}\cmidrule(lr){7-7}\cmidrule(lr){8-11}
\overviewlabel{Method} & \overviewlabel{Year} & \overviewlabel{CE-P} & \overviewlabel{CE-R} & \overviewlabel{CE-F1} & \overviewlabel{CRG} & \overviewlabel{GREEN} & \overviewlabel{BLEU-1} & \overviewlabel{BLEU-4} & \overviewlabel{METEOR} & \overviewlabel{ROUGE-L} & \overviewlabel{Notes} \\
\midrule
\endfirsthead
\multicolumn{12}{l}{Reported results on CT-RATE (continued)\enspace\anatomytag{Chest CT}}\\
\toprule
 &  & \multicolumn{4}{c}{\shortstack{\overviewlabel{Extractor-Based}\\\overviewlabel{Matching}}} & \multicolumn{1}{c}{\shortstack{\overviewlabel{LLM-as-}\\\overviewlabel{Judge}}} & \multicolumn{4}{c}{\overviewlabel{Text Similarity}} &  \\
\cmidrule(lr){3-6}\cmidrule(lr){7-7}\cmidrule(lr){8-11}
\overviewlabel{Method} & \overviewlabel{Year} & \overviewlabel{CE-P} & \overviewlabel{CE-R} & \overviewlabel{CE-F1} & \overviewlabel{CRG} & \overviewlabel{GREEN} & \overviewlabel{BLEU-1} & \overviewlabel{BLEU-4} & \overviewlabel{METEOR} & \overviewlabel{ROUGE-L} & \overviewlabel{Notes} \\
\midrule
\endhead
\midrule\endfoot
\bottomrule
\multicolumn{12}{@{}p{\linewidth}@{}}{CE-P, CE-R and CE-F1 denote clinical precision, recall and F1 score, respectively.}\\
\endlastfoot
{T3D} \citep{liu2025t3d} & 2023 & \scorebadge{BBD6EB}{35.50} & \scorebadge{D1E3F2}{20.70} & \scorebadge{C7DDEF}{27.40} & --- & \scorebadge{99D1B2}{49.20} & 50.10 & 26.20 & --- & 37.80 & --- \\
{3D-CT-GPT} \citep{chen20243d} & 2024 & --- & --- & --- & --- & --- & --- & --- & 14.03 & 14.54 & T2 transfer \\
{CT2Rep} \citep{hamamci2024ct2rep,hamamci2026better} & 2024 & \scorebadge{AFCEE7}{43.50} & \scorebadge{DCEAF6}{12.80} & \scorebadge{D8E7F4}{16.00} & \scorebadge{BAD5EB}{35.90} & --- & 37.20 & 21.30 & 19.70 & --- & Reevaluated by BTB3D \\
{CT-AGRG} \citep{di2025ct} & 2024 & \scorebadge{ACCCE6}{45.74} & \scorebadge{93BDDE}{62.59} & \scorebadge{A6C8E4}{50.11} & --- & --- & --- & 17.20 & 19.60 & 28.00 & CT-Net \\
{CT-CHAT} \citep{hamamci2026generalist,hamamci2026better} & 2024 & \scorebadge{ADCDE7}{45.00} & \scorebadge{D8E8F4}{15.80} & \scorebadge{D4E5F3}{18.40} & \scorebadge{B9D4EB}{36.80} & --- & 37.30 & 19.80 & 21.50 & --- & Reevaluated by BTB3D \\
{E3D-GPT} \citep{lai2024e3d} & 2024 & --- & --- & --- & --- & --- & 41.15 & --- & 41.79 & --- & ROUGE reported as ROUGE-1 \\
{Med-2E3} \citep{shi2025med} & 2024 & --- & --- & --- & --- & --- & --- & --- & 25.73 & --- & BLEU and ROUGE variants unspecified \\
{MS-VLM} \citep{lee2026read} & 2024 & \scorebadge{CFE2F1}{22.20} & \scorebadge{BFD8EC}{32.90} & \scorebadge{C9DEF0}{26.10} & --- & --- & --- & 23.20 & 39.60 & 43.80 & Findings only \\
\end{longtable}
\endgroup

\begingroup
\scriptsize\overviewfont
\setlength{\tabcolsep}{2.2pt}
\renewcommand{\arraystretch}{1.18}
\begin{table}[!htbp]
\centering
\caption[Reported results on Merlin.]{Reported results on Merlin.\enspace\anatomytag{Abdominopelvic CT}}\label{tab:performance-merlin}
\scriptsize\overviewfont
\begin{tabularx}{\linewidth}{@{}L{.18}c*{8}{r}Y@{}}
\toprule
 & & \multicolumn{2}{c}{\makecell{Extractor-Based\\Matching}} & \multicolumn{1}{c}{\makecell{LLM-as-\\Judge}} & \multicolumn{5}{c}{Text Similarity} & \\
\cmidrule(lr){3-4}\cmidrule(lr){5-5}\cmidrule(lr){6-10}
Method & Year & CE-F1 & \makecell{RadGraph\\F1} & GREEN & BLEU & METEOR & ROUGE-2 & ROUGE-L & BERTScore & Notes \\
\midrule
Merlin \citep{blankemeier2026merlin} & 2024 & --- & \scorebadge{C4DBEE}{29.30} & --- & 10.20 & --- & 26.20 & --- & 58.80 & Full Findings; internal cohort \\
Astra \citep{wang2026astra} & 2026 & \scorebadge{A6C9E4}{49.73} & --- & --- & 17.59 & 20.65 & --- & 39.28 & --- & Micro F1; RadBERT; 1,000 cases; LLM-rewritten references; BLEU-4 \\
DeCAD \citep{wang2026decomposedescribenarrowingdiagnosistoreport} & 2026 & \scorebadge{B5D2E9}{39.40} & --- & --- & --- & --- & --- & --- & --- & Macro F1; ModernBERT; regional alignment \\
HoloCT \citep{xie20263d} & 2026 & --- & --- & \scorebadge{B7DFC9}{31.78} & --- & 33.88 & --- & 27.65 & --- & 8B; structured reports \\
Jolia \citep{khlaut2026jolia} & 2026 & --- & \scorebadge{C1D9ED}{31.70} & \scorebadge{B6DFC8}{32.40} & 11.90 & --- & --- & 32.30 & 56.70 & Findings; RadEval \\
nnFoundation \citep{harsy2026nnfoundation} & 2026 & --- & --- & --- & 17.20 & --- & --- & --- & --- & Corpus BLEU; report target unspecified \\
\bottomrule\end{tabularx}
\par\smallskip\raggedright Unless marked BLEU-4, the source does not specify the BLEU order.
\end{table}
\endgroup

\begingroup
\scriptsize\overviewfont
\setlength{\tabcolsep}{2.2pt}
\renewcommand{\arraystretch}{1.18}
\begin{table}[!htbp]
\centering
\caption[CT caption generation on M3D-Cap.]{CT caption generation on M3D-Cap.\enspace\anatomytag{Multi-region CT}}\label{tab:performance-m3d-cap}
\scriptsize\overviewfont
\begin{tabularx}{\linewidth}{@{}L{.18}c*{5}{r}Y@{}}
\toprule
 &  & \multicolumn{1}{c}{\makecell{Extractor-Based\\Matching}} & \multicolumn{4}{c}{Text Similarity} &  \\
\cmidrule(lr){3-3}\cmidrule(lr){4-7}
Method & Year & RaTEScore & BLEU & METEOR & ROUGE & \makecell{BERT\\Score} & Notes \\
\midrule
M3D-LaMed \citep{bai2024m3d} & 2024 & --- & 15.15 & 14.38 & 19.55 & 88.46 & MLP projector \\
Med-2E3 \citep{shi2025med} & 2024 & --- & 55.03 & 54.55 & 57.85 & 91.50 & 10,000 training pairs for captioning \\
Med3DVLM \citep{xin2025med3dvlm} & 2025 & --- & 36.88 & 36.42 & 40.25 & 88.11 & --- \\
Recurrent features \citep{tian2025recurrent} & 2025 & --- & 17.03 & 14.63 & 19.21 & 88.67 & BLEU-1; ROUGE-1 \\
S-LMR \citep{tian2025feature} & 2025 & \scorebadge{BAD5EB}{36.00} & 17.40 & 14.80 & 19.30 & 88.80 & BLEU-1; ROUGE-1 \\
VELVET-Med \citep{zhang2025velvet} & 2025 & --- & 23.54 & --- & 13.28 & 85.16 & Filtered training set \\
2D slice selection \citep{lian2026data} & 2026 & --- & 50.26 & 50.13 & 53.37 & 89.98 & --- \\
2D MLLM adaptation \citep{yu2026adapting} & 2026 & --- & 14.23 & 13.40 & 19.03 & 84.03 & BLEU-1; ROUGE-1 \\
SliceWorld \citep{tian2026sliceworld} & 2026 & \scorebadge{B9D4EA}{37.10} & 18.50 & 15.60 & 20.80 & 89.60 & Qwen3-4B; BLEU-1; ROUGE-1 \\
\bottomrule\end{tabularx}
\par\smallskip\raggedright Notes identify BLEU and ROUGE variants when specified by the authors.
\end{table}
\endgroup

\begingroup
\scriptsize\overviewfont
\setlength{\tabcolsep}{2.2pt}
\renewcommand{\arraystretch}{1.18}
\begin{table}[!htbp]
\centering
\caption[Reported results on RadGenome-ChestCT.]{Reported results on RadGenome-ChestCT.\enspace\anatomytag{Chest CT}}\label{tab:performance-radgenome}
\scriptsize\overviewfont
\begin{tabularx}{\linewidth}{@{}L{.18}c*{9}{r}Y@{}}
\toprule
 &  & \multicolumn{4}{c}{\makecell{Extractor-Based\\Matching}} & \multicolumn{1}{c}{\makecell{LLM-as-\\Judge}} & \multicolumn{4}{c}{Text Similarity} &  \\
\cmidrule(lr){3-6}\cmidrule(lr){7-7}\cmidrule(lr){8-11}
Method & Year & CE-P & CE-R & CE-F1 & \makecell{RadGraph\\F1} & GREEN & BLEU-1 & BLEU-4 & METEOR & ROUGE-L & Notes \\
\midrule
Reg2RG \citep{chen2025large} & 2024 & \scorebadge{B1CFE8}{42.30} & \scorebadge{D5E5F3}{18.10} & \scorebadge{CADFF0}{25.30} & --- & --- & 47.25 & 24.87 & 44.07 & 36.65 & Findings only \\
CT-GRAPH \citep{kalisch2025ct} & 2025 & \scorebadge{B5D2E9}{39.60} & \scorebadge{CBDFF0}{24.80} & \scorebadge{C4DBEE}{29.60} & --- & --- & 48.50 & 24.67 & 42.05 & 31.26 & Findings; 1,505 cases; macro F1 \\
MedRegion-CT \citep{kyung2026regionawaremultimodallargelanguage} & 2025 & --- & --- & --- & --- & \scorebadge{9FD4B7}{45.55} & --- & --- & 52.05 & --- & Structured reports; 1,551 cases \\
ALTER \citep{li2026alter} & 2026 & \scorebadge{A6C9E4}{49.60} & \scorebadge{DCEAF6}{12.80} & \scorebadge{D1E3F2}{20.40} & \scorebadge{CADFF0}{25.50} & \scorebadge{AFDCC3}{36.30} & --- & 27.90 & 44.30 & 41.60 & Priors available for 260/1,564 studies \\
ConDiff \citep{li2026positivenegativeunmentionedconstrained} & 2026 & --- & --- & \scorebadge{98C0E0}{59.70} & \scorebadge{CADFF0}{25.60} & \scorebadge{98D1B2}{49.60} & 51.10 & 29.60 & 52.40 & 41.50 & Weighted F1 \\
CPR-RAG \citep{yang-etal-2026-cpr} & 2026 & \scorebadge{CBDFF0}{24.71} & \scorebadge{ACCCE6}{45.80} & \scorebadge{C0D9ED}{32.10} & --- & --- & 43.30 & 10.00 & 42.90 & 24.40 & RadFM; micro F1; predicted labels \\
\bottomrule\end{tabularx}
\par\smallskip\raggedright CE-P, CE-R and CE-F1 denote clinical precision, recall and F1 score, respectively.
\end{table}
\endgroup

\begingroup
\scriptsize\overviewfont
\setlength{\tabcolsep}{2.2pt}
\renewcommand{\arraystretch}{1.18}
\begin{table}[!htbp]
\centering
\caption[Reported results on CTRG-Chest.]{Reported results on CTRG-Chest.\enspace\anatomytag{Chest CT}}\label{tab:performance-ctrg-chest}
\scriptsize\overviewfont
\begin{tabularx}{\linewidth}{@{}L{.18}c*{9}{r}Y@{}}
\toprule
 &  & \multicolumn{4}{c}{\makecell{Extractor-Based\\Matching}} & \multicolumn{1}{c}{\makecell{LLM-as-\\Judge}} & \multicolumn{4}{c}{Text Similarity} &  \\
\cmidrule(lr){3-6}\cmidrule(lr){7-7}\cmidrule(lr){8-11}
Method & Year & CE-P & CE-R & CE-F1 & \makecell{RadGraph\\F1} & GREEN & BLEU-1 & BLEU-4 & METEOR & ROUGE-L & Notes \\
\midrule
SL-DG \citep{tang2024work} & 2023 & --- & --- & --- & --- & --- & --- & 23.70 & 21.90 & 43.80 & 20 slices per patient \\
Dia-LLaMA \citep{chen2025dia} & 2024 & \scorebadge{B1D0E8}{42.10} & \scorebadge{B6D3EA}{38.70} & \scorebadge{B9D4EA}{37.20} & --- & --- & 51.16 & 29.64 & 26.28 & 42.15 & CheXbert (14 labels) \\
MG-3D \citep{ni2026mg} & 2024 & --- & --- & --- & --- & --- & 62.07 & 37.17 & --- & --- & Swin-B \\
MvKeTR \citep{deng2025mvketr} & 2024 & --- & --- & --- & --- & --- & 58.36 & 37.86 & 28.36 & 54.25 & CT-ViT \\
Reg2RG \citep{chen2025large} & 2024 & --- & --- & --- & --- & --- & 49.63 & 32.04 & 49.71 & 47.76 & --- \\
CT-ClearView \citep{su2025clearview} & 2025 & --- & --- & --- & --- & --- & 56.86 & 34.46 & 26.50 & 48.92 & --- \\
\bottomrule\end{tabularx}
\par\smallskip\raggedright Training and test splits vary across studies.
\end{table}
\endgroup

\begingroup
\scriptsize\overviewfont
\setlength{\tabcolsep}{2.2pt}
\renewcommand{\arraystretch}{1.18}
\begin{table}[!htbp]
\centering
\caption[Reported results on BIMCV-R.]{Reported results on BIMCV-R.\enspace\anatomytag{Chest CT}}\label{tab:performance-bimcv}
\scriptsize\overviewfont
\begin{tabularx}{\linewidth}{@{}L{.18}c*{8}{r}Y@{}}
\toprule
 &  & \multicolumn{2}{c}{\makecell{Extractor-Based\\Matching}} & \multicolumn{1}{c}{\makecell{LLM-as-\\Judge}} & \multicolumn{5}{c}{Text Similarity} &  \\
\cmidrule(lr){3-4}\cmidrule(lr){5-5}\cmidrule(lr){6-10}
Method & Year & CE-F1 & RaTEScore & GREEN & BLEU-1 & BLEU-4 & METEOR & ROUGE-L & BERT-F1 & Notes \\
\midrule
E3D-GPT \citep{lai2024e3d} & 2024 & --- & --- & --- & 18.19 & --- & 13.62 & --- & 81.78 & 752 cases; ROUGE-1:~23.93 \\
Argus \citep{liu2025argus} & 2025 & --- & \scorebadge{AECDE7}{44.58} & \scorebadge{95CFB0}{51.27} & --- & --- & --- & --- & --- & 8B; 1,064 cases; RadGraphXL:~24.19 \\
SCALE-VLP \citep{mahdizadeh2025scale} & 2025 & --- & --- & --- & --- & --- & 14.16 & --- & 82.20 & Zero-shot; BLEU:~24.06; ROUGE:~22.31 \\
Astra \citep{wang2026astra} & 2026 & \scorebadge{BCD6EB}{34.86} & \scorebadge{C9DEF0}{26.24} & --- & 40.20 & 22.06 & 19.68 & 39.88 & --- & Micro CE-F1; 1,505 cases; rewritten references \\
DEAR \citep{zhou2026mitigating} & 2026 & --- & --- & \scorebadge{AFDBC3}{36.60} & 44.70 & 31.20 & 49.00 & 51.90 & --- & 10\% test split; Entity F1:~25.60 \\
ReadCT \citep{monshi2026readct} & 2026 & --- & --- & --- & 13.50 & 0.07 & 11.38 & 10.43 & 81.26 & External; 1,515 cases; no tuning \\
\bottomrule\end{tabularx}
\par\smallskip\raggedright BERT-F1 denotes BERTScore F1. Evaluation cohorts and reference preprocessing vary.
\end{table}
\endgroup

\begingroup
\scriptsize\overviewfont
\setlength{\tabcolsep}{2.2pt}
\renewcommand{\arraystretch}{1.18}
\begin{table}[!htbp]
\centering
\caption[Reported results on AMOS-MM.]{Reported results on AMOS-MM.\enspace\anatomytag{Chest, abdomen and pelvis}}\label{tab:performance-amos-mm}
\scriptsize\overviewfont
\begin{tabularx}{\linewidth}{@{}L{.18}c*{8}{r}Y@{}}
\toprule
 &  & \multicolumn{1}{c}{\makecell{Extractor-Based\\Matching}} & \multicolumn{1}{c}{\makecell{LLM-as-\\Judge}} & \multicolumn{6}{c}{Text Similarity} &  \\
\cmidrule(lr){3-3}\cmidrule(lr){4-4}\cmidrule(lr){5-10}
Method & Year & RaTEScore & GREEN & BLEU-1 & BLEU-4 & METEOR & ROUGE-1 & ROUGE-L & BERTScore & Notes \\
\midrule
ViT3D alignment \citep{li2024vit3d} & 2024 & --- & \scorebadge{BAE1CC}{30.00} & --- & --- & --- & --- & --- & --- & Regional mean \\
Hulu-Med \citep{jiang2025hulumedtransparentgeneralistmodel} & 2025 & \scorebadge{8BB8DC}{68.10} & --- & --- & --- & 34.30 & --- & 41.20 & --- & 14B; BLEU:~42.30 \\
M3 \citep{hosseini2025m3} & 2025 & --- & \scorebadge{A7D8BD}{40.90} & --- & --- & --- & --- & --- & --- & Augmented training data; regional mean \\
$\mu^2$LLM \citep{10.1007/978-3-032-04971-1_1} & 2025 & --- & \scorebadge{A9D8BE}{40.00} & --- & --- & --- & 45.90 & --- & 88.10 & 1B; SFT + DPO \\
Radiologist Copilot \citep{yu2025radiologist} & 2025 & --- & \scorebadge{A2D5BA}{43.79} & 40.25 & --- & 45.60 & --- & 32.22 & 70.24 & Liver only; 367 cases; RadGraph F1:~25.85 \\
Report augmentation \citep{baharoon2025exploring} & 2025 & \scorebadge{97BFDF}{60.10} & \scorebadge{9DD3B5}{47.00} & --- & --- & 38.40 & --- & --- & --- & Regional mean; BLEU:~20.70; ROUGE:~39.00 \\
\bottomrule\end{tabularx}
\par\smallskip\raggedright Evaluation targets include regional descriptions, individual organs and full reports. Retention refers to visual tokens.
\end{table}
\endgroup

\begingroup
\scriptsize\overviewfont
\setlength{\tabcolsep}{2.2pt}
\renewcommand{\arraystretch}{1.18}
\begin{table}[!htbp]
\centering
\caption[Reported results on RAD-ChestCT.]{Reported results on RAD-ChestCT.\enspace\anatomytag{Chest CT}}\label{tab:performance-rad-chestct}
\scriptsize\overviewfont
\begin{tabularx}{\linewidth}{@{}L{.18}c*{3}{r}Y@{}}
\toprule
Method & Year & CE-P & CE-R & CE-F1 & Notes \\
\midrule
CT-CHAT \citep{hamamci2026generalist} & 2024 & \scorebadge{B7D3EA}{38.20} & \scorebadge{D6E6F4}{17.10} & \scorebadge{D4E5F3}{18.20} & Original evaluation \\
BTB3D \citep{hamamci2026better} & 2025 & \scorebadge{C7DDEF}{27.20} & \scorebadge{BFD8EC}{32.90} & \scorebadge{C8DEEF}{26.60} & BTB3D-16; RadBERT \\
CT-DiagVLM \citep{shi2026disease} & 2026 & \scorebadge{B1CFE8}{42.70} & \scorebadge{B7D3EA}{38.50} & \scorebadge{B8D4EA}{37.30} & BERT-base decoder \\
DCP-PD \citep{wang2026enhancing} & 2026 & \scorebadge{ADCDE7}{44.80} & \scorebadge{8AB7DB}{69.40} & \scorebadge{A5C8E4}{50.30} & DCP2 \\
EXACT-CHAT \citep{bai2026exactexplainableanomalyawarevision} & 2026 & \scorebadge{AACBE6}{46.90} & \scorebadge{C3DBEE}{29.80} & \scorebadge{C5DCEE}{28.90} & Initial draft \\
EXACT-CHAT \citep{bai2026exactexplainableanomalyawarevision} & 2026 & \scorebadge{B4D1E9}{40.60} & \scorebadge{96BEDF}{61.00} & \scorebadge{AFCEE7}{44.10} & GPT-4.1 revision \\
MedScribe \citep{orlando2026medscribe} & 2026 & \scorebadge{B6D2E9}{39.00} & \scorebadge{C0D9ED}{32.00} & \scorebadge{C2DAED}{31.00} & Macro average; 360 cases \\
NV-Reason-CT \citep{myronenko2026nvreasonct3dvisuallanguage} & 2026 & \scorebadge{A4C7E4}{51.01} & \scorebadge{A7C9E5}{49.43} & \scorebadge{A8CAE5}{48.54} & Report-derived; macro average \\
RAGOR-CT \citep{chen2026ragor} & 2026 & \scorebadge{A7C9E5}{49.38} & \scorebadge{A7C9E5}{49.00} & \scorebadge{B1D0E8}{42.18} & --- \\
\bottomrule\end{tabularx}
\par\smallskip\raggedright RAD-ChestCT provides binary abnormality labels rather than reference reports. Label mappings, evaluation cohorts and averaging procedures vary across studies.
\end{table}
\endgroup

\begingroup
\scriptsize\overviewfont
\setlength{\tabcolsep}{2.2pt}
\renewcommand{\arraystretch}{1.18}
\begin{table}[!htbp]
\centering
\caption[Reported results on CTRG-Brain.]{Reported results on CTRG-Brain.\enspace\anatomytag{Brain CT}}\label{tab:performance-ctrg-brain}
\scriptsize\overviewfont
\begin{tabularx}{\linewidth}{@{}L{.18}c*{6}{r}Y@{}}
\toprule
Method & Year & CE-F1 & BLEU-1 & BLEU-4 & METEOR & ROUGE-L & CIDEr & Notes \\
\midrule
SL-DG \citep{tang2024work} & 2023 & --- & --- & 33.70 & 27.20 & 50.40 & --- & 20 slices per patient; CIDEr-D:~54.30 \\
PCRL \citep{zheng-etal-2024-see} & 2024 & \scorebadge{88B6DA}{70.60} & 51.50 & 30.90 & 31.40 & 49.00 & 80.00 & Jieba tokenizer; 24 slices \\
CT-ClearView \citep{su2025clearview} & 2025 & --- & 63.27 & 38.06 & 29.96 & 54.14 & 106.15 & 24 slices; 80/20 patient split \\
MEPNet \citep{zhang2025mepnet} & 2025 & --- & --- & 34.40 & 34.60 & 50.40 & 86.60 & 24 slices \\
HEMP \citep{xu-etal-2026-hemp} & 2026 & \scorebadge{86B4DA}{71.90} & 65.10 & 47.80 & 35.60 & 61.10 & 97.90 & 24 slices \\
TACMRN \citep{he2026tacmrn} & 2026 & --- & 59.70 & 39.10 & 29.10 & 54.00 & --- & --- \\
\bottomrule\end{tabularx}
\par\smallskip\raggedright CE-F1 is based on 24 clinical keywords. CIDEr and CIDEr-D are shown as reported. Data splits and tokenization vary across studies.
\end{table}
\endgroup

\begingroup
\scriptsize\overviewfont
\setlength{\tabcolsep}{2.2pt}
\renewcommand{\arraystretch}{1.18}
\begin{table}[!htbp]
\centering
\caption[Reported results on INSPECT.]{Reported results on INSPECT.\enspace\anatomytag{Chest CT (CTPA)}}\label{tab:performance-inspect}
\scriptsize\overviewfont
\begin{tabularx}{\linewidth}{@{}L{.18}c*{8}{r}Y@{}}
\toprule
Method & Year & CE-F1 & RaTEScore & GREEN & BLEU-1 & BLEU-4 & METEOR & ROUGE-L & BERT-F1 & Notes \\
\midrule
Abn-BLIP \citep{zhong2026abn} & 2025 & \scorebadge{B5D2E9}{39.80} & --- & --- & 65.20 & 53.20 & 70.40 & 58.80 & 93.70 & Structured CTPA; pooled training; ROUGE-1:~63.00 \\
Argus \citep{liu2025argus} & 2025 & --- & \scorebadge{ACCCE6}{45.92} & \scorebadge{A3D6BA}{43.47} & --- & --- & --- & --- & --- & 8B; 4,080 cases; RadGraphXL:~30.72 \\
CTPA-Agent \citep{zhong2025vision} & 2025 & --- & --- & --- & --- & --- & --- & --- & 82.90 & Abn-Pred; CT-CHAT reader \\
Astra \citep{wang2026astra} & 2026 & \scorebadge{A8CAE5}{48.25} & \scorebadge{BFD8EC}{33.05} & --- & 46.22 & 31.40 & 26.85 & 53.94 & --- & Impression; micro CE-F1; 1,000 cases \\
HoloCT \citep{xie20263d} & 2026 & --- & \scorebadge{A7C9E5}{49.42} & \scorebadge{C9E7D7}{21.63} & --- & 29.08 & 31.51 & 27.89 & --- & 8B; narrative \\
RAD3D-Prefix \citep{sharma2026revisiting} & 2026 & --- & --- & \scorebadge{C5E6D4}{24.00} & --- & 3.44 & 21.22 & --- & 86.70 & Custom split; 3,506 test cases \\
\bottomrule\end{tabularx}
\par\smallskip\raggedright BERT-F1 denotes BERTScore F1. Report formats, reference preprocessing and test cohorts vary across studies.
\end{table}
\endgroup

\begingroup
\scriptsize\overviewfont
\setlength{\tabcolsep}{2.2pt}
\renewcommand{\arraystretch}{1.18}
\begin{table}[!htbp]
\centering
\caption[Reported results on HEADLINE.]{Reported results on HEADLINE.\enspace\anatomytag{Head CT}}\label{tab:performance-headline}
\scriptsize\overviewfont
\begin{tabular*}{\linewidth}{@{\extracolsep{\fill}}L{.18}c*{5}{r}@{}}
\toprule
\multicolumn{7}{@{}l}{(a) Official validation (500 studies)} \\
Method & Year & $S_{\mathrm{Auto}}$ & BERT-F1 & BLEU-4 & METEOR & ROUGE-L \\
\midrule
3B adaptation \citep{BaiUjj_LowRank_MICCAISAT2026} & 2026 & 24.61 & 26.96 & 11.77 & 16.18 & 29.43 \\
CIRCA \citep{BelLou_CIRCA_MICCAISAT2026} & 2026 & 26.75 & 29.68 & 12.06 & 17.34 & 30.33 \\
E-Head \citep{KonSat_EHead_MICCAISAT2026} & 2026 & 24.03 & 26.75 & 10.15 & 14.78 & 28.13 \\
Entity-aware priors \citep{YanSha_EntityAware_MICCAISAT2026} & 2026 & 22.93 & 24.71 & 9.41 & 17.61 & 29.32 \\
\bottomrule\end{tabular*}\par\smallskip
\begin{tabularx}{\linewidth}{@{}L{.18}crL{.20}Y@{}}
\toprule
\multicolumn{5}{@{}l}{(b) Local evaluation} \\
Method & Year & Cases & Reported score & Notes \\
\midrule
Candidate selection~\citep{YosSho_Head_MICCAISAT2026} & 2026 & 1,711 & Proxy:~56.81 & Unrescaled BERT-F1; sentence BLEU-4 \\
Finding-aware alignment~\citep{ParJin_FindingAware_MICCAISAT2026} & 2026 & 600 & $S_{\mathrm{Auto}}$:~21.00 & Report presence-F1:~32.80 \\
FiReGen~\citep{KacSan_FiReGen_MICCAISAT2026} & 2026 & 100 & Composite:~22.48 & GRPO + ensemble \\
\bottomrule\end{tabularx}
\par\smallskip\raggedright Official $S_{\mathrm{Auto}}$ assigns 70\% weight to rescaled BERTScore F1 and 10\% each to BLEU-4, METEOR and ROUGE-L. Local scores use study-specific evaluation protocols.
\end{table}
\endgroup
\FloatBarrier
\begingroup
\scriptsize\overviewfont
\setlength{\tabcolsep}{1.25pt}
\renewcommand{\arraystretch}{1.03}
\setlength{\aboverulesep}{1pt}\setlength{\belowrulesep}{1pt}
\begin{longtable}{@{\extracolsep{\fill}}L{.105}L{.125}c*{8}{r}L{.117}L{.154}@{}}
\caption{Reported results on additional datasets and reporting protocols.}\label{tab:performance-other}\\
\toprule
 & & & \multicolumn{2}{c}{\makecell{Extractor-\\Based Matching}} & \multicolumn{1}{c}{\makecell{LLM-as-\\Judge}} & \multicolumn{5}{c}{Text Similarity} & & \\
\cmidrule(lr){4-5}\cmidrule(lr){6-6}\cmidrule(lr){7-11}
Dataset & Method & Year & CE-F1 & \makecell{RaTE\\Score} & GREEN & BLEU-1 & BLEU-4 & METEOR & ROUGE-L & \makecell{BERT\\Score} & Other metrics & Notes \\
\midrule
\endfirsthead
\multicolumn{13}{l}{Reported results on additional datasets and reporting protocols (continued)}\\
\toprule
 & & & \multicolumn{2}{c}{\makecell{Extractor-\\Based Matching}} & \multicolumn{1}{c}{\makecell{LLM-as-\\Judge}} & \multicolumn{5}{c}{Text Similarity} & & \\
\cmidrule(lr){4-5}\cmidrule(lr){6-6}\cmidrule(lr){7-11}
Dataset & Method & Year & CE-F1 & \makecell{RaTE\\Score} & GREEN & BLEU-1 & BLEU-4 & METEOR & ROUGE-L & \makecell{BERT\\Score} & Other metrics & Notes \\
\midrule
\endhead
\midrule\endfoot
\bottomrule
\multicolumn{13}{@{}p{\linewidth}@{}}{AMC denotes Asan Medical Center. The source tables specify only BLEU for 3D-CT-GPT and RadGPT-N and only ROUGE for both TIF-GRPO rows. Their placement under BLEU-1 and ROUGE-L reflects our interpretation. Metric coverage counts use the original labels.}\\
\endlastfoot
\rowcolor{black!6}\multicolumn{13}{@{}l}{\strut\hspace{2pt}\textbf{Head and brain CT}} \\*
BCT-CHR & PGCA \citep{shi-etal-2023-granularity} & 2023 & \scorebadge{9BC2E1}{57.20} & --- & --- & 45.00 & 15.50 & 28.70 & 36.50 & --- & --- & 24 clinical keywords \\*
 & MEPNet \citep{zhang2025mepnet} & 2025 & \scorebadge{A3C7E3}{52.00} & --- & --- & --- & 14.70 & 29.20 & 36.80 & --- & --- & 24 clinical keywords \\
\midrule[.25pt]
Beichuan & ERBrain \citep{Chen2026.07.11.26357421} & 2026 & --- & --- & --- & --- & --- & 22.13 & 25.52 & --- & BLEU:~11.93 & External \\
\midrule[.25pt]
ER\allowbreak{}Brain & ERBrain \citep{Chen2026.07.11.26357421} & 2026 & --- & --- & --- & --- & --- & 44.58 & --- & --- & BLEU:~26.03 & Two hospitals; internal \\
\midrule[.25pt]
Santai & ERBrain \citep{Chen2026.07.11.26357421} & 2026 & --- & --- & --- & --- & --- & 29.84 & 29.59 & --- & BLEU:~12.76 & External \\
\midrule[.25pt]
Tsinghua & ERBrain \citep{Chen2026.07.11.26357421} & 2026 & --- & --- & --- & --- & --- & 50.89 & 46.34 & --- & BLEU:~33.19 & Stress test \\
\rowcolor{black!6}\multicolumn{13}{@{}l}{\strut\hspace{2pt}\textbf{Chest CT}} \\
\end{longtable}
\endgroup

\begingroup
\scriptsize\overviewfont
\setlength{\tabcolsep}{2.2pt}
\renewcommand{\arraystretch}{1.18}
\begin{table}[!htbp]
\centering
\caption{Study-specific evaluation metrics for 3D CT report generation.}\label{tab:performance-specific}
\scriptsize\overviewfont
\begin{tabularx}{\linewidth}{@{}L{.155}L{.125}L{.18}cL{.165}rY@{}}
\toprule
Dataset & Anatomy & Method & Year & Evaluation metric & Score & Notes \\
\midrule
3D-BrainCT & Brain & BrainGPT~\citep{li2025towards} & 2024 & FORTE F1 & 71.00 & --- \\
Author-assembled lesion CT cohort & Multiple & Interactive lesion reporting~\citep{gu2025interactive} & 2025 & Mean attribute accuracy & 75.90 & Interactive templates \\
CT-RATE & Chest & FORA~\citep{er2026reliable} & 2026 & LLM judge & 67.50 & External evaluation \\
FORA & Multiple & FORA~\citep{er2026reliable} & 2026 & \makecell[tl]{CRG\\LLM judge} & \makecell[tr]{46.70\\57.00} & Internal validation \\
ImageCLEF 2015 & Abdomen & Liver CT fields~\citep{loveymi2021automatic} & 2021 & Field accuracy & 97.76 & CNN + SVM; tenfold CV \\
LIDC-IDRI & Chest & Lesion evidence tokens~\citep{10.1007/978-3-032-38062-3_31} & 2026 & Macro F1 & 42.92 & Marked nodules \\
Merlin & Abdomen and pelvis & FORA~\citep{er2026reliable} & 2026 & LLM judge & 32.50 & External evaluation \\
Ovarian CT & Pelvis & Lesion evidence tokens~\citep{10.1007/978-3-032-38062-3_31} & 2026 & Macro F1 & 65.29 & Marked lesions; 12 tasks \\
Renal CT & Abdomen & RenalCLIP~\citep{tao2026disease} & 2026 & Median expert rating & 2.67/5 & Expert-rated accuracy \\
Stone CT & Abdomen & Stone pre-report~\citep{karatoprak2026automated} & 2026 & Triplet F1 & 53.30 & Fivefold CV \\
Taipei Medical University & Chest & CT2Rep (Lung-RADS)~\citep{chang2022deep} & 2022 & Attribute macro F1 & 87.29 & Three nodule attributes \\
\bottomrule\end{tabularx}
\par\smallskip\raggedright The median expert rating uses a five-point scale. Metric definitions vary across studies.
\end{table}
\endgroup
\FloatBarrier

\subsection{Discussion}
\label{sec:report-generation-discussion}

Consider the statement that a liver lesion has grown. A mask shows which region the system selected, a finding list records whether it predicted a lesion, and a structured report can pair measurements across visits. Two accurate measurements can still suggest growth if they belong to different lesions. A shared lesion identifier makes the pairing explicit; reviewing the images can reveal a mismatch.

For an omitted finding, the first question is whether it reached the writer. The SelfCue example in Sec.~\ref{sec:diagcond} suggests two quantities to report together: the fraction of reference findings present in the predicted list and the fraction of those findings preserved in the report~\citep{liang2026selfcue}. Holding the plan fixed, as in FORA~\citep{er2026reliable}, lets us compare how well different writers preserve the planned findings. When the writer can also inspect the scan, we can also measure the fraction of reference findings missed by the plan that the writer recovers.
A new assertion may contain several claims that require different evidence. Consider the ``stable'' nodules in the CPR-RAG example~\citep{yang-etal-2026-cpr}. Reviewing the current CT could settle whether nodules are visible. Establishing stability requires earlier evidence from that patient. Disagreement with the reference alone cannot settle either question. Evaluations of revision should count both omissions corrected and unsupported claims introduced on the same examinations, with image review to resolve disagreements where possible (Sec.~\ref{sec:clinical-validation}).

Different controls answer different questions about the source of an error. Replacing a predicted mask with an expert mask tests sensitivity to segmentation errors. Removing the regional input while retaining whole-volume features instead tests what the regional pathway contributes. For longitudinal reporting, withholding the earlier CT while retaining its report tests what the images add beyond the text. The comparison is most informative on the same paired examinations, with separate scores for current findings and interval change and an explicit option for sites outside the earlier scan's coverage.

The output format also determines which disagreements a reviewer can detect. If the earlier scan did not cover the lesion, a required yes/no field for growth forces the writer to make an unsupported judgment. A structured record can distinguish ``unchanged'' from ``not assessable,'' while a sentence can explain why the comparison was not possible. When a system produces both fields and prose, the two should agree on whether a comparison was possible. Otherwise, a missing measurement in the record can become an unwarranted claim of stability in the impression.
These checks can follow a fixed sequence when the required evidence is known in advance. When two lesions could match the prior measurement, the next step may depend on what the system finds. It might inspect another region, request a measurement or report that the comparison remains uncertain. Section~\ref{sec:agentic} examines how observations guide these decisions about what to do next and when to stop. Section~\ref{sec:learning-inference} then considers how training and inference choices affect report generation.

\section{Agentic Reporting Systems}
\label{sec:agentic}

\begin{figure}[!htbp]
\centering
\reportgrid{\includegraphics{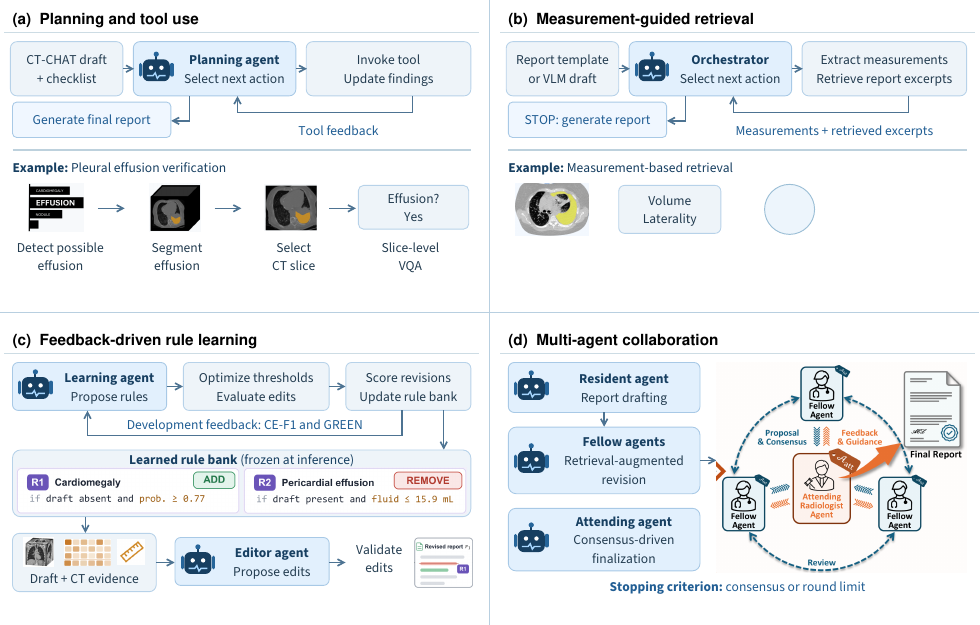}}
  {RadAgent~\citep{roschewitz2026radagent}}
  {MedScribe~\citep{orlando2026medscribe}}
  {CTRuleBank~\citep{liang2026learningrulebankrevise}}
  {MARCH~\citep{lin2026march}}
\caption{Agentic workflows for CT reporting. Each panel is adapted from Fig.~1 of the cited study.
In (c), CTRuleBank matches frozen rules to the draft and independent CT evidence before the editor proposes changes. The thresholds are illustrative.}
\label{fig:agentic-workflow}
\end{figure}

Suppose a draft mentions a pleural effusion but gives no side. A controller can request a mask, inspect a selected slice or ask another model to review the description. If the results disagree, the system must decide whether to investigate further, revise the sentence or leave it unchanged. Each choice requires a different judgment about the evidence already available.
Figure~\ref{fig:agentic-workflow} illustrates two ways that feedback guides these decisions. Within an examination, a tool result can change the next question, and a disagreement between readers can prompt another review. Across examinations, the outcomes of past edits can teach a system when to act on similar evidence in a new case.

\subsection{Workflow Design and Coordination}
\label{sec:agent-workflows}

Anatomical coverage is one reason to prescribe a sequence. CT-Agent asks predefined questions about ten regions and combines regional answers with retrieved examples~\citep{mao2026ct}. In CT pulmonary angiography, Zhong et al.\ can direct the reader to regions or predicted abnormalities before assembling the findings and impression~\citep{zhong2025vision}. The questions can differ between patients even when the procedure for choosing them is fixed. Similarly, the missing keywords in a draft determine which questions Baharoon et al.\ ask from a predefined bank (Sec.~\ref{sec:structured-generation})~\citep{baharoon2025exploring}. These designs make coverage easy to inspect, but the available questions limit the investigation.

In RadAgent, a checklist specifies what to review in a CT-CHAT draft, while the policy chooses the next question and tool. In Fig.~\ref{fig:agentic-workflow}a, a classifier flags a possible pleural effusion. The agent requests a segmentation, selects a slice and asks whether fluid is visible. It records the answer to guide its next decision~\citep{roschewitz2026radagent}.
Choosing the next action and deciding when to stop are separate decisions.
Both MedScribe and the Rad-VL-JEPA pipeline choose what to ask next, but only MedScribe can end the search early when it judges the collected evidence sufficient~\citep{orlando2026medscribe,wang2026decouplingperceptiongenerationagentic}. Radiologist Copilot returns quality feedback to the writer and ends the workflow on acceptance or at a ten-step limit~\citep{yu2025radiologist}. A limit bounds cost; reaching it says little about the questions left unanswered.

The reporting pipeline built on Rad-VL-JEPA separates the choice of questions from the decision to end the search. A retrieved report provides an initial draft. At each turn, the policy sees the draft, patient context and previous questions and answers. A frozen visual model answers valid queries; invalid queries return error feedback. The policy has 24 turns, with at most 12 finding and 12 attribute queries. Even invalid attempts consume turns. A separate editor receives valid responses and revises the indexed sentences~\citep{wang2026decouplingperceptiongenerationagentic}. After 12 attribute queries, a further question about lesion size yields no evidence, even if turns remain.

\subsection{Tools and Evidence Acquisition}
\label{sec:agent-tools}

The question asked of a tool determines what its answer can establish. In the RadAgent example, an affirmative answer about the presence of fluid still leaves the side unspecified. Establishing laterality requires a spatial reference, such as the position of the mask in an oriented CT volume. Estimating volume additionally requires the mask to cover the intended fluid collection across slices.
MedScribe uses the measurements themselves to search for comparable descriptions (Fig.~\ref{fig:agentic-workflow}b). For a selected pathology, a tool extracts descriptors such as volume and the fraction of a segmented region on each side. The system standardizes these features and retrieves nearby cases by Euclidean distance in the CT-RATE reference set. The agent receives both the current measurements and pathology-specific excerpts from the retrieved reports~\citep{orlando2026medscribe}. A retrieved sentence can illustrate how to describe an effusion, but its laterality belongs to another patient. The side stated in the new report must follow the current scan.

Repeated calls on the same compressed features cannot restore a small lesion lost during resizing. A detector with access to the original images can propose a site independently of the draft, whereas a segmenter prompted with a lesion box can refine the boundary of the selected lesion. In MedToolica's CT question-answering experiments, measurements from segmentation masks achieved concordance correlation coefficients of 0.92 for organ attenuation in HU and 0.99 for organ volume~\citep{hosseini2026medtoolica}. Identifying the location of the largest lesion remained difficult: accuracy was 43.2\% for MedToolica and 44.1\% for MedGemma1.5, with no statistically significant difference.

Tool use also depends on the controller and the inputs it can access. In CT-Flow, GPT-5.2 averaged 0.056 tool-argument errors per case on 3D-RAD and 0.108 on CT-FlowBench, where Gemini-3-Pro-Preview averaged 0.451~\citep{gu2026ct}. The number of calls per case also varied, so these counts cannot establish the probability of an error on any one call. Even a correct answer may reveal little about the controller if it follows directly from the supplied inputs. For example, 3DMedAgent summarizes evidence and revisits selected slices, but its DeepChestVQA evaluation excludes measurement questions answerable directly from masks available to the system~\citep{wang20263dmedagent}. Producing a complete report additionally requires deciding which questions to ask without being given the target finding.

\subsection{Verification and Report Revision}
\label{sec:agent-verification}

A reviewer can spot a contradiction without opening the scan if the findings and impression assign the same unilateral effusion to opposite sides. Resolving it requires evidence of laterality. Radiologist Copilot checks report content, format and expression, whereas RadAgent can request additional visual evidence~\citep{yu2025radiologist,roschewitz2026radagent}. To evaluate either intervention, the draft, the disputed statement and the evidence available before and after revision should be retained. Otherwise a corrected sentence may reflect a better interpretation of old evidence or access to information the first writer never saw.

CTRuleBank uses the outcomes of earlier revisions to decide when independent evidence warrants an edit~\citep{liang2026learningrulebankrevise}. During development, a learning agent proposes rules for a particular report generator. Code searches for evidence thresholds and tests candidate edits across drafts. The agent uses feedback on how often a rule applies and how the revisions affect finding agreement and report quality to refine its proposals. At inference, a separate editor works with the fixed bank (Fig.~\ref{fig:agentic-workflow}c). The thresholds shown are rounded examples learned for a report model, not clinical diagnostic cutoffs.

MARCH instead uses feedback from several interpretations of the same examination (Fig.~\ref{fig:agentic-workflow}d). A resident model drafts the report, and fellow models revise it with the aid of retrieved cases. An attending model synthesizes their revisions and identifies conflicts. The fellows review the proposed consensus, indicating agreement, suggesting corrections or adding observations. The attending updates the report until the consensus stabilizes or the discussion reaches its round limit~\citep{lin2026march}.

These procedures check different aspects of a revision. CTRuleBank can verify that a proposed change points to an eligible rule and sentence (Sec.~\ref{sec:inference-strategies}), even if an inaccurate mask triggered the rule. MARCH can reconcile conflicting descriptions, even if all participants overlooked the same lesion. In either case, a record linking the disputed statement to the source image, tool output and final wording helps identify where an error entered the report.
When the uncertainty concerns lesion identity, asking a clinician to select the target may be more informative than another round of text revision. Interactive lesion reporting provides a way to inspect the selected target, its mask and predicted attributes~\citep{gu2025interactive}. Whether users recognize an incorrect suggestion and how much effort correction requires are questions for assisted-reader studies (Sec.~\ref{sec:clinical-validation}).

\subsection{Quantitative Comparison and Discussion}
\label{sec:agent-evidence}

RadAgent improves macro F1 over CT-CHAT by 5.8 points (35.4\% relative) on the authors' CT-RATE test set~\citep{roschewitz2026radagent}. Internal validation used 1,000 held-out scans. The comparison adds specialist tools and a trained controller together. Isolating adaptive selection requires a fixed workflow with identical tools, inputs and call budget.

To test whether the models acknowledged what influenced their predictions, the RadAgent authors supplied correct or incorrect hints in a separate experiment. When predictions changed to follow a hint, an LLM judge detected explicit acknowledgment of its influence in 37.0\% of cases for RadAgent and 0.0\% for CT-CHAT. Given possible grading errors, the authors treat these unnormalized faithfulness estimates as upper bounds.

In MedScribe's CT-RATE template experiment, moving from no retrieval to the full system raises precision from 18.00 to 36.00 and macro F1 from 24.00 to 32.00, while recall falls from 60.00 to 33.00. Removing the reasoning and action loop lowers macro F1 to 26.00 but raises laterality F1 from 59.00 to 70.00 on 302 scans with pleural effusion laterality documented~\citep{orlando2026medscribe}.

The MedScribe authors also examined performance by segmented lung volume. In this separate analysis of 18 pathologies, macro F1 was 32.30 overall and 23.40 on the 259 scans with the largest segmented lung volumes. The authors suspected oversegmentation, although disease burden could also differ. Perturbing masks on the same scans could isolate effects on retrieval and reporting.

The Rad-VL-JEPA study makes it possible to check what survives editing. On CT-RATE, finding macro F1 is 43.90 for the retrieved draft and 54.80 when queried answers replace the corresponding draft labels directly. This second result describes a set of decisions before prose generation. After editing with Opus 5.5, macro F1 extracted from the report is 53.50~\citep{wang2026decouplingperceptiongenerationagentic}. The difference warrants inspection of both the wording and the label extractor. It cannot be assigned to the writer alone.

CTRuleBank compares direct LLM revision with learned rules using the same drafts, editor and independent evidence sources. On SelfCue-KD drafts, CE-F1 and GREEN are 46.20 and 50.50 before revision, 52.50 and 43.80 after direct revision, and 57.70 and 49.80 with learned rules. Classifier-driven revision yields higher CE-F1 (58.90) but lower GREEN (48.90) than learned rules~\citep{liang2026learningrulebankrevise}. CE-F1 covers all 1,564 reports; GREEN includes only valid scores~\citep[Appendix~B.2]{liang2026learningrulebankrevise}. The original SelfCue study reports GREEN of 51.00~\citep{liang2026selfcue}. The CTRuleBank authors inspected the public evaluation split during development. Section~\ref{sec:recipe} examines how the result varies with the evidence source and draft generator.

In MARCH's RadGenome-ChestCT ablation, clinical efficacy F1 rises from 21.90 for the resident draft to 33.20 with one agent in one round, 35.20 with several agents in one round, 36.20 with several rounds and 39.90 for the complete system~\citep{lin2026march}. The largest observed increment occurs at the first revision. Assigning the entire difference between draft and final report to multi-agent debate would therefore overstate its contribution.

For the opening example, a useful evaluation would record when the system first detected fluid, which observation established the side and whether the final sentence retained it. Such a record separates the contribution of a new observation from that of a better decision about an existing one. Section~\ref{sec:learning-inference} examines how training shapes those decisions and how much work remains at inference.

\section{Training, Optimization, and Inference}
\label{sec:learning-inference}

A finding label can enter a training prompt, serve as a target for an auxiliary classifier or influence the next word at inference. These uses place different demands on the system. A training target may be derived from a completed report, whereas information in a deployment prompt must be available when the model uses it. We examine which components learn from each signal, what behavior the objective favors and which operations must be repeated for each new examination.

\subsection{Training Stages and Model Adaptation}
\label{sec:training}

Training a report generator begins with a choice about which representations can change. CT2Rep trains its visual extractor and reporting network together~\citep{hamamci2024ct2rep}. During training, gradients from token prediction can therefore change the visual features. With a frozen encoder, features can be cached if preprocessing and augmentation are fixed, but the remaining modules must learn to use whatever distinctions the encoder preserves. A decoder can learn that an opacity in a certain location warrants mention only if the input distinguishes that location.

When the visual encoder and language model have been pretrained separately, a common first step is to train only the connector between them on image--text pairs~\citep{bai2024m3d,hamamci2026generalist,shi2025med}. Table~\ref{tab:training} groups reporting stages for which the studies specify which components receive updates. M3D and Med-2E3 start with the same connector-only strategy but diverge during instruction tuning. M3D updates the visual encoder and connector and uses low-rank adaptation (LoRA) in the language model~\citep{bai2024m3d}. Med-2E3 updates the connector and language model too, but on the visual side it tunes only the 2D slice encoder~\citep{shi2025med}.

LoRA learns a low-rank change to selected weight matrices. Even with a frozen visual encoder, the connector can remain trainable alongside these adapters, as in DCP-PD, or stay fixed after alignment, as in AdaRAG-CT~\citep{wang2026enhancing,liang2026beyond}. A learned prefix instead changes the embeddings presented to a fixed decoder. RAD3D-Prefix uses this approach to combine image features with diagnostic scores~\citep{sharma2026revisiting}. The number of trainable parameters helps estimate optimizer memory but says little about how many CT tokens a decoder must process at inference. A fair comparison measures training memory and time separately from the cost of producing a report.

\begin{table}[!htbp]
\centering
\caption{Parameter adaptation strategies by training stage in CT report generation.}\label{tab:training}
\scriptsize\overviewfont
\newcommand{\updated}{\raisebox{-2pt}{\includegraphics[page=1,width=9pt]{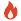}}}
\newcommand{\fixedweights}{\raisebox{-2pt}{\includegraphics[page=2,width=9pt]{figures/training_status.pdf}}}
\renewcommand{\arraystretch}{1.42}
\setlength{\tabcolsep}{4pt}
\begin{tabular*}{\linewidth}{@{\extracolsep{\fill}}lcccl@{}}
\toprule
\overviewlabel{Adaptation strategy} & \overviewlabel{Vision encoder} & \overviewlabel{Connector} & \overviewlabel{Language model} & \overviewlabel{Representative methods} \\
\midrule
Connector only & \fixedweights & \updated & \fixedweights & M3D~\citep{bai2024m3d}, Med-2E3~\citep{shi2025med}, RAD3D-Prefix (V-3)~\citep{sharma2026revisiting} \\
LM adapters only & \fixedweights & \fixedweights & LoRA & AdaRAG-CT~\citep{liang2026beyond} \\
Connector and LM adapters & \fixedweights & \updated & LoRA & DCP-PD~\citep{wang2026enhancing}, SelfCue-KD~\citep{liang2026selfcue} \\
Vision, connector and LM adapters & \updated & \updated & LoRA & M3D~\citep{bai2024m3d} \\
Selective visual tuning & 2D branch only & \updated & \updated & Med-2E3~\citep{shi2025med} \\
Joint supervised tuning & \updated & \updated & \updated & NV-Reason-CT~\citep{myronenko2026nvreasonct3dvisuallanguage} \\
\bottomrule
\end{tabular*}
\par\smallskip\raggedright
\updated\ Trainable component \qquad \fixedweights\ Frozen component \qquad LoRA: low-rank adaptation of the language model (LM).
\end{table}

Adaptation can also move work from inference to training. SelfCue-KD uses reports generated by a teacher that contrasts two prompts at each step (Sec.~\ref{sec:diagcond}). Cross-fitted probes predict the findings used to construct teacher prompts. The student then learns to generate the teacher's reports from a single prompt~\citep{liang2026selfcue}. This removes the second decoding branch at inference. The cost of fitting probes and generating teaching examples is paid in advance, and errors shared by the teacher and its training targets can persist in the student.

\subsection{Clinical Objectives and Optimization}
\label{sec:clinical-objectives}

\begin{figure}[!htbp]
\centering
\begingroup\setlength{\unitlength}{1bp}
\begin{picture}(470,276)
  \put(0,0){\includegraphics{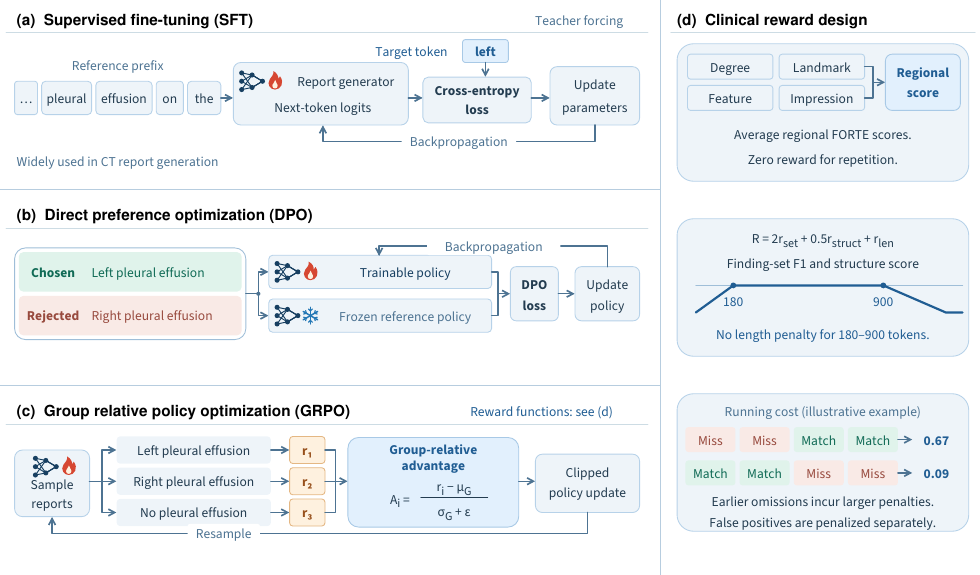}}
  \reportcredit{8}{102}{RRG-DPO~\citep{liu2025rrg}\quad {\fontencoding{TS1}\selectfont\char181\char178}LLM~\citep{10.1007/978-3-032-04971-1_1}}
  \reportcredit{8}{8}{Astra~\citep{wang2026astra}\quad NV-Reason-CT~\citep{myronenko2026nvreasonct3dvisuallanguage}\quad TIF-GRPO~\citep{lin2026regulating}}
  \reportcredit{325}{180}{Astra~\citep{wang2026astra}}
  \reportcredit{325}{96}{NV-Reason-CT~\citep{myronenko2026nvreasonct3dvisuallanguage}}
  \reportcredit{325}{12}{TIF-GRPO~\citep{lin2026regulating}}
\end{picture}\endgroup
\caption{Training objectives for CT report generation.
(a) SFT predicts the next reference token.
(b) DPO compares preferred and rejected reports under both policies.
(c) GRPO compares rewards for reports sampled from the same input.
(d) Clinical rewards account for regional attributes, finding agreement or omissions.}
\label{fig:training-objectives}
\end{figure}

Omitting the word ``no'' from ``no pleural effusion'' reverses the clinical meaning. Supervised fine-tuning (SFT) rewards prediction of each reference token given the preceding text. The model learns the local reporting style and the observations that authors chose to document, but the number of tokens affected by an error need not reflect its clinical importance. The approaches below change what the model must predict, which alternatives it must distinguish or how a completed response is scored.
The choice of training objective is distinct from the choice of parameters to update. Figure~\ref{fig:training-objectives} illustrates how supervision changes when the model learns from a reference token, a pair of reports or a group of sampled reports.

An auxiliary objective can ask the model to identify a disease or associate a description with a region even when several reports would be acceptable. Dia-LLaMA contrasts features with disease prototypes, while Reg2RG varies the order of anatomical regions and asks the model to identify each before describing it~\citep{chen2025dia,chen2025large}. DCP-PD randomly drops entries from a finding prompt during training~\citep{wang2026enhancing}. The authors describe dropping classifier predictions, but their experimental tables also specify ground-truth prompts. Both settings use report-derived supervision, although the source of the prompt entries differs. At inference, withholding a correct entry can test whether the writer still reports the finding. Inserting a false one would test resistance to misleading guidance.

The origin of an intermediate target matters. A trace reconstructed from a final report can teach the order in which to discuss observations, but its author already knows the conclusion. Expert interpretations and synthetic traces therefore provide different supervision, even when formatted alike~\citep{10.1007/978-3-032-04971-1_1,myronenko2026nvreasonct3dvisuallanguage}. For a claim about visual reasoning, one can test whether changing the relevant image region changes the answer while leaving the instruction fixed.

Clinical errors can also supply negative examples. CT-ClearView contrasts reports with deliberately altered descriptions of tissues and lesions~\citep{su2025clearview}. Direct preference optimization (DPO) instead increases the relative preference for one response over another with respect to a reference policy. RRG-DPO uses clinically conflicting pairs, while $\mu^2$LLM uses GREEN to rank sampled reports~\citep{liu2025rrg,10.1007/978-3-032-04971-1_1}. A preference pair that changes only laterality isolates a narrower decision than two reports that differ in length, wording and findings. If the preferred answer is routinely longer, the policy may learn to add detail without learning which side is correct.

In group relative policy optimization (GRPO), the reward for each sampled response is compared with those of other responses to the same input. In Figure~\ref{fig:training-objectives}c, $\mu_G$ and $\sigma_G$ are the mean and standard deviation of rewards for that input. NV-Reason-CT instead computes the standard deviation across the distributed batch~\citep{myronenko2026nvreasonct3dvisuallanguage}. The reward itself also varies by method. Astra rewards regional attributes and penalizes repetition~\citep{wang2026astra}. NV-Reason-CT scores a structured set of findings along with response format and length. The finding list in this training format follows the report. Rewarding it can affect future model updates, even though it cannot condition the preceding prose in that decoding pass.

TIF-GRPO matches clinical units in the generated report to the reference. At each step in the sequence of reference units, it squares the shortfall of the mean match score so far from one. In the example in Figure~\ref{fig:training-objectives}d, matches score 1 and misses score 0 before weighting. An early omission therefore affects several terms in the running cost. A separate term penalizes false positives relative to the number of predicted abnormalities~\citep[Eq.~4]{lin2026regulating}. The scoring sequence does not reveal the order in which the model inspected the scan. More generally, an outcome reward evaluates a final response, whereas process feedback evaluates intermediate steps~\citep{guo2025deepseek,lightman2024let}. Both depend on the quality of the checks used to assign credit.

For systems that choose what to inspect, the learning target can be a sequence of actions. E-MRL links the choice of an evidence slice to the diagnostic report~\citep{li2026mrl}. RadAgent rewards report quality throughout training. After 90 steps, it adds a judge that scores checklist adherence and the coherence of tool calls. Requesting a segmentation and never using it is an example of an incoherent sequence~\citep{roschewitz2026radagent}. The Rad-VL-JEPA workflow trains the query policy while keeping the perception model and editor fixed~\citep{wang2026decouplingperceptiongenerationagentic}. A better policy can thus ask more useful questions without improving the visual model's ability to answer any particular question.

\subsection{Inference Strategies}
\label{sec:inference-strategies}

Once training ends, a system can still change which token it emits, which complete report it selects or which sentences it revises. For a fixed checkpoint, the prompt, sampling strategy, stopping rule and length limit all affect which findings have an opportunity to appear.
SelfCue changes token selection by comparing predictions with and without a finding list, using the same weights and the same partial report~\citep{liang2026selfcue}. The intervention occurs at inference, but the probe and conditioned generator require training. A comparison with ordinary conditioning at the same checkpoint isolates the decoding change. A comparison with SelfCue-KD instead asks how much of the effect can be retained after replacing the teacher with a separately trained student.

A selector operates on complete reports. In the HEADLINE head CT challenge, one approach uses soft-tissue and bone reconstructions to predict a report cluster and offers its representative report as an alternative to a T5 draft. A regressor trained on out-of-fold predictions estimates which candidate will score better~\citep{YosSho_Head_MICCAISAT2026}. FiReGen's internal hybrid instead pools 80 retrieved reports with one generated report and ranks each by its mean pairwise BERTScore F1 against the other candidates~\citep{KacSan_FiReGen_MICCAISAT2026}. Agreement with many candidates can favor common wording. A rare finding mentioned in only one candidate may be decisive for the patient yet contribute little to consensus. Neither selector can supply a fact absent from all candidates.

Local revision can introduce such a fact if it has independent support. At inference, CTRuleBank selects eligible rules from the bank learned in Sec.~\ref{sec:agent-verification} using the draft, classifier predictions and image measurements. The editor proposes changes linked to rules and sentences. Code checks the references and applies valid changes, copying untouched sentences. If the edit list is empty or remains unusable after retries, the draft stands~\citep{liang2026learningrulebankrevise}. Unlike RadAgent, the editor works with the evidence already supplied and cannot request further tool calls.

\subsection{Quantitative Comparison and Discussion}
\label{sec:recipe}

The evidence for a training choice depends on the task used to test it. M3D's comparison of frozen and trainable visual encoders concerns spatial positioning~\citep{bai2024m3d}. It cannot establish which schedule produces better reports. Narrow captioning adaptation in CT-Bench also motivates retesting capabilities outside the tuning task~\citep{zhu2026ct}. The reporting experiments in Argus and the design study by Baharoon et al.\ address particular combinations of representation, decoder and adaptation~\citep{liu2025argus,baharoon2025exploring}. A choice that improves one combination may have a different effect after changing the visual token budget.

Training stages may also differ in the scope of the requested report. In the Ker-VLJEPA ablation, restricting the target text to positive findings raised F1 from 30.40 to 42.70. Initializing the vision--language bridge with weights from an earlier training run raised F1 to 44.60~\citep{bumgardner2026curriculum}. The subsequent stage generated narrative reports and achieved 42.90. The change in task prevents interpreting the lower score as a loss of performance on the same target.

On CT-RATE-Report, the TIF-GRPO study reports entity F1 of 18.73 after SFT, 29.74 with a ROUGE reward, 32.73 with an LLM reward and 39.11 with the full method~\citep{lin2026regulating}. The ROUGE configuration raises recall from 12.85 to 24.81 while location accuracy falls from 67.99 to 64.55. The full method reaches 37.80 recall and 70.23 location accuracy. Both reward construction and evaluation use the clinical decomposition in the full method. Independent review of lesion locations would help determine how much of the gain extends beyond that decomposition.

The SelfCue comparison illustrates the cost of transferring behavior to a student. With the COLIPRI encoder, macro F1 is 48.10 for the teacher and 46.20 for the distilled student, compared with 43.00 for ordinary conditioning. All three score 51.00 on GREEN~\citep{liang2026selfcue}. For 1,564 validation volumes on one B200, the authors report 6.3 hours for sequential teacher decoding and 71 seconds for the student under vLLM. These times compare two implementations, including different batching and serving conditions. They do not isolate the cost of a second decoding branch.
On 100 internal HEADLINE cases, FiReGen reports a composite of 20.72 for retrieval with consensus and 20.51 for generation alone. Pooling the candidates gives 21.56, rising to 22.48 after GRPO. The fraction of selected reports supplied by the generator rises from 47\% to 63\%~\citep{KacSan_FiReGen_MICCAISAT2026}. The official score of 24.00 is for retrieval alone on 500 different cases. Comparing it with 22.48 would confound candidate composition with the evaluation cohort.

Finally, the benefit of revision depends on the draft. On CT-RATE, CTRuleBank learns separate banks for each evidence setting. With SelfCue-KD drafts, clinical F1 is 46.20 before revision, 46.20 with draft-only learning, 54.50 with classifier evidence, 50.90 with measurements and 57.70 with both. For NV-Reason-CT, adding both sources changes the draft score from 63.00 to 63.90~\citep{liang2026learningrulebankrevise}. The authors used development cases to select thresholds but also inspected the public evaluation split during method development. These comparisons test different learned banks on that benchmark. Whether the edits save a reader work depends on which errors they correct and which new statements require checking.

\section{Clinical Validation}
\label{sec:clinical-validation}

A reader may prefer the more concise of two reports, find an error after inspecting the images and still save time by correcting the draft rather than starting from scratch. These judgments concern different outcomes. We distinguish studies that ask clinicians to rate text, studies that verify specific observations and studies in which clinicians actually use a draft to report an examination (Table~\ref{tab:clinical-validation}).

\subsection{Reader Studies and Evaluation Design}
\label{sec:clinician}

The information shown to readers determines what a rating can mean. A reader given only text can judge clarity and internal consistency. Adding the reference report makes omissions relative to that report visible. Image access permits an independent check when the two reports disagree, provided that the relevant series and prior examinations are available. For example, in the CTPA-Agent study, three radiologist-led groups compared two anonymized outputs with a reference on 30 BUH cases~\citep{zhong2025vision}. Their preference concerns the supplied reports. The description does not establish whether the groups also reviewed the CT images.
Blinding the source of a report can reduce expectations about a particular model. Asking readers to guess the source measures something different. In BrainGPT, 11 physicians first judged authorship from six report pairs and then reconsidered after viewing the images~\citep{li2025towards}. The 66 initial judgments represent repeated assessments of six pairs. A low identification rate could reflect familiar style even if both reports miss a clinically important lesion.

\begin{table}[!ht]
\centering
\caption{Reader studies by task, available information and unit of assessment. ``n.r.'' indicates that the source did not clearly specify the item.}\label{tab:clinical-validation}
\scriptsize\overviewfont
\renewcommand{\arraystretch}{1.11}
\setlength{\tabcolsep}{3pt}
\begin{tabular}{@{}L{.12}L{.17}L{.17}L{.16}L{.16}L{.15}@{}}
\toprule
\overviewlabel{Study / task} & \overviewlabel{Cases and readers} & \overviewlabel{Study design} & \overviewlabel{Reader information} & \overviewlabel{Endpoints / findings} & \overviewlabel{What the study tests} \\
\midrule
\overviewgroup{6}{CT report review and factual assessment}
BrainGPT (brain CT)~\citep{li2025towards} & 6 report pairs in main text; 11 physicians, including 2 radiologists & Authorship identification, repeated after showing CT images & Report pairs first; corresponding CT images afterward & Human/AI source judgments and reader confidence & Authorship resemblance does not establish diagnostic accuracy or assistance \\
CT-CHAT (chest CT)~\citep{hamamci2026generalist} & 150 cases, stratified by CT-CHAT LLM score; 3 thoracic radiologists & Blinded ratings of CT-CHAT, RadFM and CT2Rep reports & Anonymized model reports; image/reference access n.r. & 0--10 clinical ratings; CT-CHAT rated higher on average than both baselines & Selected score strata, rather than a random clinical sample; no assistance test \\
SegReg-Rep (chest CT)~\citep{li2026segreg} & 50 random test cases; 2 board-certified radiologists & Independent ratings of four systems, blinded to method & Generated reports; reader image/reference access n.r. & 8-point completeness, disease coverage and terminology ratings & Report ratings, without an assisted-reading comparison \\
CTPA-Agent (CTPA)~\citep{zhong2025vision} & 30 random BUH cases; 3 radiologist-led review groups & Blinded comparison of abnormality-guided and holistic reporting & Reference report plus two anonymized outputs; CT access n.r. & Preference for findings/impression quality; 5-point confidence & Reference-based preference; group membership count is n.r. \\
RadGPT (abdominal CT)~\citep{bassi2025radgpt} & 23 external UCSF CT reports; 1 expert radiologist & Manual check of predicted tumors and WHO size measurements & Reported tumors checked against CT and reader measurements & 75.6\% detection precision; 93.5\% size accuracy within 10\% tolerance & Tumor-level conditional measurements, not complete-report or reader benefit \\
CSM-CCTA (coronary CTA)~\citep{ye2026multicenter} & 100 expert cases, split 70/30; 4 radiologists & Expert grading for metric calibration and held-out validation & CCTA images, reference and generated report; six-item coronary rubric & Plaque/stenosis ratings; metric agreement on 30 held-out cases & Validates a coronary report metric, rather than assisted reporting \\
\midrule
\overviewgroup{6}{Assisted CT reporting}
Astra (chest and abdominal CT)~\citep{wang2026astra} & 40 cases per anatomy; 4 drafting readers and 1 senior grader per anatomy & Assisted/unaided crossover with a 2-week washout; blinded report grading & CT interpretation with or without Astra drafts; senior report review & Drafting time, readability, completeness and accuracy; chest/abdomen gains differ & Controlled study at an external institution; no patient-outcome endpoint \\
\midrule
\overviewgroup{6}{Related modalities}
PETAR (PET/CT findings)~\citep{maqbool2026petar} & 116 internal description pairs; 32 external instances; 5 nuclear-medicine physicians & Blinded five-point ratings and preferences & DICOM PET/CT with lesion contours; numeric values replaced by placeholders & Anatomical accuracy, interpretation and clinical usefulness & Lesion-level descriptions; quantitative measurement errors excluded \\
MedVersa (chest radiographs)~\citep{zhou2024medversa} & 75 cases per reader; 10 board-certified radiologists & Three draft conditions balanced across readers; each reader sees a case once & DICOM viewer and negative-template, GPT-4o or MedVersa draft & Reporting time, confidence, mental demand and peer-report discrepancies & CXR study; discrepancy measured by a grader against peer reports \\
\bottomrule
\end{tabular}
\end{table}

Case selection can change the apparent magnitude of a preference. CT-CHAT sampled 50 cases from each of three bands of its own automated score. Three thoracic radiologists rated reports from CT-CHAT, RadFM and CT2Rep on the same 150 cases~\citep{hamamci2026generalist}. Each score band contributes one third of the cases, regardless of its frequency in the original cohort. Estimating the mean rating for the original cohort would require weighting each band by its frequency there. SegReg-Rep instead sampled 50 test cases at random and asked two radiologists to rate completeness, disease coverage and terminology~\citep{li2026segreg}. The two designs differ in both the sampled population and the questions put to readers.

\subsection{Verifying Findings and Measurements}

In RadGPT, a radiologist checked 23 generated reports against the corresponding UCSF CT scans~\citep{bassi2025radgpt}. The reader confirmed 31 of 41 predicted tumors (75.6\% precision). Of those 31 tumors, 29 had size estimates within 10\% of the reader's measurement (93.5\%). Neither calculation includes missed tumors.

Estimating sensitivity requires a reference set that also includes tumors the generator missed. In a separate UCSF evaluation, the RadGPT authors used an automated label extractor to assess tumor detection in generated reports. For liver tumors measuring at most 2~cm, sensitivity was 79.6\% for RadGPT, 0.0\% for CT2Rep, 5.2\% for CT-CHAT and 9.1\% for Merlin. The higher sensitivity came with lower specificity: 73.4\% for RadGPT versus 100.0\%, 94.0\% and 100.0\%, respectively, for the three comparators.

What readers can verify also depends on the information they see. In the PETAR evaluation, nuclear-medicine physicians saw PET/CT images with lesion contours, but numerical values in the descriptions were replaced by placeholders~\citep{maqbool2026petar}. Readers could judge whether the anatomical description fit the marked lesion. They could not penalize an incorrect diameter. An evaluation of a complete draft would need to restore those numbers and check their units and lesion assignments.

Expert ratings can instead serve to validate an automated score. CSM-CCTA uses 70 expert cases to estimate scoring weights and 30 held-out cases to assess agreement with radiologists on coronary plaque and stenosis descriptions~\citep{ye2026multicenter}. Even close agreement on this rubric would leave open whether a clinician using the generated report detects more disease or spends less time reporting it.

\subsection{Assisted Reporting and Clinical Utility}

To measure the effect of assistance, the relevant comparison is between final reports written with and without the draft. Astra used a crossover study at an external institution with 40 chest and 40 abdominal examinations. For each anatomy, two junior and two mid-level readers switched conditions after a two-week washout. A senior radiologist for each anatomy graded the reports without knowing the assistance condition~\citep{wang2026astra}. The design permits comparisons within readers, although prior exposure to a case may still affect its second reading.

The benefits differed by anatomy. For chest CT, mean drafting time fell from 379.5 to 271.5 seconds for junior readers and from 539 to 373 seconds for mid-level readers. The authors report relative reductions of 28.5\% and 30.7\%, respectively~\citep{wang2026astra}. For abdominal CT, the corresponding changes were 467.0 to 391.5 seconds and 442.5 to 415.0 seconds. Despite smaller time savings, abdominal report completeness improved by 11.0\% and 11.6\% relative to unaided reporting. Neither drafting time nor the completeness rating measures the effect on patient management.

The unit of analysis should reflect both repeated readings of a case and repeated observations from a reader. One alternative to showing a reader the same case twice is to balance draft conditions across readers. MedVersa used this design for chest radiographs, with each reader seeing a given case only once~\citep{zhou2024medversa}. Its comparison with peer reports measures consistency with other readers. Independent review of the radiographs could reveal errors shared by several readers. In a CT study, the same check would require review of the relevant CT series.

A prospective study could follow each proposed finding from the draft to the signed report. Reviewers could record how often readers correct erroneous suggestions. Comparing assisted and unassisted readings could show whether correct suggestions reduce omissions. For findings absent from the draft, the study could track whether readers still inspect the relevant region. Timing the entire process, including image review, editing and escalation of uncertain findings, would show whether faster drafting reduces total work. Diagnostic screening and treatment-selection studies offer precedents for prespecifying task-specific outcomes~\citep{abramoff2018pivotal,zhang2026expert,yang2025medical}. The acceptance criterion for a CT draft should reflect the errors that reach the final report and their consequences for the intended use.

\section{Related Tasks}
\label{sec:derived}

A report generator must decide what to look for, locate it and explain its significance. Related tasks often supply one of these decisions as part of the input. A question names the target, a mask selects it, and a retrieval benchmark supplies a set of candidate descriptions. These restrictions make individual capabilities easier to test. They also limit what we can infer about unprompted reporting.

\subsection{Visual Question Answering}
\label{sec:vqa}

Asking ``How large is the liver lesion?'' removes the need to decide whether a lesion merits mention. Supplying a box also removes much of the search. Visual question answering (VQA) is therefore useful for investigating a report error: if a model answers correctly with a box but fails without it, localization deserves closer scrutiny. If it fails in both conditions, the measurement procedure or the resolution of the supplied image may be limiting.

What counts as a correct answer depends on its source. MS-VLM generates training questions from reports, and 3D-RAD uses reported measurements and automatic abnormality labels~\citep{lee2026read,gai20263d}. Checking an answer against the source report tests consistency with the text. MeasureVQA instead derives size and density from masks and calibrated CT values~\citep{liang2026cheap}. The main uncertainties then concern segmentation, spacing and calibration. RadThinking uses pathology and follow-up to establish reference conclusions~\citep{li2026radthinking}. Later evidence can be appropriate for adjudication even when it would reveal the answer if supplied to a model at interpretation time.
Whether a nodule is new may be impossible to determine from the current CT alone. In 3D-RAD, fine-tuned M3D-RAD (Llama2-7B) achieved 51.20\% accuracy on single-scan temporal diagnosis and 74.78\% on the longitudinal task with prior imaging~\citep{gai20263d}. Because the tasks differ, the accuracy gap cannot be attributed to prior imaging alone.

Providing the lesion location also changes what a question tests. CT-Bench selected 20,335 lesions from 7,795 studies of 3,793 patients~\citep{zhu2026ct}. Among windowed slices, nine-slice stacks and lesion-centered subvolumes, a single slice sometimes outperformed multiple slices. A box helped several description and attribute tasks but had mixed effects on size estimation. These comparisons leave open how well a model searches the entire volume for unsuspected lesions.

Scoring a numerical answer requires deciding how much to penalize a measurement error. CT-FineBench uses relative-error bands~\citep{yuan2026ct}. A one-millimeter discrepancy has a larger relative effect for a small nodule than for a large mass, while its clinical importance may depend on proximity to a management threshold. Absolute errors in physical units and threshold crossings can complement relative error. Selecting a supplied interval and generating an unrestricted measurement are different tests~\citep{chen2025vision}.

\subsection{CT--Text Retrieval}
\label{sec:retrieval}

In paired retrieval, a volume serves as the query and the task is to recover its report, or vice versa. A clinically similar report from another patient can count as a miss even if it would be a useful example for writing. Conversely, a matching report can be retrieved on the strength of global anatomy while the representation misses a focal abnormality.
BIMCV-R pairs CT volumes with clinical reports~\citep{chen2024bimcv}. In 3D-MIR, representations suited to broad categories differed from those suited to detailed lesion queries across four anatomical sites~\citep{abacha20233d}. REAF combines slice and volume features through hierarchical attention and regional saliency~\citep{he2026reaf}. Its CT-RATE results at ranks 50 and 100 concern the chance of recovering a match in a list. A generator that reads only the first few retrieved sentences needs relevance measured at the depth it actually uses.

SpeechCT-CLIP extends matching to speech by distilling a CT--text model's alignment~\citep{buess2026speechct}. Speech-RATE uses synthesized findings audio. A clinical test would compare direct speech retrieval with transcription followed by text retrieval on recorded dictation, including hesitations, corrections and background noise. An error corrected later in a dictation poses a particularly useful test of which statement the representation retains.
For report generation, the query itself may be wrong. MvKeTR uses visual features, CLarGen uses predicted abnormalities, MedScribe uses regional descriptors and AdaRAG-CT can issue a query while writing~\citep{deng2025mvketr,maye2026generating,orlando2026medscribe,liang2026beyond}. A faulty segmentation can alter the retrieved set before the writer sees it. Some findings that CLarGen correctly detects are absent from the labels extracted from its final reports~\citep{maye2026generating}. Comparing the initial prediction, retrieved passage and final assertion on the same cases separates a poor match from an error in using a relevant match.

\subsection{Abnormality Detection and Segmentation}
\label{sec:detection}

An examination-level classifier can test whether features distinguish the 18 CT-RATE abnormalities without requiring a language decoder. Zero-shot classification can use similarity to text prompts; a supervised head learns a decision from labeled examples. A comparison between the two changes the training information available to the classifier.
Even on the same external cohort, such as RAD-ChestCT~\citep{draelos2021machine}, the averaging rule can change the apparent performance. A macro average of per-label areas under the receiver operating characteristic curve (AUROCs) weights every abnormality equally. A prevalence-weighted mean gives common labels more influence, while a micro average pools scores and binary targets across labels before computing the AUROC. A report generator may miss a rare but important condition despite a high pooled score. Per-label sensitivity at the threshold used to generate a positive statement is particularly relevant when a classifier supplies a report prompt.

Spatial outputs permit more specific checks. A box can locate a lesion without defining its boundary. A voxel mask permits volume estimation, but only for a structure the segmenter actually selected. TotalSegmentator and promptable models provide reusable predictions~\citep{wasserthal2023totalsegmentator,bai2024m3d}. Supervision can also flow in the reverse direction: R-Super constrains segmentation using tumor counts, locations, volumes and diameters extracted from reports~\citep{bassi2025learning}. Agreement with a reported volume alone cannot determine the boundary because several different masks may have the same volume.

\subsection{Grounding}
\label{sec:grounding}

Grounding links a statement to a region. Localizing a supplied phrase, describing a supplied region and generating both together place different demands on a model. M3D tests the two directions separately~\citep{bai2024m3d}. Reg2RG associates descriptions with anatomical regions~\citep{chen2025large}.
Anatomical masks can guide feature extraction~\citep{kalisch2025ct} or provide training targets~\citep{wang2026asap}. In kidney lesion characterization, Liang et al.\ supply a segmentation mask as an additional input channel and extract lesion attributes, including size, from reports for supervision~\citep{liang2026multi}. None of these uses alone establishes that a generated statement refers to the correct region. A liver mask may suffice to identify the organ named in a sentence, but a reader checking the reported diameter of one of several metastases needs a link to that particular lesion.

The origin of a spatial link determines which errors it can expose. CT-GLIP uses organ-level pairs for alignment, and RadGenome-ChestCT associates SAT masks with reorganized report text~\citep{lin2024ct,zhang2025development}. LocusCT starts from PACS measurements and arrows, links them to report findings and expands the markings into volumetric masks with a promptable segmenter. It obtains approximately 105,000 triplets from 59,000 abdominal examinations~\citep{church2026scaling}. The clinical marking provides a location; automatic expansion introduces a separate uncertainty about the boundary.
ReXGroundingCT provides 8,028 text-to-segmentation pairs covering 16,301 entities. Its pipeline uses language models to organize findings and manual annotation for spatial targets, with board-certified radiologists annotating 50 validation and 100 private test cases~\citep{baharoon2026rexgroundingct}. Reviewing spatial targets independently of the model used to construct training masks can reveal systematic boundary errors that would otherwise appear as agreement. Spatial-relation questions about marked structures provide a complementary test of whether a model understands orientation and relative position~\citep{yu2026medical}.

The effect of grounding supervision on report quality varies across tasks and datasets. Baharoon et al.\ test mask input, VividMed adds grounding tasks and SegReg-Rep combines regional alignment with enhancement and segmentation~\citep{baharoon2025exploring,luo2025vividmed,li2026segreg}. In VividMed's ablation, adding grounding tasks improved both BLEU-4 and macro RadBERT F1 on CT-RATE. On MIMIC-CXR, BLEU-4 fell slightly while macro CheXpert F1 increased~\citep{luo2025vividmed}. MAIRA-2's chest radiograph experiment found no generation gain from adding its grounded reporting task~\citep{bannur2024maira}.

On AbdomenAtlas 3.0, GLeVE reported $76.2\%$ lesion recall and a lesion localization score of $33.7\%$ under full mask supervision~\citep{jiang2026gleve}. The latter score discounts mask overlap as the distance between lesion centroids increases. Both scores assess localization from supplied text. They do not show how often a generator links its own claims to the correct lesions.
A useful CT evaluation would score the statement, the linked region and their correspondence separately. A correct sentence linked to the wrong lesion and a correctly localized lesion described with the wrong attributes call for different corrections.

\subsection{PET/CT Report Generation}
\label{sec:petct}

CT may show the location and size of a lymph node, while a statement about tracer uptake requires PET. A CT-only model cannot directly verify every observation in a PET/CT report. We therefore keep PET/CT resources separate from CT-only cohorts.
PET2Rep uses sampled coronal views, whereas PETRG-3D encodes PET and CT volumes in separate branches~\citep{zhang2026pet2rep,jiao2026vision}. ViMed-PET and subsequent fusion work address Vietnamese whole-body reports, and VietPET-RoI adds regional annotations~\citep{nguyen2026toward,thanh2026bridging,nguyen2026region}. A comparison of fusion strategies should hold view selection and anatomical coverage fixed. A lesion outside the sampled views cannot be recovered simply by changing how the modalities interact.

PETAR combines global context with a focal view of a masked lesion from PETARSeg-11K~\citep{maqbool2026petar}. This supports detailed description after localization. The physician review excludes numerical values (Sec.~\ref{sec:clinical-validation}), so measurement accuracy remains a separate question. Med-StepBench instead tests whether errors can be identified at successive interpretation stages~\citep{nguyen2026med}. Together these tasks suggest a general test for reporting: specify which input supports each claim, then check whether the system changes or qualifies that claim when the input becomes unavailable.
Related work also uses text to synthesize images or uses reports to predict outcomes~\citep{hamamci2024generatect,xu2024medsyn,amirrajab2025radiology,hamamci2026better,zhong2025vision}. A plausible synthetic scan or an accurate prognosis alone cannot establish that a generated report faithfully describes the patient's CT.

\section{Research Gaps and Future Directions}
\label{sec:open}

An omitted pulmonary nodule can reflect several distinct failures. The training reports may rarely mention nodules of that size, the selected series may show the lesion poorly, or compression may remove the relevant features. A generator may also omit a nodule that the system has already detected. Each explanation points to a different intervention, yet all can produce the same disagreement with a reference report. A central research priority is to follow individual findings from the available images and supervision through to the report a clinician signs. The studies reviewed here suggest eight directions for doing so.

\newcommand{\researchdirection}[2]{%
  \paragraph{#1.}\leavevmode\pdfbookmark[2]{#1}{#2}\label{#2}\ignorespaces}
\researchdirection{Data quality and scalable supervision}{sec:future-supervision}
Routine reports make it possible to train on large collections of CT examinations, but they record what radiologists chose to communicate for a particular clinical purpose. A report may omit a visible finding, summarize several lesions in one phrase or draw on a series unavailable to the model. These distinctions matter when a training pipeline turns silence into a negative label. An extractor can reproduce the report faithfully and still provide incorrect supervision for a detector. In CT-RATE, reviewing extracted labels against the source text helps identify extraction errors~\citep{Yamagishi_2026}. Estimating how often a visible, clinically relevant finding went undocumented requires a separate review of the images. Since image review is costly, one option is to concentrate detailed annotations on a subset of examinations. RadGenome derives regional descriptions from reports, ReXGroundingCT links findings to manually annotated regions, and AbdomenAtlas 3.0 uses corrected tumor masks to support structured descriptions~\citep{zhang2025development,baharoon2026rexgroundingct,bassi2025radgpt}. A study with a fixed annotation budget could compare collecting more paired reports with adding lesion locations or verified measurements to a smaller sample. Including a random sample of cases where the report and automatic annotations agree would help reveal errors shared by both. Recording the source of each label would also allow researchers to trace changes in laterality, certainty or measurement to translation, extraction or subsequent rewriting.

The value of additional data depends on which observations they add. A new institution can contribute more patients, a different mix of disease and more detailed reports at the same time. Comparing sites at a fixed total patient count, then increasing the sample within each site, could separate some of these effects. Unpaired scans offer another way to expand visual pretraining~\citep{wald2026comprehensive}. Their incremental value for reporting could be measured with the paired cases and training budget held fixed. Where data sharing is restricted, participating sites could run a common evaluation locally and release aggregate results with the cohort definitions and annotation procedures needed to interpret them.

\researchdirection{Preserving clinical detail in volumetric CT}{sec:future-representations}
The regions that deserve the highest resolution are often unknown when a model first processes a volume. A lesion-centered crop presupposes a successful search, while uniform downsampling can obscure the very finding that would prompt closer inspection. The cropping experiments discussed in Section~\ref{sec:compression-evaluation} illustrate the trade-off: agreement on a set of abnormality labels improved in most comparisons even though the lung crops excluded structures described in the reports~\citep{suprijadi2026resolution}. An important direction is to retain a view of the entire examination while allowing the model to revisit selected regions at higher resolution. Incidental findings outside the selected regions provide a particularly informative test of this strategy. To assess what survives this selection, researchers can draw on frozen-feature studies, learned tokenizers and measurement probes~\citep{chevli2026bigbrightinvisiblefrozenfeature,hamamci2026better,liang2026cheap}. Following the same annotated lesions through preprocessing, encoding and compression would allow comparisons of uniform pooling, anatomical allocation and selection by image content at a common decoder budget. Detection and measurement errors at each stage could be related to lesion size in millimeters, contrast and location, then compared with omissions in the generated report. A failed probe establishes a limitation of that particular readout. Agreement across several readouts, together with recovery of the finding when the original features are restored, would give stronger evidence that compression contributed to the omission.

In examinations with multiple reconstructions or contrast phases, series selection determines which evidence reaches the encoder. Study-level encoders can combine series~\citep{zhao2025towards}, but the report generator may still need to identify the series used for each measurement. Comparing fixed, automatic and radiologist-guided selection on the same examinations could reveal which findings depend on that choice. End-to-end latency and peak memory should include high-resolution search and segmentation to capture the net savings from compression~\citep{liang2026orca}.

\researchdirection{Grounded and verifiable reporting}{sec:future-grounding}
Two correctly detected nodules can still yield a misleading report if their diameters are exchanged. Separate checks of the diagnosis list and the set of measurements would both pass. Region--text links and clinical-unit scores provide starting points for checking whether each attribute belongs to the right finding~\citep{chen2025large,luo2025vividmed,jiang2026gleve,lin2026regulating,yuan2026ct}. A generator could retain a common identifier for each lesion while constructing its description, carrying the location, measurement and supporting series into subsequent revisions. Cases with multiple similar lesions would test whether these associations survive editing. Diffuse disease calls for a different representation, since a distribution across several lobes may convey more useful evidence than a single point or bounding box. Describing growth of an individual lesion also requires matching it across visits. An earlier report can establish that a nodule was documented, but silence in that report leaves its earlier presence uncertain. Building on serial CT benchmarks and studies of tumor change~\citep{tang2026ct,CheYan_OrganAware_MICCAISAT2026}, radiologists could write comparison reports for an independent test cohort, linking lesions across visits and distinguishing new findings from previously unreported ones. They could flag sites outside the earlier scan and pairs for which differences in phase or slice thickness preclude comparison. For systems that register serial scans, controlled misalignment could reveal when registration errors cause a lesion mismatch or a false impression of growth. Scoring lesion identity, direction of change and measurement error separately would distinguish these failures.

The transition from Findings to Impression introduces another opportunity for error. A writer can preserve a measurement yet turn a possible diagnosis into a definite one, or omit the qualification that an earlier scan covered only part of the region. Training on linked findings and impressions could help preserve these qualifications while allowing the impression to remain selective. Evaluation would need to distinguish appropriate summarization from the loss of information that changes the interpretation or recommended follow-up.

\researchdirection{Training and inference for clinical accuracy}{sec:future-training}
The clinical consequences of a wording change can be disproportionate to its contribution to the training loss. Reversing laterality may affect one token, while adding a long description of normal anatomy affects many. Preference learning allows a model to compare complete responses~\citep{liu2025rrg,10.1007/978-3-032-04971-1_1}, but a pair that differs in length, style and accuracy leaves several ways to identify the preferred report. Pairs matched for wording except for one clinically consequential change could test sensitivity to negation, lesion identity and certainty. Including equally accurate reports of different lengths would help detect a learned preference for verbosity. Image review is particularly important when the proposed negative example adds a finding omitted from the reference. A related trade-off arises when a training reward favors detection at the expense of accurate characterization. In the TIF-GRPO experiments, optimizing a ROUGE reward raised recall while location accuracy fell~\citep{lin2026regulating}. Such trade-offs motivate training objectives that distinguish an omitted finding, an unsupported addition and an incorrect attribute. The relative cost of each error depends on the task: a model drafting a comprehensive report and one summarizing interval change may reasonably prioritize different observations. Comparing the resulting error profiles across several reward settings would make the clinical implications of those choices visible.

Some errors may be easier to correct during decoding than through further training. SelfCue changes how predicted findings influence token selection, while CTRuleBank learns rules for revising existing drafts~\citep{liang2026selfcue,liang2026learningrulebankrevise}. A comparison starting from a common checkpoint could vary the training objective and decoding procedure independently, with the same visual features and clinical inputs. Evaluating the original draft alongside each revision would reveal how often a correction introduces another error. Measuring these changes against the extra inference time would also help determine which checks are worth applying to every case and which could be reserved for uncertain findings.

\researchdirection{Reliable and efficient agentic reporting}{sec:future-agents}
A controller that investigates only statements already in a draft can correct a wrong measurement while leaving an unmentioned lesion undiscovered. Specialist detectors can propose additional findings, although false proposals also consume tool calls and reader attention~\citep{hosseini2026medtoolica,roschewitz2026radagent}. The MedScribe results in Section~\ref{sec:agentic} illustrate how the benefit of a workflow can depend on the endpoint: the reasoning and action loop improved overall macro F1 while laterality F1 for pleural effusion was lower on the evaluated subset~\citep{orlando2026medscribe}. Comparing fixed and adaptive procedures with access to the same tools, images and time budget would help isolate the value of choosing the next action. Separate results for previously unmentioned findings would show whether the search extends beyond the initial draft.

Tool outputs can disagree even when each tool completes its task. A segmenter and a measurement routine may operate on different reconstructions or select different lesions. Recording the input series, region and intermediate result for each call would allow a reviewer to trace an incorrect assertion to the observation, its interpretation or the final edit. Experiments could introduce a failed call or a plausible but misplaced mask and examine whether the controller detects the problem, seeks independent evidence or defers the decision to a clinician. Repeated agreement among agents using the same faulty observation offers little protection against such errors. When evidence conflicts, the controller must also decide whether another check is worthwhile. One experiment would save the draft at the stopping point and allow one further targeted check on a random sample of cases. Comparing the drafts before and after that extra check would estimate its contribution. Blinded assessment of material corrections and new errors, including cases with failed calls or unresolved disagreement~\citep{gu2026ct,lin2026march}, could guide a policy that balances expected benefit against delay and the burden of escalation.

\researchdirection{Generalization across clinical settings}{sec:future-generalization}
An external cohort often differs from the training cohort in acquisition protocol, disease prevalence, report style and language~\citep{blankemeier2026merlin,wang2026astra,hu2025cardiac,bassi2025radgpt}. In the ReadCT comparison, BLEU-4 fell sharply on BIMCV-R while BERTScore F1 changed much less~\citep{monshi2026readct}. Neither measure identifies which observations the model missed. A useful first step is to separate changes in the images from changes in how radiologists describe them. Local readers could express the same verified observations in two reporting styles or languages. A complementary experiment would hold the reporting rubric fixed and compare reconstructions or phases of the same examination for findings assessable on both. The distinction between available evidence and reporting conventions also matters when transferring a model across anatomical regions. A chest model that detects nodules may contribute useful features to an abdominal model, yet assessment of a liver lesion can require evidence across contrast phases that a single noncontrast series cannot supply. Comparing frozen features, limited adaptation and full fine-tuning at several annotation budgets would help identify which capabilities transfer. Reporting performance separately for findings shared across regions and those specific to the target examination would make it easier to distinguish transfer of visual recognition from adaptation to a new vocabulary.

Average performance at a new site can conceal failures in patients who are uncommon in the development cohort. Multicenter evaluations could prespecify clinically relevant groups by indication, acquisition protocol and patient characteristics, with case counts and uncertainty estimates for each. Enriched samples can support analysis of rare but consequential errors, while a consecutive series estimates their frequency in routine practice. Keeping a further site or later time period untouched during local adaptation would help establish whether a correction generalizes beyond the cases that prompted it.

\researchdirection{Automated evaluation and benchmarking}{sec:future-benchmarking}
Agreement with experts on a collection of reports can coexist with poor sensitivity to a specific error. In CT-FineBench, BLEU-2 and the clinical evaluator ranked faithful paraphrases and reports with altered attributes in opposite orders despite similar correlations with expert ratings on CT-RATE~\citep{yuan2026ct}. Controlled changes to lesion size, side, certainty and temporal direction could reveal which errors each metric detects. These tests should be paired with naturally occurring errors, since a grader that recognizes a deliberately reversed phrase may miss a contradiction spread across several sentences. When a grader also supplies a training reward, independent readers could assess paired outputs before and after optimization without seeing the model identity or score~\citep{lin2026regulating,bologna2026betteralignedllmjudges}. Even an evaluator that detects every discrepancy must account for the selective nature of the reference report. A claim absent from it may describe a real finding, an unsupported addition or an observation that cannot be resolved from the available series. An image-based evaluator could check the claim independently of the reference and flag uncertain cases for review. Its assessments would need validation against independent image readings, including cases in which both reports omit the same finding. Sampling disagreements among lexical, label-based and error-based scores can reveal failure modes~\citep{ostmeier-etal-2024-green,xu2025radeval}. A separate representative sample is needed to estimate how often those failures occur.

Reproducible comparisons also require a common definition of a test case. The CT-RATE comparisons in Section~\ref{sec:reported-performance} show how several reconstructions can give one examination more weight than another. A shared benchmark could publish a patient-level split, eligible series, available priors, target sections and a versioned scoring procedure with example inputs and expected outputs. All visits, reconstructions and derived annotations for a patient should remain in the same split. The same checks apply to retrieval indexes and data used to select editing thresholds. Separate results for each input condition would allow comparisons between systems with comparable access to evidence.

\researchdirection{Clinical validation and deployment}{sec:future-clinical}
The clinical value of a draft depends on what changes when a radiologist uses it. Reader preference, identification of the report source and time spent drafting capture different aspects of that interaction~\citep{zhong2025vision,li2025towards,wang2026astra}. In Astra's crossover study, the time saved varied by anatomy and reader experience~\citep{wang2026astra}. A prospective comparison in routine practice could assess whether those savings persist once readers must retrieve prior examinations, resolve conflicting measurements and check suggestions against the images. Prespecifying acceptable changes in clinically material errors alongside the desired time savings would give both outcomes a role in adoption decisions. Such a study could also examine how the timing of assistance influences which errors survive review. Presenting a complete draft before image inspection could direct attention toward the suggested findings. Showing the same suggestions after an independent first reading may preserve a broader search at the cost of additional time. A randomized reader study with an unassisted condition could compare these workflows, tracking erroneous suggestions accepted into signed reports and findings detected despite their absence from the draft. Balancing cases across readers and accounting for variation among both readers and examinations would help distinguish the effect of the interface from differences in case difficulty or experience.

After deployment, changes in scanners, protocols or local templates may alter the errors a system makes. Periodic blinded review of a sample of signed reports against the images could complement monitoring of editing time and correction patterns. A low edit rate alone is ambiguous: readers may agree with a correct draft or overlook an incorrect suggestion. Claims about patient benefit require a further link from the signed report to subsequent decisions, such as whether a clinically indicated follow-up examination was recommended and completed.

\section{Conclusion}
\label{sec:conclusion}

\begingroup\widowpenalty=10000
Across 142 papers on 3D CT report generation, a recurring challenge is to preserve the detail needed to describe individual findings while covering the full examination. Our survey traces how decisions about training data, visual encoding and compression shape the evidence available to the report generator. For example, restricting the field of view to the lungs can improve agreement with the reference report on selected abnormality labels while excluding other structures described in that same report. Explicit predictions, measurements and tool outputs make it easier to trace a clinical statement back to its source, yet a generator can still omit a detected finding or assign a measurement to the wrong lesion. These examples show why improvements at one stage need to be assessed in the context of the complete report.

Our analysis of quantitative results from 124 papers shows that even studies using the same dataset and metric can differ in the CT series available to the model, the patients evaluated, the report sections requested and the way scores are calculated. Comparisons on the same examinations under a common protocol offer a clearer basis for identifying which design choices improve reporting. In one controlled CT reader study, assistance shortened drafting time, with savings that varied by anatomy and reader experience. Whether those savings extend to the full reporting workflow remains an open question. The clinical value of a generated draft ultimately depends on the effort radiologists spend reviewing the images and correcting the text, and on the accuracy and completeness of the report they sign.

\endgroup
\bibliographystyle{IEEEtran}
\bibliography{google_scholar}

\appendix
\section{Survey Methodology and Limitations}
\label{sec:search-support}

\paragraph{Scope and eligibility.}
Reviews of radiology report generation have examined visual features, language models, cross-modal interaction and the limits of conventional language scores~\citep{messina2022survey,liu2023systematic,sloan2024automated}. Wang et al.\ follow information from data acquisition through fusion to report generation and include comparisons under shared experimental conditions~\citep{wang2025survey}. Broader reviews consider pretraining, classification, segmentation and clinical deployment across modalities~\citep{hartsock2024vision,ryu2025vision,nam2025multimodal}.
Wu et al.\ review reporting and question answering for CT and MRI and distinguish patient, examination and image counts~\citep{wu2025vision}. We extend the analysis for CT by examining how repeated reconstructions and selected series enter experiments, which spatial information survives token reduction and what the writer can access at inference. For each quantitative comparison, the target section and scoring procedure determine which conclusion the result supports.

The core comparison requires a model to use information from a CT volume or multiple slices of an examination and produce report content. The output may be a narrative, a section or a defined set of clinical attributes. The encoder may process slices separately and combine their features later. Eligibility therefore depends on the information used for a case, rather than whether every convolution is three-dimensional. Methods using a single selected image are discussed separately (Sec.~\ref{sec:language}).
A caption, a lesion profile and an examination report differ in coverage, even when generated from the same scan. Table~\ref{tab:report-generators} states the output scope. A model evaluated only on classification, retrieval or question answering can inform the choice of encoder without contributing a report-generation result.

\paragraph{Literature search and evidence synthesis.}
We used iterative searches of arXiv, Semantic Scholar, Google Scholar, relevant conference proceedings and medical imaging journals. Queries combined CT or volumetric imaging with terms for report generation, encoding, compression and evaluation. We followed citations from relevant papers, screened titles and abstracts and consulted full texts where available. The final search was on December 14, 2026. We did not retain a complete record of rejected hits across all sources, so the inventory counts below describe the included material rather than a systematic screening flow.

For the reporting inventory, we record the earliest verified public description for ordering, use the latest verified author spelling and distinguish configurations when the inputs or outputs change materially. CT2Rep and CT2RepLong illustrate why 142 papers give 143 configurations~\citep{hamamci2024ct2rep}. The quantitative tables cover 125 configurations from 124 papers. Of the 18 configurations without a selected result, 13 lacked a verified absolute report score in the accessible source. Three lacked a separately usable CT result or used a mixed-modality benchmark, one did not identify the F1 endpoint and one supplied only changes in the accessible summary. Absence from the quantitative tables is therefore not evidence of poor performance.
The 199 entries in Tables~\ref{tab:performance-ctrate}--\ref{tab:performance-specific} count result rows, not independent experiments. A paper can contribute rows for multiple datasets or for both sides of a paired comparison. A row may also combine metrics from different cohorts, as noted for Decision-first in Table~\ref{tab:performance-ctrate}. For metric coverage, we count each paper introducing a reporting method once per metric, including scores from marked reevaluations.

\paragraph{Limitations.}
Our searches may have missed eligible studies, and some papers were available only as abstracts. The encoder inventory emphasizes CT--text learning and includes selected image-only comparisons. Other modalities inform study design but cannot establish CT reporting performance. We inspected selected source descriptions and release metadata without independently verifying every generated annotation or deduplicating all examinations across releases. We did not retrain models under a common protocol. Differences in cohorts, inputs and scoring procedures therefore limit comparisons across studies.

\section{Dataset Verification}
\label{sec:support}
\label{sec:dataset-count-notes}

Table~\ref{tab:datasets} reports examination and patient counts where available. When the source provides insufficient identifiers to recover these counts, we retain its original unit. A single examination can contribute multiple volumes or annotations, and several datasets can describe the same scans. For example, ReXGroundingCT links 8,028 text--segmentation pairs to 3,142 CT cases~\citep{baharoon2026rexgroundingct}. Conversely, each of the 2,807 longitudinal comparisons in CT-$\Delta$Bench uses two scans from one patient. With one comparison per patient, this corresponds to 5,614 scans from 2,807 patients~\citep{tang2026ct}. Adding the sample counts across these resources would therefore give a misleading estimate of the number of independent examinations.

We compared published cohort sizes with selected release manifests and checked the identifiers assigned to different splits. In two redistributed copies of CTRG-Chest, the validation and test lists contained the same image identifiers. This overlap limits their use as independent splits in those copies; it does not establish how other studies partitioned the original data. AMOS-MM reporting studies describe 2,088 cases~\citep{li2024vit3d}, whereas the inspected manifest declares 2,087 and lists only 1,687 training and validation reports, with an empty test list. In AbdomenAtlas 3.0, the inspected metadata contained 9,262 distinct volume identifiers and 9,261 nonempty reports. Without examination identifiers, we could not determine how many volumes represented different phases of the same examination.

For pooled datasets, we also compared the published totals with the sum of the source cohorts. CT-3DRRG reports 49,849 pairs, but its source rows sum to 51,413~\citep[Table~1]{liu2025argus}. The discrepancy is confined to the test split: the three subsets sum to 6,708 cases, whereas the total row lists 5,144. The difference matches the size of the CT-RATE test subset in CT-3DRRG (1,564 cases), although the counts alone cannot explain its origin. We retain the published total in Table~\ref{tab:datasets}. The source counts for CT-3DVLP and CTRgDB reconcile with their published totals~\citep{liu2025t3d,wang2026astra}, but arithmetic agreement alone cannot establish that every examination is unique.

\ifdim\dimexpr\pagegoal-\pagetotal\relax<510pt\clearpage\fi
\section{Metric Sensitivity to Clinical Errors}
\label{sec:metric-support}

Table~\ref{tab:metric-variants} shows how ten metrics respond to edits of the fictional reference report in Figure~\ref{fig:metric-mechanisms}. The unchanged report and a faithful paraphrase serve as controls. The remaining versions introduce measurement errors, omissions, unsupported additions, incorrect negations or laterality errors, individually or in combination. The labels ``minor'' and ``severe'' describe the intended contrasts in this example. The clinical consequences of the same edits may differ across patients.

The scoring rules determine which edits can affect the result. In our per-report adaptation of CRG~\citep{hamamci2025crg}, $A$ of the $T$ reference labels are positive ($0<A<T$). With $w=(T-A)/(2A)$ and $s=w(\mathrm{TP}-\mathrm{FN})-\mathrm{FP}$, the normalized score $Aw/(2Aw-s)$ equals $1/3$ for both all-negative and all-positive predictions. Changing a diameter leaves the score unchanged whenever the extracted labels stay the same. CRIMSON instead weights urgent findings by $1$, actionable but nonurgent findings by $0.5$, other findings of clinical interest by $0.25$ and expected or benign findings by $0$~\citep{baharoon2026crimson}. These criteria were developed for chest radiographs. In this example, CRIMSON gives full credit to all four minor variants, including the small measurement change it judged negligible despite assigning positive weight to the nodule.

CT-FineBench derives 44,268 questions from 6,646 chest and abdominal reference reports~\citep{yuan2026ct}. Under the rule in its main text, relative errors below $10\%$ earn full credit, those from $10\%$ to below $30\%$ earn half credit, and errors of $30\%$ or more earn none. Unanswerable questions count as omissions. In our 12-question adaptation, omitting the effusion lowers the score to 75.00, yet adding a pulmonary embolism leaves it at 100.00 because no question checks that claim. CE-F1 and CRG also give the latter report full credit, while CRIMSON gives it zero. This contrast illustrates why a checklist derived from positive reference findings needs a complementary check for unsupported additions. A single case cannot establish how often each metric misses such errors.

\begin{table}[!htbp]
\centering
\caption{Ten metrics applied to 14 versions of a fictional CT report. The last row corresponds to Figure~\ref{fig:metric-mechanisms}.}
\label{tab:metric-variants}
\setlength{\tabcolsep}{3pt}
\newcommand{\fullcredit}[1]{\begingroup\setlength{\fboxsep}{1.2pt}\kern-\fboxsep\colorbox[HTML]{FCE9BF}{#1}\kern-\fboxsep\endgroup}
\begin{tabular*}{\linewidth}{@{\extracolsep{\fill}}lrrrrrrrrrr@{}}
\toprule
Variant & BLEU-1 & METEOR & \makecell{BERT\\Score} & CE-F1 & CRG & \makecell{F1\\RadGraph} & \makecell{RaTE\\Score} & GREEN & CRIMSON & \makecell{CT-Fine\\Bench} \\
\midrule
Identical & 100.00 & 100.00 & 100.00 & 100.00 & 100.00 & 100.00 & 100.00 & 100.00 & 100.00 & 100.00 \\
Paraphrase & 76.60 & 66.52 & 95.18 & 100.00 & 100.00 & 56.00 & 87.56 & 80.00 & 100.00 & 100.00 \\
\midrule
Size, severe & 97.83 & 97.82 & 99.90 & \fullcredit{100.00} & \fullcredit{100.00} & 83.33 & 97.12 & 80.00 & 75.00 & 95.83 \\
Size, minor & 97.83 & 97.82 & 99.96 & \fullcredit{100.00} & \fullcredit{100.00} & 90.91 & 98.93 & 80.00 & \fullcredit{100.00} & \fullcredit{100.00} \\
Omission, severe & 67.44 & 73.82 & 97.23 & \fullcredit{100.00} & \fullcredit{100.00} & 50.00 & 95.42 & 75.00 & 50.00 & 75.00 \\
Omitted effusion & 81.02 & 82.75 & 98.56 & 80.00 & 60.00 & 72.73 & 94.61 & 80.00 & 50.00 & 75.00 \\
Omission, minor & 78.41 & 78.72 & 97.99 & 80.00 & 60.00 & 78.26 & 88.52 & 80.00 & \fullcredit{100.00} & 75.00 \\
Added embolism & 74.19 & 85.74 & 97.55 & \fullcredit{100.00} & \fullcredit{100.00} & 69.23 & 91.70 & 80.00 & 0.00 & \fullcredit{100.00} \\
Added cyst, minor & 83.64 & 90.21 & 98.60 & \fullcredit{100.00} & \fullcredit{100.00} & 84.62 & 93.18 & 80.00 & \fullcredit{100.00} & \fullcredit{100.00} \\
Negation, severe & 95.63 & 95.79 & 99.44 & 80.00 & 60.00 & 75.00 & 94.62 & 80.00 & 50.00 & 75.00 \\
Negation, minor & 97.83 & 97.82 & 99.44 & 80.00 & 60.00 & 95.65 & 95.99 & 80.00 & \fullcredit{100.00} & 75.00 \\
Swapped sizes & \fullcredit{100.00} & 99.94 & 99.76 & \fullcredit{100.00} & \fullcredit{100.00} & \fullcredit{100.00} & 94.95 & 80.00 & 75.00 & \fullcredit{100.00} \\
Wrong side & 97.83 & 97.82 & 99.79 & \fullcredit{100.00} & \fullcredit{100.00} & 90.91 & 98.02 & 80.00 & 75.00 & 95.83 \\
\midrule
Three errors & 85.11 & 82.12 & 97.25 & 80.00 & 60.00 & 58.33 & 84.02 & 60.00 & 25.00 & 70.83 \\
\bottomrule
\end{tabular*}
\par\smallskip
\begin{minipage}{\linewidth}\scriptsize
Amber marks full credit for reports containing an introduced error. Scores use a 0--100 scale and are rounded to two decimals. Settings follow Sec.~\ref{sec:metric-calculation}: unrescaled BERTScore, micro CE-F1 within each pair, reference-derived CRG weights, partial F1RadGraph matching and an adapted CT-FineBench procedure.
\end{minipage}
\end{table}

\FloatBarrier

\FloatBarrier

\end{document}